\documentclass{article}

\usepackage{microtype}
\usepackage{graphicx}
\usepackage{subcaption}
\usepackage{booktabs} % for professional tables

\usepackage{hyperref}

\usepackage[preprint]{icml2027}
\usepackage{amsmath}
\usepackage{amssymb}
\usepackage{mathtools}
\usepackage{amsthm}

\usepackage[capitalize,noabbrev]{cleveref}

\theoremstyle{plain}

\theoremstyle{definition}

\theoremstyle{remark}

\usepackage{multirow}
\usepackage[table]{xcolor}
\usepackage{tabularx}

\definecolor{elbow}{HTML}{D55E00} % dark orange
\definecolor{var}{HTML}{CC79A7} % pink
\definecolor{simul}{HTML}{009E73} % green
\definecolor{cvi}{HTML}{E69F00} % orange 
\definecolor{topdown}{HTML}{56B4E9} % sky blue 
\definecolor{bottomup}{HTML}{026CA8}%{0072B2} % blue
\definecolor{intrinsic}{HTML}{3B30BA} % purple

\newcolumntype{A}{>{\columncolor{gray!20}}c}

\definecolor{markblue}{HTML}{0072B2} 
\definecolor{markorange}{HTML}{D55E00}
\definecolor{markteal}{HTML}{009E73} 
\newcommand{\cmark}{\ensuremath{\textcolor{markblue}{\circ}}}
\newcommand{\xmark}{\ensuremath{\textcolor{markorange}{\times}}} \newcommand{\ccmark}{\ensuremath{\textcolor{markteal}{\bullet}}}
\newcommand{\triup}{\ensuremath{\textcolor{markorange}{\triangle}}} 
\newcommand{\tridown}{\ensuremath{\textcolor{markorange}{\bigtriangledown}}} 

\usepackage[textsize=tiny]{todonotes}

\icmltitlerunning{The Cluster Count Conundrum}

\begin{document}

\twocolumn[
  \icmltitle{The Cluster Count Conundrum: A Systematic Benchmark and\\
  Best Practices Guide for Determining the Number of Clusters}

  % It is OKAY to include author information, even for blind submissions: the
  % style file will automatically remove it for you unless you've provided
  % the [accepted] option to the icml2027 package.

  % List of affiliations: The first argument should be a (short) identifier you
  % will use later to specify author affiliations Academic affiliations
  % should list Department, University, City, Region, Country Industry
  % affiliations should list Company, City, Region, Country

  % You can specify symbols, otherwise they are numbered in order. Ideally, you
  % should not use this facility. Affiliations will be numbered in order of
  % appearance and this is the preferred way.
  \icmlsetsymbol{equal}{*}

  \begin{icmlauthorlist}
    \icmlauthor{Collin Leiber}{equal,aalto,unihel}
    \icmlauthor{Anri Patron}{equal,unihel}
    \icmlauthor{Suhas Thejaswi}{aalto}
    \icmlauthor{Iiro Kumpulainen}{aalto}
    \icmlauthor{Heikki Mannila}{aalto}
    \icmlauthor{Kai Puolamäki}{unihel}
  \end{icmlauthorlist}

  \icmlaffiliation{aalto}{Department of Computer Science, Aalto University, Espoo, Finland}
  \icmlaffiliation{unihel}{Department of Computer Science, University of Helsinki, Helsinki, Finland}

  \icmlcorrespondingauthor{Collin Leiber}{collin.leiber@aalto.fi}
  \icmlcorrespondingauthor{Anri Patron}{anri.patron@helsinki.fi}

  % You may provide any keywords that you find helpful for describing your
  % paper; these are used to populate the "keywords" metadata in the PDF but
  % will not be shown in the document
  \icmlkeywords{Clustering, Benchmark, Determine the Number of Cluster, Cluster Validity Indices, Elbow Methods, Automatic Clustering}

  \vskip 0.3in
]

% this must go after the closing bracket ] following \twocolumn[ ...

% This command actually creates the footnote in the first column listing the
% affiliations and the copyright notice. The command takes one argument, which
% is text to display at the start of the footnote. The \icmlEqualContribution
% command is standard text for equal contribution. Remove it (just {}) if you
% do not need this facility.

% Use ONE of the following lines. DO NOT remove the command.
% If you have no special notice, KEEP empty braces:
% \printAffiliationsAndNotice{}  % no special notice (required even if empty)
% Or, if applicable, use the standard equal contribution text:
\printAffiliationsAndNotice{\icmlEqualContribution}

\begin{abstract}
  A central challenge in unsupervised clustering lies in the heavy dependence of algorithmic performance on hyperparameter configurations. Without external guidance, navigating this parameter selection is non-trivial. Arguably the most crucial choice is the number of clusters $k$, which must be known a priori for many algorithms. Although the optimal $k$ can depend on task-specific factors such as interpretability constraints, it often must be inferred from unlabeled data alone. Solutions to this problem follow two strategies: post-hoc methods that select $k$ from a set of candidate clustering results, and automatic clustering algorithms that determine the number of clusters internally during execution. Existing reviews and benchmarks have focused primarily on post-hoc methods, often evaluating them only on datasets of limited complexity, such as two-dimensional synthetic data. This paper reviews both strategies and evaluates them using an extensive synthetic benchmark that systematically varies essential data-generating factors, complemented by diverse real-world datasets. Our findings demonstrate that no method is universally superior across all data characteristics and that distinct approaches exhibit complementary strengths and weaknesses. Consequently, our analysis provides practical guidance for selecting the most effective $k$-estimation technique, considering specific data properties.

\end{abstract}

\section{Introduction}
\label{sec:introduction}

Clustering, the task of grouping similar objects while separating dissimilar ones, is widely used for exploratory analysis, summarization, compression, anomaly detection, scientific discovery, and downstream modeling. At a high level, clustering replaces a complex data distribution with a collection of simpler components: a dataset is partitioned into \(k\in \mathbb{N}\) clusters, and each cluster is assumed to be adequately described by a simpler model. In $k$-means~\cite{lloyd82least} these are roughly spherical, centroid-based groups; in Gaussian mixture models (GMMs), parametric density components; in DBSCAN-like methods~\cite{ester_dbscan}, connected high-density regions. The data is then interpreted as a mixture, union, or hierarchy of simpler descriptions.

This perspective raises a central question: What, if any, is the correct number of clusters $k$? The answer depends not only on the data, but also on the cluster model, loss criterion, data representation, and intended application. An expressive model may describe the data with one cluster, whereas a simpler model may require many.
Practical constraints, such as human interpretability and information-processing capacity, often favor using fewer clusters (see Miller's ``seven plus or minus two'' rule \cite{miller1956magical,cowan2001magical}). In this paper, however, we focus on computational criteria for estimating $k$.

\begin{figure}[t!]
    \centering
    \includegraphics[width=0.95\linewidth]{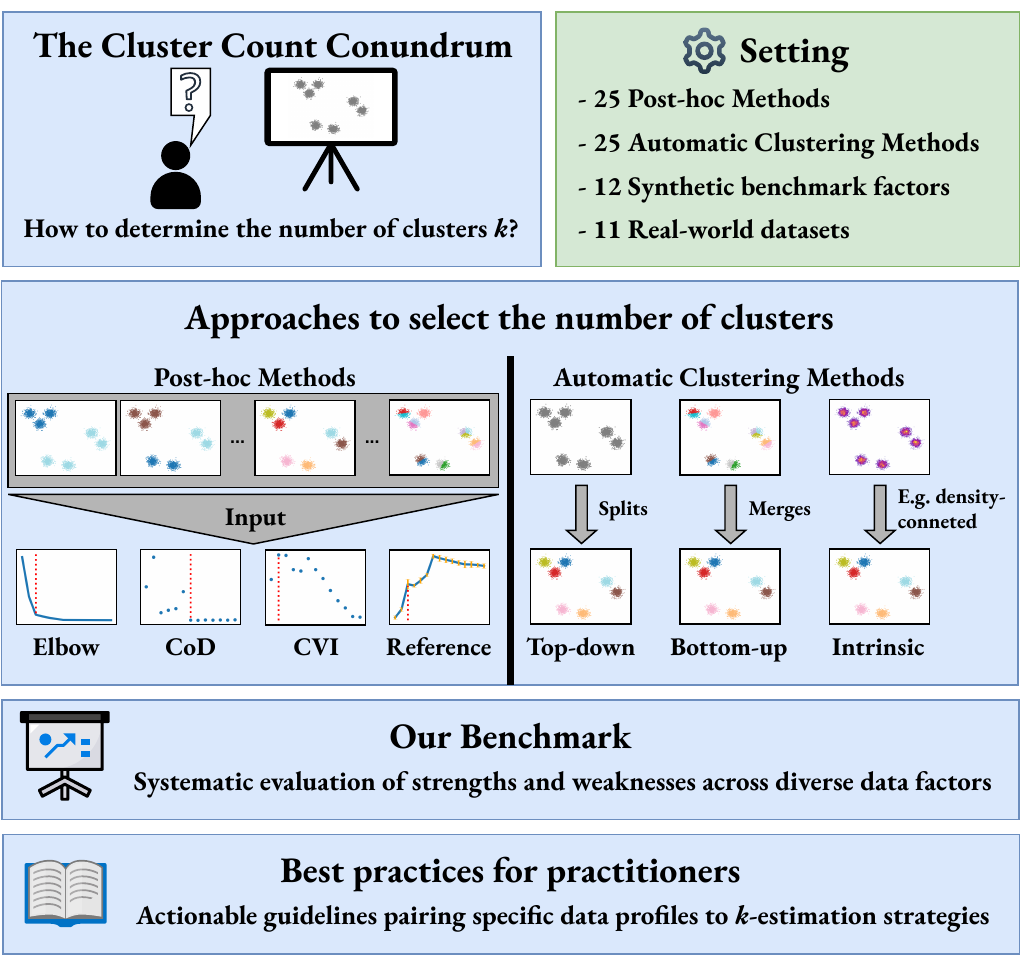}
    \caption{We systematically evaluate diverse $k$-estimation techniques and formulate guidelines for practitioners.}
    \label{fig:visual_abstracr}
\end{figure}

In applications with unlabeled data, the number and nature of the underlying structures is typically unknown. Consequently, estimating a suitable number of clusters is important across fields, such as medicine~\cite{segar2020phenomapping}, biology~\cite{hruschka2006evolving}, signal processing~\cite{bholowalia2014ebk}, engineering~\cite{masiero2024machine}, energy management~\cite{Hajian2026Clustering}, or social sciences~\cite{khalil2017clustering}. General sources (e.g., Wikipedia\footnote{\url{https://en.wikipedia.org/wiki/Determining\_the\_number\_of\_clusters\_in\_a\_data\_set} (last accessed 10.12.26)}) commonly mention post-hoc methods such as the Elbow method~\cite{thorndike1953belongs}, the Silhouette index~\cite{silhouetteScore}, or the GAP statistic~\cite{gapStatistic}, which require a given set of candidate partitions. In contrast, automatic clustering methods (ACMs) that determine the cluster count internally are often overlooked. The widespread recommendation of the Elbow method is particularly questionable given its documented weaknesses \cite{schubert2023stop}; \citet{thorndike1953belongs} himself noted that  `the curves do not provide much support for the intuitive specification of the number of clusters.' In this paper, we evaluate both established and underrepresented methods.

In general, computational approaches determine a suitable $k$ by evaluating how well a clustering explains the data under a formal criterion. Elbow methods seek diminishing returns in an objective, such as within-cluster dispersion. Internal cluster validity indices (CVIs), e.g., the Silhouette index~\cite{silhouetteScore}, often compare within-cluster compactness with between-cluster separation~\cite{daviesBouldin,calinskiHarabasz,dunnIndex}. Information-theoretic approaches trade goodness of fit against model complexity~\cite{bic,aic,rissanen1978modeling}. Reference-based criteria, e.g., the GAP statistic~\cite{gapStatistic}, compare the observed clustering structure with a null reference distribution. ACMs instead infer $k$ directly during their execution, for example, by iteratively adding or merging clusters~\cite{xmeans,gmeans,dipmeans}.

Clustering methods embody different assumptions about cluster structure. For example, $k$-means favors compact, centroid-based groups, whereas DBSCAN identifies density-connected regions. Their suitability therefore depends on the structure of the data.
Rather than seeking a universally best estimator of $k$, we examine which methods are reliable under particular data regimes and modeling assumptions. We review and organize methods for estimating the number of clusters and evaluate representative approaches on controlled benchmark data varying in cluster count, sample size, dimensionality, spread, placement irregularity, cluster-size imbalance, density variation, elongation, noise features, and outliers. We also consider non-convex and pure noise data, as well as real-world datasets. Our evaluation reveals not only whether methods recover a suitable number of clusters, but also in what data regimes each method is reliable or unreliable. An illustrative overview of our paper is shown in \Cref{fig:visual_abstracr}. Our code is available at:\\
\url{https://github.com/collinleiber/ClusterCountBenchmark} 

\noindent\textbf{Our contributions.}
($1$) We review and categorize a broad range of $k$-estimation approaches, including both post-hoc and automatic clustering algorithms.
($2$) We introduce a benchmark for evaluating $k$-estimation techniques, treating the benchmark as controlled stress tests of modeling assumptions such as compactness, separation, density homogeneity, robustness to noise, dimensionality, and non-convex structure.
($3$) We evaluate representative methods and analyze when they succeed or fail. Our benchmark provides a reproducible framework for testing new methods for developers and practical guidance on selecting a suitable method for practitioners.

\section{A Survey of Related Work.} 
\label{sec:surveys}

Existing surveys and benchmarks on determining the number of clusters (summarized in the Appendix, \Cref{tab:prev_reviews}) share notable limitations. First, they primarily focus on CVIs or elbow methods \cite{chicco2025silhouette,schubert2023stop,arbelaitz2013extensive,ikotun2025cluster,hassan2024atoz, ikotun2025benchmarking,milligan1985examination,simpson2026benchmarking,vendramin2010relative,karanikola2021comparative,gupta2018fast} and ignore automatic clustering methods (ACMs) that determine the cluster count internally. Second, their experimental evaluations are often based on simple synthetic datasets, usually limited to two-dimensional data \cite{schubert2023stop,gurrutxaga2011standard,gupta2018fast,ikotun2025cluster,ikotun2025benchmarking}. Although some works consider large collections of datasets, results are frequently averaged across datasets, hiding when and why particular methods succeed or fail \cite{simpson2026benchmarking}. 

Comparisons of automatic clustering methods are rare. To our knowledge, only two studies have considered them~\cite{aghayengejeh2026predefined,chiang2010intelligent}, and only \citet{chiang2010intelligent} conduct an experimental comparison. However, their comparison covers a limited set of methods and considers only Gaussian clusters.
Our work addresses these limitations by comparing 25 post-hoc and 25 ACMs on an extensive synthetic benchmark. Rather than reporting only aggregate performance, we analyze results across key data-generating factors (such as overlap and noise). Finally, we make the full experimental code available.

\section{Overview of $k$-Estimation Methods} \label{sec:methods}

We provide a brief review of $k$-estimation strategies, categorizing post-hoc methods and ACMs into appropriate types and sub-types. \Cref{tab:methods} shows an overview of the considered methods. More details are given in Appendix~\ref{sec:app-methods}.

\begin{table}[t]
    \centering
    \caption{Overview of the discussed methods. For CVIs, arrows indicate whether high ($\uparrow$) or low ($\downarrow$) scores are better. \Cref{tab:hyperparameters} provides information regarding the hyperparameters. The background color indicates the type of algorithm (e.g., yellow for CVIs).}
    \label{tab:methods}
    \setlength{\tabcolsep}{3pt}
    \resizebox{0.9981\linewidth}{!}{
    \begin{tabular}{clll|clll}
    \toprule
        & \textbf{Method} & \textbf{Type} & \textbf{Sub-type} & & \textbf{Method} & \textbf{Type} & \textbf{Sub-type} \\
        \midrule
        \multirow{25}{*}{\rotatebox[origin=c]{90}{\textbf{Post-hoc Methods}}} & \cellcolor{elbow!15}NaiveElbow & Elbow & - & \multirow{25}{*}{\rotatebox[origin=c]{90} {\textbf{Automatic Clustering Methods (ACM)}}} & \cellcolor{topdown!15}XMeans & Top-down & $k$-means \\
        & \cellcolor{elbow!15}Kneedle & Elbow & - & & \cellcolor{topdown!15}XMeans-corrected & Top-down & $k$-means \\
        & \cellcolor{elbow!15}Menger & Elbow & - & & \cellcolor{topdown!15}XMeans-merge & Top-down & $k$-means \\
        & \cellcolor{elbow!15}DFDT & Elbow & - & & \cellcolor{topdown!15}GMeans & Top-down & $k$-means \\
        & \cellcolor{elbow!15}L-Method & Elbow & - & & \cellcolor{topdown!15}DipMeans & Top-down & $k$-means \\
        & \cellcolor{var!15}Hartigan & CoD & - & & \cellcolor{topdown!15}pDipMeans & Top-down & $k$-means \\
        & \cellcolor{var!15}Jump & CoD & - & & \cellcolor{topdown!15}PGMeans & Top-down & GMM \\
        & \cellcolor{simul!15}GAP & Reference & Simulation & & \cellcolor{topdown!15}BayesianKMeans & Top-down & GMM \\
        & \cellcolor{simul!15}GAP-full & Reference & Simulation & & \cellcolor{topdown!15}SkinnyDip-Uni & Top-down & Multim. splits \\
        & \cellcolor{simul!15}GAP$^*$ & Reference & Simulation & & \cellcolor{topdown!15}SkinnyDip-Tailored & Top-down & Multim. splits \\
        & \cellcolor{simul!15}WGAP & Reference & Simulation & & \cellcolor{topdown!15}SpecialK & Top-down & Spectral \\
        & \cellcolor{simul!15}DD-WGAP & Reference & Simulation & & \cellcolor{bottomup!15}UniForCE & Bottom-up & $k$-means \\
        & \cellcolor{cvi!15}BIC & CVI ($\uparrow$) & Inf. Theory & & \cellcolor{bottomup!15}RIC & Bottom-up & $k$-means \\
        & \cellcolor{cvi!15}BIC-xmeans & CVI ($\uparrow$) & Inf. Theory & & \cellcolor{bottomup!15}MDL-RVQ & Bottom-up & $k$-means \\
        & \cellcolor{cvi!15}AIC & CVI ($\uparrow$) & Inf. Theory & & \cellcolor{intrinsic!15}OPTICS ($\xi$-method) & Intrinsic & Density \\
        & \cellcolor{cvi!15}AIC-xmeans & CVI ($\uparrow$) & Inf. Theory & & \cellcolor{intrinsic!15}HDBSCAN & Intrinsic & Density \\
        & \cellcolor{cvi!15}SIL & CVI ($\uparrow$) & Distance & & \cellcolor{intrinsic!15}MD-DBSCAN & Intrinsic & Density \\
        & \cellcolor{cvi!15}SIL-simpl & CVI ($\uparrow$) & Distance & & \cellcolor{intrinsic!15}MeanShift & Intrinsic & Density \\
        & \cellcolor{cvi!15}DB & CVI ($\downarrow$) & Distance & & \cellcolor{intrinsic!15}ADPC & Intrinsic & Density + SIL \\
        & \cellcolor{cvi!15}CH & CVI ($\uparrow$) & Distance & & \cellcolor{intrinsic!15}DPA & Intrinsic & Density \\
        & \cellcolor{cvi!15}Dunn & CVI ($\uparrow$) & Distance & & \cellcolor{intrinsic!15}Eigengap & Intrinsic & Spectral \\
        & \cellcolor{cvi!15}S\_Dbw & CVI ($\downarrow$) & Density  & & \cellcolor{intrinsic!15}ASC & Intrinsic & Spectral \\
        & \cellcolor{cvi!15}CVNN & CVI ($\downarrow$) & Density & & \cellcolor{intrinsic!15}STSC & Intrinsic & Spectral \\
        & \cellcolor{cvi!15}DBCV & CVI ($\uparrow$) & Density & & \cellcolor{intrinsic!15}AP & Intrinsic & Other \\
        & \cellcolor{cvi!15}DISCO & CVI ($\uparrow$) & Density & & \cellcolor{intrinsic!15}Torque & Intrinsic & Other \\
        \bottomrule
    \end{tabular}
    }
\end{table}

\subsection{Post-hoc Methods}
\label{esc:posthoc}

The idea of post-hoc methods is to apply some heuristic to evaluate the results of an arbitrary clustering algorithm, often a simple method such as $k$-means, that uses $k \in \{k_\text{min}, \dots, k_\text{max}\}$.

\subsubsection{Finding the Elbow or Knee} \label{sec:elbow}

Elbow methods are used when the clustering objective either increases or decreases monotonically with $k$. For example, in $k$-means, the objective is to minimize the within-cluster sum of squares (WCSS). Increasing $k$ decreases the WCSS (or leaves it unchanged), but eventually yields an overly complex and less meaningful partition. To avoid overfitting, elbow methods address this trade-off by comparing objective values with increasing $k$ and selecting the point, referred to as the \emph{elbow} or \emph{knee}, after which adding clusters yield marginal improvements. Although intuitive, the criterion is often ambiguous in practice since the curve may not always have a clear or unique elbow~\citep{schubert2023stop}.

One of the simplest approaches (e.g., used in Pyclustering~\citep{pyclustering}) is to determine the $k$ for which its objective value is the farthest from the straight line between the endpoints of the objective curve. We refer to this strategy as \texttt{NaiveElbow}. Other known representatives are \texttt{Kneedle}~\citep{kneedle}, \texttt{Menger}~\cite{kneedle}, \texttt{DFDT}~\citep{dfdt}, and the \texttt{L-method}~\citep{lmethod}.

\subsubsection{Change of Distortion (CoD)} \label{sec:variance}

In contrast to Elbow methods, which consider the change in the objective function across all results, CoD-based approaches directly analyze the change of distortion when new clusters are added. Often, this involves a ratio of consecutive within-cluster sum of squares ($\text{WCSS}_k$ and $\text{WCSS}_{k+1}$). Examples are \texttt{Hartigan}'s index~\citep{hartiganIndex} and the \texttt{Jump} method~\cite{sugar2003finding}.

\subsubsection{Reference-based}\label{sec:sim}

Reference-based methods apply the same clustering algorithm to the observed data and $B \in \mathbb{N}$ reference datasets and compare the results. This strategy originates from the \texttt{GAP} statistic~\citep{gapStatistic} which has been extended in multiple ways, e.g., \texttt{GAP*}~\citep{nonLogGap} omits the logarithm in the formulation, Weighted-GAP (\texttt{WGAP})~\citep{weightedGap} adds cluster size-based weighting factors, and DD-Weigh\-ted-GAP (\texttt{DD-WGAP})~\citep{weightedGap} changes the selection criterion of the final result. In addition, we consider \texttt{GAP-full}, which ignores the original selection criterion and instead uses the best score considering all $k\in \{k_\text{min}, \dots, k_\text{max}\}$.

\subsubsection{Cluster Validity Indices (CVIs)} \label{sec:cvi}

Cluster validity indices are metrics for evaluating the clustering quality without external information, e.g., in terms of intra-cluster similarity and inter-cluster separability. The resulting scores enable a direct comparison of clustering results. For an overview, see \citet{arbelaitz2013extensive}.

\noindent\textbf{Information theory.}
Information-theoretic metrics balance goodness of fit with model complexity, typically by combining a log-likelihood with a penalty term that depends on the number of model parameters. We consider the Akaike (\texttt{AIC})~\cite{aic} and Bayesian (\texttt{BIC})~\cite{bic} information criterion. In our experiments, we compute the log-likelihood by interpreting each clustering solution as a spherical Gaussian mixture model with a cluster-shared covariance matrix (see \citet{bicCorrected}). We also evaluate variants using the \texttt{XMeans}~\cite{xmeans} likelihood, denoted as \texttt{BIC-xmeans} and \texttt{AIC-xmeans}. 

\noindent\textbf{Euclidean inter- and intra-cluster distances.}
A straightforward way to measure the quality of a partition is to compare intra-cluster and inter-cluster distances. A main distinction is the consideration of point-based and centroid-based distances, as well as potential normalization techniques. For our benchmark, we consider the Silhouette (\texttt{SIL})~\cite{silhouetteScore}, Simplified Silhouette (\texttt{SIL-simpl})~\cite{simplSilhouette,simplSilhouetteAnalysis}, Davies-Bouldin (\texttt{DB})~\cite{daviesBouldin}, Cali\'nski-Harabasz (CH)~\cite{calinskiHarabasz}, and \texttt{Dunn}~\cite{dunnIndex} index.

\noindent\textbf{Local densities.}
Density-based CVIs extend distance-based methods by also considering the density within and/or between clusters. This can facilitate an accurate assessment of non-convex cluster shapes. For example, \texttt{S\_Dbw} \cite{Sdbw} punishes dense areas between two clusters and \texttt{CVNN} \cite{cvnn} penalizes if the nearest neighbors of a point are contained in a different cluster. \texttt{DBCV}~\cite{dbcv} and \texttt{DISCO}~\cite{disco} completely rely on density-based concepts, such as the mutual reachability-distance~\cite{hdbscan} or the density-connectivity-distance~\cite{beer2023connecting}.

\subsection{Automatic Clustering Methods} \label{sec:sophisticated}

Automatic clustering methods (ACMs) integrate the $k$-estimation strategy directly into their optimization process, thereby providing a recommendation for the number of clusters that matches the intrinsic clustering assumptions. In doing so, they do not require generating multiple clustering solution candidates a priori.
ACMs can be categorized into top-down, bottom-up, and intrinsic methods. Top-down approaches start from $k_\text{min}$ (typically $k_\text{min} = 1$) clusters and iteratively add clusters, while bottom-up approaches start with $k_\text{max}$ clusters that are iteratively removed. Both strategies require a stopping criterion for adding or removing clusters.

\subsubsection{Top-down methods}
A common approach to top-down $k$-estimation is to combine $k$-means with a cluster-splitting criterion, thus iteratively adjusting the model complexity and fine-tuning the clustering solution. Here, the main distinction between algorithms lies in the definition of the splitting criterion. Examples are \texttt{XMeans}~\cite{xmeans} using BIC, \texttt{GMeans} \cite{gmeans} using the Anderson-Darling test~\cite{anderson1952asymptotic}, as well as \texttt{DipMeans}~\cite{dipmeans} and pDipMeans~\cite{projectedDipmeans} using the Dip-test of unimodality~\cite{hartigan1985dip}. In our experiments, we also evaluate \texttt{XMeans-corrected}, which uses the corrected BIC formulation proposed by \citet{bicCorrected}, and \texttt{XMeans-merge}~\cite{xmeansMerge}, which includes a final merging step while also using the corrected BIC.

\texttt{PGMeans}~\cite{pgmeans} builds on a splitting mechanism that combines a Gaussian-based EM clustering~\cite{dempster1977maximum} with the Kolmogorov-Smirnov test~\cite{massey1951kolmogorov} and \texttt{BayesianKMeans}~\cite{bayesianKMeans} optimizes a GMM-based model by minimizing a variational bound objective that penalizes over-parameterization.
SkinnyDip~\cite{skinnydip} extracts the clusters directly from the Dip-test by repeatedly splitting multimodal structures until all clusters are considered unimodal for all feature axes. To achieve this, it applies the UniDip sub-process for splitting the clusters (\texttt{SkinnyDip-Uni}). \citet{tailoreddip} argue that the tails of distributions are not well captured and proposed an extension, denoted as \texttt{SkinnyDip-Tailored} in our experiments.
To detect non-convex structures, \texttt{SpecialK}~\cite{specialK} uses spectral clustering and determines the final number of clusters using the Bernstein inequality.

\subsubsection{Bottom-up methods} 
\texttt{MDL-RVQ}~\cite{bischofMDL} and \texttt{RIC}~\cite{ric} start with $k_\text{max}$ clusters and merge those that reduce the minimum description length~\cite{rissanen1978modeling}. While \texttt{MDL-RVQ} only allows simple Gaussian-based encodings, \texttt{RIC} also considers cluster-specific rotations as well as Laplacian and uniform models. \texttt{UniForCE}~\cite{uniforce} connects the initial $k_\text{max}$ sub-clusters using the Dip-test to form a unimodality-graph from which the final clusters are extracted.

\subsubsection{Intrinsic methods}
Intrinsic methods incorporate the $k$-esti\-ma\-tion process directly into their methodology. Thus, they do not require adding or removing clusters during execution.

\noindent\textbf{Density-based.}
Density-based algorithms constitute a well-studied branch of intrinsic $k$-estimation methods. For our benchmark, we do not consider approaches that introduce data-specific hyperparameters (e.g., $\epsilon$ in DBSCAN \cite{ester_dbscan}) that are often difficult to choose. \texttt{OPTICS}~\cite{optics} eliminates the need for a rigid, global density threshold by constructing a reachability plot, where valleys represent dense clusters. The final labels are obtained using the $\xi$-method. Another example is \texttt{HDBSCAN} \cite{hdbscan} which builds a density-based clustering hierarchy from which the clusters are extracted by maximizing the resulting cluster stability. Multi-density DBSCAN (\texttt{MD-DBSCAN})~\cite{mddbscan} constructs clusters using the densest non-clustered point and iteratively adds neighboring points if their density is sufficiently close to the cluster average. \texttt{MeanShift}~\cite{meanshift} relies on kernel density estimation to discover the underlying modes of a dataset.

In recent years, methods building on Density Peak Clustering (DPC)~\cite{dpc} have gained a lot of attention \cite{dpcSurvey}. Extensions such as \texttt{ADPC}~\cite{adpc} or \texttt{DPA}~\cite{dpa} automatically identify cluster structures without requiring the number of clusters, human interaction, or a bandwidth, making them interesting candidates for our benchmark. 

\noindent\textbf{Spectral clustering.}
Another branch of research considers spectral clustering, where the difference between the eigenvalues of the Laplacian matrix can indicate the number of clusters. This so-called eigengap method~\cite{spectralClustering} (\texttt{Eigengap}) has been formalized (e.g., by \texttt{ASC}~\cite{asc2010}) and extended (e.g., by \texttt{STSC}~\cite{stsc2004}) in various ways. 

\noindent\textbf{Others.}
Affinity Propagation (\texttt{AP})~\cite{apclustering} exchanges real-valued messages between pairs of points to select representatives and decide on cluster assignments. 
The physics-inspired method \texttt{Torque}~\cite{torque} merges small clusters with neighbors that have a higher mass, while discouraging merges between large, well-separated clusters.

\section{Experiments}
\label{sec:exp}

Our benchmark uses synthetic data to reveal the strengths and weaknesses of methods under specific challenges and real-world data to verify practical applicability.
We describe the synthetic and real-world datasets in \Cref{sec:synthdata,sec:realdata}, the experimental setting in \Cref{sec:setup}, and the results in \Cref{sec:results}. In \Cref{sec:discussion}, we discuss the results and give recommendations. Detailed results and a runtime comparison appear in Appendix~\ref{sec:app-experimentalResults}.

\begin{table}[tbp]
\footnotesize
\centering
\caption{Synthetic data factors and the tested factor levels. Base levels are denoted with bold font.}
\resizebox{0.95\linewidth}{!}{
\begin{tabular}{l|l}
    \toprule
    Factor & Levels \\
    \midrule
    Samples per cluster ($n_j$) & 20, 50, \textbf{100}, 250, 500, 1000\\
    Cluster count ($k$) & 2, 5, \textbf{10}, 20, 50, 100 \\
    Features ($d$) & 2, \textbf{10}, 20, 50, 200, 500\\
    Spread/Overlap ($\sigma$) & 0.05, \textbf{0.1}, 0.15, 0.2, 0.3, 0.4\\
    Irregularity of cluster placement ($\tau$) & \textbf{1}, 2, 4, 6, 8, 10 \\
    Density variation ($\text{max}_{j,t\in[k]}\sigma_j/\sigma_t$)& \textbf{1}, 2, 3, 4, 5, 6\\
    Cluster Imbalance ($\text{max}_{j,t\in[k]}n_j/n_t$) & \textbf{1}, 2, 4, 6, 8, 10\\
    Outlier ratio (in relation to $\sum_{j\in[k]}n_j$) & \textbf{0}, 0.1, 0.2, 0.5, 1, 2\\
    Elongation ($q$) & \textbf{1}, 2, 4, 6, 8, 10\\
    Noise features (in addition to $d$) & \textbf{0}, 1, 2, 5, 10, 20\\
    Non-Gaussian & Cube (C), Rectangle (R), Shell (S),\\
    &Nested Shell (N), Moons (M), DENSIRED (D) \\ 
    No structure/Noise ($k=1$) & Gaussian (G), Uniform (U) \\
    \bottomrule
\end{tabular}
}
\label{tab:synth-settings}
\end{table}

\begin{figure}[tbp]
    \centering
    \includegraphics[width=\linewidth]{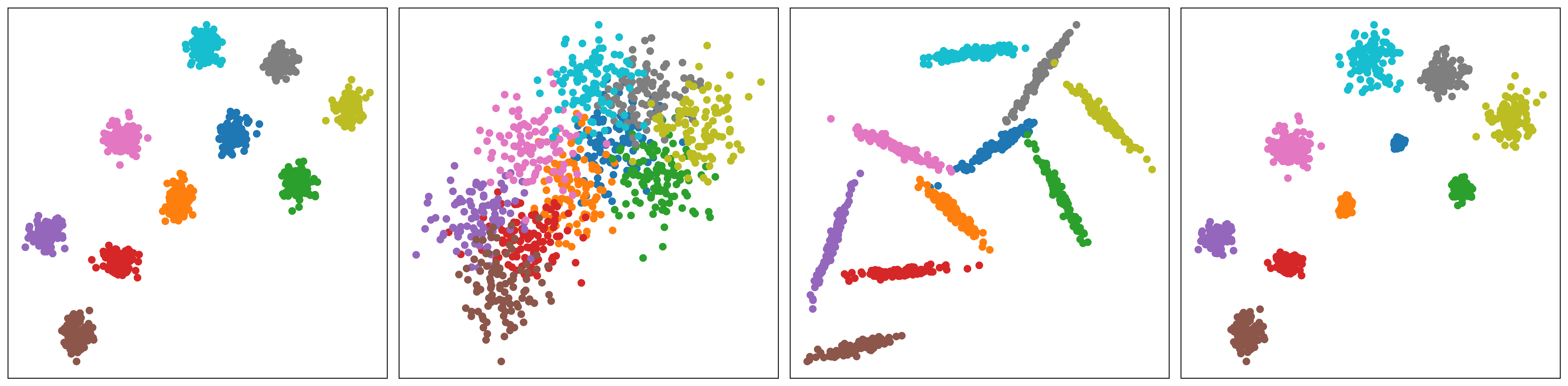}
    \caption{Synthetic data with different factor levels illustrated in 2D. The factor levels from left to right are: base levels, spread $\sigma=0.4$, elongation $q=10$ and density variation $6$.}
    \label{fig:sythetic_data}
\end{figure}

\subsection{Synthetic Data} \label{sec:synthdata}
The synthetic datasets in this benchmark enable a controlled evaluation of different clustering challenges. Unless stated otherwise, clusters are sampled from Gaussian distributions. We systematically vary individual data-generating factors across multiple levels (e.g., the number of clusters $k \in \{2, \dots, 100 \}$). The factors range from general dataset characteristics, including the numbers of points $n$, clusters $k$, features $d$, and outliers, to cluster-specific properties such as density variation and spread. This setup allows us to assess both the robustness of the methods under challenging conditions and their scalability to larger datasets, extending factors analyzed in previous studies \cite{simpson2026benchmarking,karanikola2021comparative,chiang2010intelligent,arbelaitz2013extensive}.
We test the limits of the different approaches by varying the spread, elongation, imbalance, cluster placement irregularity, and density variation of the clusters. We also consider non-Gaussian clusters similar to \citet{ikotun2025cluster,chicco2025silhouette} (including uniformly-distributed rectangles, spherical shells, interleaving moons, and arbitrary density structures created by DENSIRED~\cite{densired}) and data with no structure (e.g, data sampled from a single Gaussian or Uniform distribution), as done by \citet{schubert2023stop,specialK}.

To isolate each factor's effect, datasets are generated by varying one factor at a time while keeping all others at their base levels. Thus, we can attribute changes in performance directly to the factor under study which distinguishes our approach from previous benchmarks \cite{simpson2026benchmarking,karanikola2021comparative,chiang2010intelligent}. To control overlap through the spread parameter, we generate clusters at a fixed distance to their closest neighboring cluster ($\tau = 1$) and study irregular cluster center placement separately where the distance to the closest neighboring cluster is set randomly within $[1, \tau]$. The factors, levels, and base levels (marked in \textbf{bold}) are detailed in \Cref{tab:synth-settings}, with visual examples in \Cref{fig:sythetic_data}. Additional details regarding the synthetic data are provided in Appendix~\ref{sec:app-experimentalSetting} and the data generation process is described in Appendix~\ref{sec:app-data}.

\subsection{Real-world Data} \label{sec:realdata}
We include real-world datasets to validate the findings from the synthetic data. Here, we use the ground truth labels as our evaluation reference. The characteristics of the real-world data are summarized in \Cref{tab:real-data-char}. As shown, the data exhibits substantial variability across the discussed factors, e.g., $k$ ranges between $[2, 100]$ and the density variation between $[1.04, 14.29]$.
Because real-world data is usually noisy and heterogeneous, isolating the cause of a method's behavior is challenging. Moreover, the ground truth labels may be impossible to recover by unsupervised methods, since the semantic labels often describe complex or even fragmented data structures. In \Cref{sec:app-experimentalResults} we report a supervised reference scores for each experiment, where a low score indicates that $k$-means and agglomerative clustering cannot capture the ground truth partition.

\begin{table}[t]
    \centering
    \caption{Characteristics of the real-world data. The ID acts as the identifier in the following experimental tables. Further details can be found in \Cref{app:realdata}.}
    \resizebox{\linewidth}{!}{
    \begin{tabular}{l| c c c c c c c c}
    \toprule
         & ID & Samples & Clusters & Features & Overlap & Dens. var. & Imbal. & Elong. \\
         \midrule
         Optdigits & \textbf{1} & $5620$ & $10$ & $64$ & $0.02$ & $1.49$ & $1.03$ & $8.26$ \\
         BBCSport & \textbf{2} & $737$ & $5$ & $1000$ & $0.05$ & $1.04$ & $2.65$ & $3.70$ \\
         Pendigits & \textbf{3} & $10992$ & $10$ & $16$ & $0.01$ & $2.45$ & $1.08$ & $6.29$ \\
         Soybean & \textbf{4} & $562$ & $15$ & $35$ & $0.15$ & $1.93$ & $4.60$ & $3.59$ \\
         Symbols & \textbf{5} & $1020$ & $6$ & $398$ & $0.04$ & $8.69$ & $1.12$ & $397.32$ \\
         Mult. Features & \textbf{6} & $2000$ & $10$ & $649$ & $0.03$ & $1.33$ & $1.00$ & $15.04$ \\
         Seeds & \textbf{7} & $210$ & $3$ & $7$ & $0.10$ & $1.06$ & $1.00$ & $4.93$ \\
         NrLetters & \textbf{8} & $10000$ & $72$ & $189$ & $0.00$ & $1.04$ & $1.38$ & $2.59$ \\
         BreastCancer & \textbf{9} & $569$ & $2$ & $30$ & $0.05$ & $1.35$ & $1.68$ & $10.15$ \\
         Coil100 & \textbf{10} & $7200$ & $100$ & $3072$ & $0.02$ & $14.29$ & $1.00$ & $24.07$ \\
         GeneExp & \textbf{11} & $801$ & $5$ & $20531$ & $0.00$ & $1.25$ & $3.85$ & $6.54$ \\
         \bottomrule
    \end{tabular}
    }
    \label{tab:real-data-char}
\end{table}

\subsection{Experimental Setting} \label{sec:setup}
\noindent\textbf{Methods.} In this benchmark, we consider a diverse set of approaches for determining $k$ (summarized in \Cref{tab:methods}) that are easy to parameterize, i.e., only requiring parameters such as the number of nearest neighbors $\kappa$ or a significance threshold $\alpha$ for splitting/merging. Our goal is to have a mix of methods that are interesting for practitioners because they are (1) easily available (e.g., through scikit-learn~\cite{scikit-learn}, ClustPy~\cite{clustpy}, Pyclustering~\cite{pyclustering} or kneeliverse~\cite{kneeliverse}), (2) established and highly influential (e.g., \texttt{Hartigan}, \texttt{GAP}, \texttt{BIC}, \texttt{Eigengap}, \texttt{STSC}), or were (3) recently proposed (e.g., \texttt{DISCO}, \texttt{Torque}, \texttt{UniForCE}). For all algorithms, we use default hyperparameters as mentioned in the respective papers if possible. Furthermore, we set $\kappa=5$ as similar values are often applied in the literature~\cite{disco,ester_dbscan}. We do not tune the parameters as without labels there is no principled way to do so, and this reflects a realistic use of the methods. Detailed information regarding the implementations and hyperparameter settings are provided in Appendix~\ref{sec:app-experimentalSetting}.

\noindent\textbf{Evaluation.} To reduce the impact of random variation, we perform repeated experiments at each factor level. Specifically, we generate $10$ datasets using different random seeds, and run each method $10$ times on every dataset. This captures variability arising from both the data-generation process and stochastic algorithm behavior, yielding more robust performance estimates than evaluations based on a single dataset or run. We measure the clustering quality using the Adjusted Rand Index (ARI)~\cite{hubert1985comparing}, which returns $1$ when the partition perfectly aligns with the ground truth. 

For post-hoc methods, we use candidate partitions from $k$-means and agglomerative clustering using single, average, complete, and Ward-linking for each $k \in \{1,\ldots,150\}$. Here, $k$-means is run $10$ times for each $k$ and we use the result with the lowest loss. Each method then identifies the best partition out of those $150 \cdot 5$ choices based on its underlying heuristic. Since elbow, CoD, and reference-based methods cannot handle multiple results with the same number of clusters, they first select the result with the lowest loss (i.e., WCSS) for each $k$\footnote{We use WCSS as agglomerative clustering has no natural loss. Note that using WCSS favors $k$-means-like solutions.}. Note that some CVIs (e.g., \texttt{SIL}) are not defined for $k=1$ and, therefore, cannot evaluate such partitions.
If the ground truth contains outliers, we compute the ARI ignoring those points, as most methods cannot assign specific outlier labels. For methods that can identify outliers, e.g., \texttt{HDBSCAN}, \texttt{MD-DBSCAN}, \texttt{MDL-RVQ}, \texttt{RIC}, and \texttt{SkinnyDip}, we assign them the label of the nearest inlier.

\subsection{Results} \label{sec:results}

In \Cref{tab:ranking}, we report the rankings of the methods per data factor. The ranks are computed considering the average ARI for each dataset (aggregating the $10$ repetitions) and then averaging the ranks over the factor levels (aggregating $10 \cdot \#\text{Levels}$ results) or real datasets. The methods are sorted by the combined rank, computed as the average of the $13$ individual ranks. Note that some runs are missing due to timeouts\footnote{Runs were terminated if they exceeded $5$ days.} or non-trivial errors, see \Cref{sec:app-experimentalResults}.

\begin{table*}[t]
\caption{Method rankings for each data factor (lower is better) with standard deviation in parentheses. Ranks are computed using ranks of average ARI results per dataset ($10$ results) that are averaged for each factor level ($10 \cdot \#Levels$ results). Tied methods receive the same rank and the next rank is skipped. `Combined' denotes the average over the other columns. The best rank for each setting is denoted in bold and methods with crashed or missing runs get the last rank.}
\label{tab:ranking}
\resizebox{\textwidth}{!}{
\begin{tabular}{l|lllllllllllll|l}
\toprule
 & Samples & Clusters & Features & Spread/Overlap & Irregularity & Density var. & Imbalance & Outliers & Elongation & Noise feat. & Non-Gauss. & No S. & Real data & Combined \\
\midrule
\cellcolor{intrinsic!15} Eigengap & {\bf 1.0 (0.0)} & 1.1 (0.8) & {\bf 1.2 (1.3)} & 15.3 (15.5) & {\bf 1.0 (0.0)} & 2.0 (3.6) & {\bf 1.0 (0.0)} & 7.4 (8.7) & 1.2 (0.8) & 20.7 (14.3) & 6.6 (6.4) & {\bf 1.0 (0.0)} & 20.4 (18.0) & 6.1 (7.6) \\
\cellcolor{intrinsic!15} HDBSCAN & {\bf 1.0 (0.0)} & 1.3 (2.6) & 10.5 (13.2) & 17.3 (13.1) & {\bf 1.0 (0.0)} & 6.5 (9.4) & {\bf 1.0 (0.0)} & 1.3 (1.8) & 3.3 (4.2) & 11.5 (10.7) & 11.2 (12.3) & 22.9 (1.5) & {\bf 5.8 (6.2)} & 7.3 (7.0) \\
\cellcolor{topdown!15} pDipMeans & 5.8 (12.6) & 1.1 (0.8) & 5.8 (6.9) & 18.0 (16.9) & {\bf 1.0 (0.0)} & 1.6 (1.9) & 8.1 (11.5) & 4.4 (6.4) & 8.8 (8.2) & 11.6 (6.2) & 12.1 (11.4) & {\bf 1.0 (0.0)} & 26.5 (10.1) & 8.1 (7.5) \\
\cellcolor{topdown!15} BayesianKMeans & 9.2 (13.7) & {\bf 1.0 (0.0)} & 26.9 (17.3) & 9.7 (7.6) & {\bf 1.0 (0.0)} & 4.4 (8.4) & 2.8 (5.9) & 7.1 (11.4) & 1.7 (1.8) & {\bf 4.1 (4.0)} & 10.8 (8.4) & {\bf 1.0 (0.0)} & 34.0 (19.2) & 8.7 (10.3) \\
\cellcolor{cvi!15} BIC & {\bf 1.0 (0.0)} & 1.1 (0.8) & 1.7 (1.6) & 1.9 (1.5) & {\bf 1.0 (0.0)} & 18.9 (12.4) & {\bf 1.0 (0.0)} & 12.7 (16.0) & 27.1 (11.9) & 16.2 (8.8) & 14.5 (16.3) & {\bf 1.0 (0.0)} & 17.5 (11.2) & 8.9 (9.2) \\
\cellcolor{topdown!15} XMeans-merge & {\bf 1.0 (0.0)} & 1.1 (0.8) & 3.0 (9.1) & 6.1 (5.6) & {\bf 1.0 (0.0)} & 1.5 (1.7) & 1.3 (2.2) & 20.1 (16.9) & 28.4 (12.5) & 18.6 (9.2) & 15.9 (16.1) & {\bf 1.0 (0.0)} & 18.0 (11.4) & 9.0 (9.7) \\
\cellcolor{elbow!15} NaiveElbow & {\bf 1.0 (0.0)} & 20.2 (19.3) & 1.7 (1.6) & 3.1 (3.0) & 11.7 (14.9) & 1.6 (1.9) & {\bf 1.0 (0.0)} & 12.7 (11.5) & 11.3 (8.4) & 9.4 (4.9) & {\bf 5.6 (4.8)} & 22.9 (1.5) & 16.8 (9.9) & 9.2 (7.6) \\
\cellcolor{elbow!15} Kneedle & {\bf 1.0 (0.0)} & 19.9 (19.1) & 1.7 (1.6) & 3.8 (3.9) & 11.7 (14.9) & 1.6 (1.9) & {\bf 1.0 (0.0)} & 11.3 (10.9) & 12.7 (9.1) & 9.5 (4.8) & 5.8 (5.0) & 22.9 (1.5) & 17.8 (9.2) & 9.3 (7.6) \\
\cellcolor{topdown!15} DipMeans & 5.0 (12.4) & 1.1 (0.8) & 11.7 (15.8) & 19.6 (18.0) & {\bf 1.0 (0.0)} & 1.6 (1.9) & 8.8 (12.1) & 1.6 (2.7) & 11.0 (12.0) & 26.9 (12.8) & 10.1 (12.3) & {\bf 1.0 (0.0)} & 21.8 (18.8) & 9.3 (8.8) \\
\cellcolor{simul!15} GAP & 1.7 (5.4) & 9.3 (15.4) & 8.8 (15.8) & 3.0 (3.7) & 5.8 (14.5) & 1.6 (1.9) & {\bf 1.0 (0.0)} & 27.0 (12.0) & 17.3 (11.8) & 27.5 (13.2) & 12.2 (13.5) & {\bf 1.0 (0.0)} & 10.9 (9.1) & 9.8 (9.2) \\
\cellcolor{intrinsic!15} ASC & {\bf 1.0 (0.0)} & 1.1 (0.8) & 9.3 (12.0) & 22.9 (17.5) & {\bf 1.0 (0.0)} & 6.7 (12.2) & {\bf 1.0 (0.0)} & 28.7 (13.4) & {\bf 1.1 (0.5)} & 19.1 (12.4) & 13.4 (14.0) & {\bf 1.0 (0.0)} & 23.4 (14.8) & 10.0 (10.3) \\
\cellcolor{topdown!15} XMeans-corrected & {\bf 1.0 (0.0)} & 3.3 (6.7) & 4.1 (10.5) & 6.4 (6.1) & 1.5 (4.0) & 4.7 (7.7) & 6.2 (9.2) & 20.1 (16.9) & 29.2 (12.9) & 18.8 (9.3) & 16.3 (16.6) & {\bf 1.0 (0.0)} & 18.1 (11.8) & 10.1 (9.2) \\
\cellcolor{topdown!15} XMeans & {\bf 1.0 (0.0)} & 3.3 (6.7) & 4.1 (10.5) & 6.4 (6.0) & 1.5 (4.0) & 4.7 (7.7) & 6.2 (9.2) & 20.5 (16.7) & 29.5 (13.0) & 21.5 (10.6) & 17.2 (17.8) & {\bf 1.0 (0.0)} & 20.9 (12.9) & 10.6 (9.8) \\
\cellcolor{bottomup!15} MDL-RVQ & 16.2 (19.9) & 9.3 (13.4) & 12.1 (15.5) & 3.6 (3.9) & {\bf 1.0 (0.0)} & 12.5 (11.7) & {\bf 1.0 (0.0)} & {\bf 1.0 (0.0)} & 23.8 (11.1) & 12.7 (11.4) & 14.0 (14.6) & 22.6 (1.7) & 22.6 (12.1) & 11.7 (8.3) \\
\cellcolor{intrinsic!15} Torque & 1.9 (5.2) & 8.6 (16.1) & 10.8 (12.5) & 19.3 (15.2) & 1.4 (3.5) & 4.3 (7.0) & 13.7 (14.4) & 19.8 (16.1) & 1.5 (3.5) & 7.9 (10.2) & 17.9 (18.2) & 22.9 (1.5) & 29.5 (17.4) & 12.3 (9.1) \\
\cellcolor{simul!15} WGAP & 4.8 (11.4) & 19.8 (20.3) & 8.1 (14.7) & 5.9 (7.0) & 13.6 (20.3) & 3.5 (8.2) & 3.4 (8.9) & 29.2 (13.0) & 20.1 (9.1) & 27.5 (13.2) & 13.0 (12.4) & {\bf 1.0 (0.0)} & 12.9 (11.4) & 12.5 (9.3) \\
\cellcolor{simul!15} GAP-full & 2.4 (7.6) & 8.4 (16.5) & 12.2 (16.0) & {\bf 1.4 (1.1)} & {\bf 1.0 (0.0)} & 21.8 (20.6) & {\bf 1.0 (0.0)} & 7.6 (13.7) & 33.8 (15.0) & 22.7 (11.6) & 16.7 (19.3) & 11.3 (10.6) & 27.3 (12.9) & 12.9 (10.8) \\
\cellcolor{intrinsic!15} ADPC & {\bf 1.0 (0.0)} & 1.1 (0.8) & 13.3 (15.6) & 14.9 (12.3) & 11.3 (14.8) & 4.1 (6.7) & 4.2 (9.0) & 29.3 (13.8) & 8.9 (7.0) & 21.9 (14.8) & 15.6 (11.1) & 22.9 (1.5) & 21.4 (15.4) & 13.1 (9.1) \\
\cellcolor{cvi!15} SIL & {\bf 1.0 (0.0)} & {\bf 1.0 (0.0)} & 12.5 (14.6) & 13.9 (13.8) & 11.3 (14.8) & 2.6 (4.7) & 4.9 (9.4) & 31.2 (15.6) & 10.9 (12.5) & 27.6 (13.6) & 9.9 (9.4) & 22.9 (1.5) & 20.2 (17.2) & 13.1 (9.9) \\
\cellcolor{cvi!15} AIC & 11.5 (13.9) & 10.6 (12.1) & 2.3 (4.2) & 2.6 (5.7) & 6.2 (11.2) & 33.2 (13.8) & 5.8 (10.4) & 5.1 (7.4) & 32.9 (13.7) & 16.8 (10.5) & 15.7 (19.9) & {\bf 1.0 (0.0)} & 29.5 (9.6) & 13.3 (11.7) \\
\cellcolor{cvi!15} CH & {\bf 1.0 (0.0)} & 1.8 (5.5) & 17.1 (16.1) & 12.8 (11.9) & {\bf 1.0 (0.0)} & 1.6 (1.9) & {\bf 1.0 (0.0)} & 28.2 (12.7) & 18.5 (16.3) & 25.9 (14.3) & 21.8 (15.2) & 22.9 (1.5) & 23.1 (12.0) & 13.6 (10.8) \\
\cellcolor{cvi!15} SIL-simpl & 7.8 (15.4) & {\bf 1.0 (0.0)} & 15.1 (18.7) & 15.8 (16.4) & 10.5 (14.1) & {\bf 1.3 (1.3)} & {\bf 1.0 (0.0)} & 23.8 (17.9) & 13.4 (14.1) & 27.1 (13.1) & 7.7 (8.4) & 22.9 (1.5) & 30.4 (15.9) & 13.7 (10.0) \\
\cellcolor{cvi!15} DBCV & 6.4 (13.0) & 3.5 (8.1) & 11.2 (12.8) & 19.8 (14.5) & 13.8 (15.3) & 12.1 (12.8) & {\bf 1.0 (0.0)} & 17.1 (19.2) & 16.6 (18.0) & 19.9 (15.2) & 15.1 (13.5) & 22.9 (1.5) & 31.1 (16.6) & 14.6 (8.2) \\
\cellcolor{intrinsic!15} DPA & 22.8 (15.1) & 14.9 (13.9) & 16.2 (12.4) & 21.8 (11.4) & 15.0 (14.4) & 15.5 (12.6) & 11.7 (13.9) & 11.2 (11.3) & 11.9 (9.4) & 18.6 (13.1) & 25.7 (10.1) & 10.6 (10.9) & 13.4 (11.2) & 16.1 (4.8) \\
\cellcolor{intrinsic!15} STSC & 5.8 (11.7) & 19.9 (15.4) & 13.1 (14.7) & 13.7 (12.6) & 30.3 (13.2) & 27.3 (16.7) & 21.1 (17.0) & 4.1 (8.5) & 6.5 (9.3) & 19.7 (12.1) & 7.9 (9.8) & 22.9 (1.5) & 20.6 (11.1) & 16.4 (8.5) \\
\cellcolor{topdown!15} GMeans & 14.4 (16.6) & 17.3 (14.7) & 24.8 (12.4) & 13.9 (12.1) & 10.5 (14.4) & 17.0 (13.1) & 15.1 (14.1) & 23.0 (7.9) & 11.3 (9.4) & 29.7 (10.7) & 22.7 (9.5) & 11.2 (10.5) & 13.6 (8.4) & 17.3 (6.0) \\
\cellcolor{var!15} Hartigan & 5.2 (12.8) & 15.9 (20.5) & 19.2 (16.3) & 17.4 (14.1) & 8.7 (15.1) & 11.7 (18.8) & 29.2 (19.4) & 28.4 (12.2) & 27.7 (17.2) & 23.3 (14.0) & 22.0 (14.0) & 22.9 (1.5) & 20.5 (13.3) & 19.4 (7.5) \\
\cellcolor{cvi!15} DUNN & 9.6 (14.7) & 8.6 (13.7) & 16.9 (15.4) & 21.9 (15.0) & 10.5 (15.6) & 20.5 (11.1) & 1.4 (3.5) & 27.9 (16.7) & 27.0 (18.8) & 25.4 (12.0) & 22.4 (15.9) & 22.9 (1.5) & 37.2 (13.5) & 19.4 (9.7) \\
\cellcolor{cvi!15} DISCO & 8.1 (13.2) & 7.5 (13.3) & 23.3 (18.0) & 29.8 (20.4) & 17.3 (16.1) & 23.5 (11.4) & 4.6 (10.2) & 32.9 (14.0) & 12.5 (12.2) & 29.5 (14.0) & 20.8 (18.6) & 22.9 (1.5) & 35.5 (16.6) & 20.6 (10.1) \\
\cellcolor{elbow!15} L-Method & 17.4 (16.1) & 30.3 (15.9) & 18.1 (12.0) & 16.1 (11.1) & 4.9 (10.9) & 28.9 (6.9) & 31.9 (8.4) & 13.4 (12.2) & 26.2 (7.2) & 13.3 (8.8) & 25.1 (10.5) & 22.9 (1.5) & 20.9 (7.3) & 20.7 (7.8) \\
\cellcolor{bottomup!15} UniForCE & 19.6 (18.4) & 20.9 (15.8) & 20.7 (16.0) & 30.4 (8.3) & 26.6 (12.3) & 36.1 (1.8) & 28.6 (8.8) & 11.2 (13.2) & 16.9 (10.1) & 32.7 (5.1) & 17.9 (9.1) & {\bf 1.0 (0.0)} & 16.5 (15.2) & 21.5 (9.5) \\
\cellcolor{simul!15} DD-WGAP & 15.4 (20.1) & 23.9 (20.9) & 23.0 (16.0) & 20.8 (14.8) & 22.9 (19.2) & 15.3 (18.3) & 26.0 (19.4) & 25.5 (10.1) & 31.7 (14.2) & 14.8 (10.3) & 19.4 (13.3) & 22.9 (1.5) & 20.0 (11.2) & 21.7 (4.8) \\
\cellcolor{intrinsic!15} OPTICS & 24.1 (17.3) & 24.1 (14.8) & 31.8 (15.3) & 25.8 (12.2) & 22.0 (15.9) & 25.5 (12.1) & 21.6 (15.4) & 16.9 (11.4) & 20.1 (8.3) & 16.8 (10.8) & 29.8 (8.0) & 15.8 (10.0) & 19.6 (14.8) & 22.6 (4.9) \\
\cellcolor{bottomup!15} RIC & 22.5 (22.0) & 25.2 (20.9) & 34.8 (17.6) & 31.2 (15.6) & 7.0 (13.5) & 34.2 (6.8) & 33.0 (6.9) & 6.6 (12.8) & 18.3 (11.9) & 20.4 (13.5) & 30.9 (15.7) & {\bf 1.0 (0.0)} & 29.4 (17.8) & 22.6 (11.5) \\
\cellcolor{var!15} Jump & 15.9 (20.5) & 17.1 (21.9) & 26.1 (18.9) & 22.0 (16.1) & 3.5 (8.4) & 37.2 (16.4) & 35.6 (18.5) & 7.4 (13.2) & 35.7 (15.9) & 16.6 (11.1) & 35.4 (13.8) & 22.9 (1.5) & 26.9 (11.1) & 23.2 (11.0) \\
\cellcolor{intrinsic!15} MD-DBSCAN & 26.7 (14.5) & 27.6 (11.4) & 28.9 (7.8) & 34.8 (4.4) & 27.8 (9.3) & 26.9 (4.0) & 27.6 (9.4) & 25.2 (5.7) & 14.8 (10.9) & 28.0 (12.5) & 16.8 (16.5) & 12.3 (11.7) & 25.5 (15.3) & 24.9 (6.3) \\
\cellcolor{intrinsic!15} AP & 26.4 (21.0) & 25.3 (15.9) & 28.1 (10.7) & 25.6 (11.3) & 35.3 (16.8) & 32.0 (8.6) & 32.2 (9.7) & 14.6 (12.2) & 27.6 (7.8) & 12.3 (10.3) & 34.4 (8.5) & 22.9 (1.5) & 28.2 (6.4) & 26.5 (6.9) \\
\cellcolor{elbow!15} Menger & 38.3 (5.1) & 38.4 (2.1) & 28.9 (10.4) & 27.8 (10.8) & 36.3 (4.9) & 32.1 (4.4) & 37.2 (2.5) & 15.2 (13.8) & 26.9 (6.9) & 15.9 (11.2) & 25.0 (11.9) & 22.9 (1.5) & 19.1 (7.6) & 28.0 (8.2) \\
\cellcolor{cvi!15} DB & 33.0 (5.7) & 31.9 (6.9) & 29.8 (14.5) & 31.6 (15.7) & 19.0 (15.5) & 21.0 (10.5) & 27.4 (6.8) & 30.5 (13.7) & 29.4 (14.3) & 34.7 (7.7) & 24.2 (18.0) & 22.9 (1.5) & 32.8 (16.1) & 28.3 (5.0) \\
\cellcolor{topdown!15} SkinnyDip-Tailored & 38.2 (3.3) & 36.2 (7.0) & 38.4 (6.3) & 37.4 (3.4) & 33.9 (5.4) & 35.5 (3.7) & 36.6 (2.2) & 30.0 (5.0) & 30.3 (6.4) & 8.5 (13.9) & 33.3 (9.0) & 8.2 (10.0) & 36.4 (9.5) & 31.0 (10.4) \\
\cellcolor{topdown!15} SkinnyDip-Uni & 38.5 (6.2) & 34.4 (14.4) & 35.2 (14.9) & 37.6 (7.7) & 31.7 (12.4) & 41.0 (3.0) & 39.4 (2.0) & 24.9 (11.9) & 31.3 (8.6) & 15.2 (13.7) & 31.6 (12.1) & 8.3 (10.2) & 34.8 (7.7) & 31.1 (9.7) \\
\cellcolor{topdown!15} PGMeans & 40.2 (2.2) & 40.0 (5.5) & 39.9 (2.1) & 36.0 (5.0) & 40.0 (3.1) & 40.2 (2.8) & 39.6 (1.9) & 33.0 (4.7) & 32.7 (7.2) & 27.2 (8.2) & 27.2 (10.1) & 1.9 (4.0) & 26.8 (11.0) & 32.7 (10.7) \\
\cellcolor{topdown!15} SpecialK & 40.0 (3.9) & 36.8 (16.8) & 31.5 (8.4) & 36.9 (5.3) & 40.6 (4.1) & 37.7 (3.4) & 41.0 (1.4) & 38.7 (3.3) & 29.3 (8.8) & 29.4 (8.4) & 35.7 (8.9) & {\bf 1.0 (0.0)} & 34.8 (11.5) & 33.3 (10.5) \\
\cellcolor{cvi!15} BIC-xmeans & 40.0 (5.2) & 39.6 (8.2) & 24.1 (22.0) & 39.0 (7.6) & 47.4 (1.4) & 41.0 (2.9) & 46.5 (1.5) & 13.9 (17.9) & 44.6 (1.9) & 26.9 (11.8) & 36.5 (14.3) & 22.9 (1.5) & 21.0 (14.2) & 34.1 (10.9) \\
\cellcolor{cvi!15} AIC-xmeans & 40.0 (5.2) & 39.6 (8.2) & 31.4 (20.3) & 39.0 (7.6) & 47.4 (1.4) & 41.0 (2.9) & 46.5 (1.5) & 13.9 (17.9) & 44.6 (1.9) & 24.4 (13.3) & 36.5 (14.3) & 22.9 (1.5) & 28.6 (9.8) & 35.1 (10.1) \\
\cellcolor{elbow!15} DFDT & 43.2 (3.9) & 36.1 (16.0) & 35.6 (9.5) & 30.9 (12.4) & 45.2 (1.8) & 45.1 (0.9) & 42.6 (1.3) & 33.9 (6.0) & 38.9 (4.4) & 28.6 (10.3) & 37.4 (5.8) & 22.9 (1.5) & 18.0 (13.7) & 35.3 (8.4) \\
\cellcolor{cvi!15} CVNN & 46.0 (3.4) & 39.0 (17.2) & 34.2 (16.2) & 34.9 (12.2) & 28.4 (21.2) & 47.9 (0.9) & 47.3 (1.7) & 36.0 (6.3) & 44.5 (4.6) & 31.7 (10.4) & 42.0 (9.0) & 22.9 (1.5) & 29.0 (13.0) & 37.2 (8.0) \\
\cellcolor{simul!15} GAP* & 46.5 (4.3) & 36.6 (19.9) & 41.3 (8.1) & 40.7 (10.5) & 45.5 (3.2) & 47.9 (2.1) & 45.6 (3.9) & 40.1 (4.8) & 47.4 (2.5) & 35.2 (7.7) & 38.1 (15.2) & {\bf 1.0 (0.0)} & 40.1 (9.8) & 38.9 (12.1) \\
\cellcolor{cvi!15} S\_Dbw & 44.6 (3.5) & 37.9 (16.7) & 38.9 (10.1) & 43.5 (5.8) & 45.6 (2.1) & 46.4 (1.2) & 44.9 (2.0) & 39.7 (4.4) & 43.9 (5.2) & 39.3 (9.5) & 41.4 (6.5) & 22.9 (1.5) & 41.0 (7.8) & 40.8 (6.0) \\
\cellcolor{intrinsic!15} MeanShift & 48.3 (2.4) & 41.0 (17.1) & 45.3 (4.5) & 43.5 (5.7) & 47.0 (2.4) & 49.0 (0.8) & 48.4 (1.6) & 40.4 (5.2) & 48.2 (1.7) & 36.5 (8.6) & 47.0 (3.4) & 2.1 (4.9) & 37.8 (11.4) & 41.1 (12.5) \\
\bottomrule
\end{tabular}
}
\end{table*}

We can see that methods from diverse categories (ACMs, elbow methods, and CVIs) populate the top ranks: \texttt{Eigengap}, \texttt{HDBSCAN}, \texttt{pDipMeans}, \texttt{BayesianKMeans}, \texttt{BIC}, \texttt{XMeans-merge}, \texttt{NaiveElbow}. In contrast, \texttt{MeanShift}, \texttt{S\_Dbw}, \texttt{GAP*}, \texttt{CVNN}, and \texttt{DFDT} rank the lowest, some only work well on very simple data ($k=2$ or $d=2$). We get a similar ranking using normalized mutual information (NMI)~\cite{nmi} or unsupervised clustering accuracy (ACC)~\cite{acc} as the evaluation metric (see Appendix~\ref{sec:app-experimentalResults}); the top-2 are always \texttt{Eigengap} and \texttt{HDBSCAN} and the top-10 always include \texttt{pDipMeans}, \texttt{BayesianKMeans}, \texttt{BIC}, \texttt{XMeans-merge}, and \texttt{GAP}.

No method performs well across the benchmark, thus the rank should not be used as the only selection criteria. Methods have different inductive biases, making their performance dependent on the dataset’s characteristics. This trade-off is consistent with Kleinberg’s impossibility theorem stating that no clustering function can simultaneously satisfy all ideal axiomatic properties \cite{kleinberg2002impossibility}. 

\Cref{tab:compact_ari} summarizes the model performance separately for each factor level and method. Here, we compare the average ARI across the $100$ results (only $10$ for the real data) with the average reference results, which correspond to the best ARI (using the ground truth) considering the $5 \cdot 150$ $k$-means and agglomerative partitions per dataset repetition. For post-hoc methods, it serves as a performance upper bound, whereas automatic methods may exceed it. 

A method is classified as better (\ccmark) when its performance was at least $0.05$ above the reference with 95\% confidence and as worse (\xmark) when it was at least $0.05$ below. Otherwise, no meaningful difference was found (\cmark)\footnote{More than $5$ noise features lead to approximately random results for the ARI reference, so all methods are marked as good.}. We also report the results for finding the correct $k$ in \Cref{tab:compact_k}. Here, (\ccmark) indicates a perfect match with the ground truth, while (\cmark) allows an error of $\pm 2$ and we denote a systematic error of at least 2 with (\tridown) denoting under-prediction and (\triup) over-prediction. We evaluate the methods in terms of ARI in addition to $k$, since a correct estimate of $k$ alone does not necessarily indicate a good clustering solution \cite{gurrutxaga2011standard}.

\begin{table*}[t]
\caption{
Summary of model performance regarding each factor and level. Filled circle (\ccmark): the mean ARI was at least $0.05$ above the reference (candidate clustering result with maximum ARI) with $95\%$ confidence. Cross (\xmark): the mean ARI was at least $0.05$ below the reference. Open circle (\cmark): no difference. A dash denotes a missing result due to exceptions or runtime constraints.
}
\label{tab:compact_ari}
\setlength{\tabcolsep}{.4pt}
\resizebox{\textwidth}{!}{
\begin{tabular}{
l @{\hspace{2pt}}| @{\hspace{2pt}}% The row label
  % 2. Inject space before each major group using @{\hspace{12pt}}
  cccccc @{\hspace{6pt}} % clusters (6 cols)
  cccccc @{\hspace{6pt}} % samples (6 cols)
  cccccc @{\hspace{6pt}} % features (6 cols)
  cccccc @{\hspace{6pt}} % variance (6 cols)
  cccccc @{\hspace{6pt}} % regularity (6 cols)
  cccccc @{\hspace{6pt}} % density (6 cols)
  cccccc @{\hspace{6pt}} % unbalance (6 cols)
  cccccc @{\hspace{6pt}} % outliers (6 cols)
  cccccc @{\hspace{6pt}} % elongation (6 cols)
  cccccc @{\hspace{6pt}} % noise-dims (6 cols)
  cccccc  @{\hspace{6pt}} % non-Gaussian (6 cols)
  cc     @{\hspace{6pt}} % one-cluster (2 cols)
  ccccccccccc % real data (11 cols)
  }
\toprule
 & 
 \multicolumn{6}{c}{Samples\hspace*{6pt}} & \multicolumn{6}{c}{Clusters\hspace*{6pt}} & \multicolumn{6}{c}{Features\hspace*{6pt}} & \multicolumn{6}{c}{Spread/Overlap\hspace*{6pt}} & \multicolumn{6}{c}{Irregularity\hspace*{6pt}} &
 \multicolumn{6}{c}{Density var.\hspace*{6pt}} & \multicolumn{6}{c}{Imbalance\hspace*{6pt}} & \multicolumn{6}{c}{Outliers\hspace*{6pt}} & \multicolumn{6}{c}{Elongation\hspace*{6pt}} & \multicolumn{6}{c}{Noise feat.\hspace*{6pt}} & \multicolumn{6}{c}{Non-Gauss.\hspace*{6pt}} & \multicolumn{2}{c}{No S.\hspace*{6pt}} & \multicolumn{11}{c}{Real data} \\
& 20 & 50 & 100 & 250 & 500 & 1k
& 2 & 5 & 10 & 20 & 50 & 100 
& 2 & 10 & 20 & 50 & 200 & 500 
& .05 & .1 & .15 & .2 & .3 & .4 
& 1 & 2 & 4 & 6 & 8 & 10 
& 1 & 2 & 3 & 4 & 5 & 6 
& 1 & 2 & 4 & 6 & 8 & 10 
& 0 & .1 & .2 & .5 & 1 & 2
& 1 & 2 & 4 & 6 & 8 & 10 
& 0 & 1 & 2 & 5 & 10 & 20 
& C & R & S & N & M & D
& G & U
& 1 & 2 & 3 & 4 & 5 & 6 & 7 & 8 & 9 & 10 & 11 \\
\bottomrule
\end{tabular}
}
\end{table*}

\begin{table*}[t]
\caption{Did the method find the correct $k$? Markers: correct $k$ in at least 90\% of the runs (\ccmark), correct $k \pm 2$ (\cmark), systematic under-prediction by 2 in at least 90 \% of the runs (\tridown), and over-prediction by 2 (\triup).}
\label{tab:compact_k}
\setlength{\tabcolsep}{.4pt}
\resizebox{\textwidth}{!}{
\begin{tabular}{
l @{\hspace{2pt}}| @{\hspace{2pt}}% The row label
  % 2. Inject space before each major group using @{\hspace{12pt}}
  cccccc @{\hspace{6pt}} % clusters (6 cols)
  cccccc @{\hspace{6pt}} % samples (6 cols)
  cccccc @{\hspace{6pt}} % features (6 cols)
  cccccc @{\hspace{6pt}} % variance (6 cols)
  cccccc @{\hspace{6pt}} % regularity (6 cols)
  cccccc @{\hspace{6pt}} % density (6 cols)
  cccccc @{\hspace{6pt}} % unbalance (6 cols)
  cccccc @{\hspace{6pt}} % outliers (6 cols)
  cccccc @{\hspace{6pt}} % elongation (6 cols)
  cccccc @{\hspace{6pt}} % noise-dims (6 cols)
  cccccc  @{\hspace{6pt}} % non-Gaussian (6 cols)
  cc     @{\hspace{6pt}} % one-cluster (2 cols)
  ccccccccccc % real data (11 cols)
  }
\toprule
 & 
 \multicolumn{6}{c}{Samples\hspace*{6pt}} & \multicolumn{6}{c}{Clusters\hspace*{6pt}} & \multicolumn{6}{c}{Features\hspace*{6pt}} & \multicolumn{6}{c}{Spread/Overlap\hspace*{6pt}} & \multicolumn{6}{c}{Irregularity\hspace*{6pt}} &
 \multicolumn{6}{c}{Density var.\hspace*{6pt}} & \multicolumn{6}{c}{Imbalance\hspace*{6pt}} & \multicolumn{6}{c}{Outliers\hspace*{6pt}} & \multicolumn{6}{c}{Elongation\hspace*{6pt}} & \multicolumn{6}{c}{Noise feat.\hspace*{6pt}} & \multicolumn{6}{c}{Non-Gauss.\hspace*{6pt}} & \multicolumn{2}{c}{No S.\hspace*{6pt}} & \multicolumn{11}{c}{Real data} \\
& 20 & 50 & 100 & 250 & 500 & 1k
& 2 & 5 & 10 & 20 & 50 & 100 
& 2 & 10 & 20 & 50 & 200 & 500 
& .05 & .1 & .15 & .2 & .3 & .4 
& 1 & 2 & 4 & 6 & 8 & 10 
& 1 & 2 & 3 & 4 & 5 & 6 
& 1 & 2 & 4 & 6 & 8 & 10 
& 0 & .1 & .2 & .5 & 1 & 2
& 1 & 2 & 4 & 6 & 8 & 10 
& 0 & 1 & 2 & 5 & 10 & 20 
& C & R & S & N & M & D
& G & U
& 1 & 2 & 3 & 4 & 5 & 6 & 7 & 8 & 9 & 10 & 11 \\
\bottomrule
\end{tabular}
}
\end{table*}

\section{Discussion and Best Practices}
\label{sec:discussion}

The results presented in \Cref{tab:compact_ari} demonstrate that all methods have shortcomings and need to be applied with care. In this section, we discuss our results and provide practical guidelines.

From the elbow methods, the \texttt{NaiveElbow} and \texttt{Kneedle} deliver the best solutions, performing well in many scenarios. However, in accordance with \citet{schubert2023stop}, our results show that they produce subpar results if the data contains many clusters ($k>20$). The performance of most elbow methods degrades when the cluster placement is irregular and all struggle when dealing with real-world data. Moreover, they tend to find many clusters in pure noise, indicating that an elbow is not good evidence of a structure. Thus, we would apply elbow methods with caution. Notably, \texttt{Menger} and \texttt{DFDT} fail on most of the tested scenarios and are not recommended.

We see that the Silhouette methods perform similarly. Considering the reduced computational cost of \texttt{SIL-simpl}, it can be a good alternative. However, it performs worse with small $n$ and on some real-world data. \texttt{BIC} outperforms \texttt{AIC} in most scenarios, and should be preferred. The variants \texttt{BIC-xmeans} and \texttt{AIC-xmeans} are among the worst performers; surprisingly the performance of the original \texttt{XMeans} is less affected by the incorrect BIC definition. As \texttt{BIC-xmeans} and \texttt{AIC-xmeans} are usually overestimating the number of clusters, this is probably due to \texttt{XMeans} reaching its stopping criterion early. Of the different GAP-variants the original formulation performs the best overall. \texttt{GAP-full} can offer better performance when $k \geq 50$ or when outliers are present. Yet, it is clearly inferior considering real data and the runtime (see \Cref{tab:runtime}). Of the \texttt{XMeans} variants, we recommend \texttt{XMeans-merge} which was overall one of the best performing methods, however the difference to \texttt{XMeans-corrected} is small. All variants perform poorly on anisotropic data. \texttt{BIC} produces similar results (see \Cref{sec:app-relationship}), but generating the candidate solutions can be slow with large $n$. Considering methods based on the Dip-test, \texttt{pDipMeans} dominates \texttt{DipMeans} when dealing with high-dimensional data or noise features. However, \texttt{DipMeans} wins in the outlier setting.

Among post-hoc methods, \texttt{BIC} and the Silhouette methods are among the top performers, which is consistent with previous benchmarks  \cite{chicco2025silhouette,simpson2026benchmarking,arbelaitz2013extensive}.
Specifically, on low-dimensional data ($d < 50$) and with limited overlap, the Silhouette methods perform well. For $d \geq 50$, \texttt{BIC} is more suitable. When the number of clusters is small ($k \leq 20$), \texttt{NaiveElbow} and \texttt{GAP} are also effective.

In general, most post-hoc methods do not work well with an\-iso\-tropic clusters which can be explained by fact that many assume $k$-means-like clusters. From the CVIs proposed for density-based clusters \texttt{DBCV} and \texttt{DISCO} perform the best, which are the only methods handling the DENSIRED clusters and elongation level up to $q=6$ and $q=8$, respectively. However, \texttt{DBCV} and \texttt{DISCO} do not perform well on most non-Gaussian settings and scale poorly on the number of samples, making them ill-suited on large datasets. 

\texttt{S\_Dbw} and \texttt{CVNN} perform poorly across the benchmark, indicating systematic defects in their definitions. For \texttt{CVNN}, we found that using the mean instead of the sum for the compactness score can lead to noticeably better results. The \texttt{fpc}~\cite{hennig2026fpc} package proposes a similar fix by computing compactness as the average of all within-cluster distances. For \texttt{S\_Dbw}, we noticed that changing the density range from $\frac{1}{k}\sqrt{\sum_{j \in [k]}||\sigma^2(C_j, \mu_j)||_2}$ to $\frac{1}{k}\sum_{j \in [k]}||\sqrt{\sigma^2(C_j, \mu_j)}||_2$ better captures the true average cluster range, leading to fewer empty density queries. Similarly, the \texttt{S\_Dbw}\footnote{\url{https://github.com/alashkov83/S_Dbw}} package uses standard deviations instead of variances throughout the computations.

When dealing with elongated clusters, ACMs achieve substantially better performance, with \texttt{BayesianKMeans}, \texttt{Eigengap}, \texttt{ASC},  \texttt{STSC}, \texttt{HDBSCAN}, and \texttt{Torque} all delivering good results. ACM's can also generally handle complex non-Gaussian structures. Specifically, \texttt{HDBSCAN}, \texttt{Eigengap}, and \texttt{STSC} work well. However, they have problems when dealing with many features ($d>50$) or overlap ($\sigma > 0.3$). Density-based methods also have issues with uniform clusters which can hold isolated points within the structures that might be treated as their own clusters.

\noindent\textbf{Recommendations for practitioners.}
If a dataset has many features, i.e., $d \geq 50$, the performance of many CVIs, such as the Silhouette methods, \texttt{CH}, \texttt{DB}, \texttt{DBCV} and \texttt{DISCO}, declines notably. In these cases the post-hoc methods \texttt{BIC}, and \texttt{GAP} or the ACMs \texttt{Eigengap} and \texttt{XMeans} variants are more suitable. However, all of them are sensitive to noisy features. \texttt{Kneedle} is therefore another good contender.
If one suspects that a dataset contains noisy, potentially irrelevant features, \texttt{SkinnyDip-Tailored} is a good choice, even though its performance is meagerly overall. Also \texttt{BayesianKMeans} is somewhat robust, but its performance declines notably as the number of noise features increased, whereas \texttt{Skinny\-Dip-Tailored} was unaffected by the noise (see \Cref{tab:noise_dim}).

If one expects outliers, \texttt{HDBSCAN} is a good choice as it can handle them intrinsically. However, \texttt{Eigengap} and \texttt{pDipMeans} are also robust. With high cluster size imbalance \texttt{XMeans-merge}, \texttt{Eigengap}, \texttt{HDBSCAN}, \texttt{BIC}, \texttt{GAP}, and \texttt{SIL-simpl} provide good results across all experiments. 
If the main task is a correct identification of $k$ and clustering quality is less important, \texttt{UniForCE} shows strong performances, receiving good estimates for $8$ out of $11$ real-world datasets.
\texttt{HDBSCAN} was the strongest contender considering real data. Its main downside is overlap, which causes clusters to merge. Surprisingly, it performs poorly when dealing with rectangular-shaped clusters or with no-structure data. \texttt{BayesianKMeans} provides good results for low-dimensional datasets ($d < 20$) in most settings. However, it had scaling issues with the high-dimensional real data. 

Considering computational complexities (see \Cref{app:complexitiesAndRuntime}), \texttt{XMeans-merge} and \texttt{BIC} are good options as they provide good results in many settings and scale linearly with the number of samples, features, and clusters. Thus, they are applicable even to large, high-dimensional datasets.

\noindent\textbf{Recommendations for method developers.}
Our benchmark provides a solid foundation for testing novel $k$-estimation methods. When a procedure is developed, it can be integrated into our benchmark to directly identify its strengths and weaknesses. Our study also shows the importance of considering ACMs as many perform better than post-hoc methods. Future research on ACMs can help mitigate the weaknesses of existing approaches.

\noindent\textbf{Limitations.} Our synthetic analysis consists primarily of Gaussian clusters with different characteristics of varying complexity. Therefore, it is intended not as a representative of real-world clustering problems, but as a controlled framework for analyzing method behavior. Our ranking may favor methods that assume Gaussian-like cluster structures and should thus be interpreted cautiously. Moreover, the data generation process is rather homogeneous as the minimum distance between cluster centers is fixed by default, which may favor certain methods (see Irregularity in \Cref{tab:compact_ari}). 

\section{Outlook}
\label{sec:outlook}

There are several promising directions to expand the scope and impact of this benchmark study.

\noindent\textbf{Algorithmic and experimental extensions.}
Beyond the methods evaluated in this study, numerous other post-hoc and automatic methods exist to determine $k$. A valuable future direction would be to continually integrate such techniques into our framework to maintain a comprehensive, open-access database of results.
Furthermore, several of the evaluated methods could be adapted to handle more complex cluster structures. For instance, \texttt{BIC} and \texttt{XMeans} could be coupled with a GMM accounting for full covariance matrices rather than assuming spherical clusters. 

Future work could also investigate the interacting effects of different data factors, e.g., elongation with cluster imbalance. \Cref{tab:hardness} shows an example of such an experiment, where we progressively increase the cluster count, dimensionality, spread, cluster placement irregularity, density and cluster size variations. Here, \texttt{NaiveElbow}, \texttt{Kneedle}, \texttt{GAP}, \texttt{GMeans}, and \texttt{MDL-RVQ} are quite robust.

\noindent\textbf{Automatic pre-processing and AutoML.}
A logical next step toward a high-quality, fully automated determination of the number of clusters is to integrate pre-processing steps, including feature transformation, dimensionality reduction, and outlier detection. Here, one could extend our study with approaches from the field of automated machine learning (AutoML) for clustering~\cite{poulakis2024survey}.

\noindent\textbf{Deep clustering.}
In deep clustering determining the number of clusters is even more challenging. Since deep clustering methods jointly optimize feature representations and cluster assignments, the embedding is actively shaped to minimize a clustering objective. Consequently, post-hoc $k$-estimation methods can become highly unreliable or entirely meaningless \cite{wang2025deep}. 
Many existing approaches incorporate automatic clustering mechanisms, such as bottom-up (e.g., DipDECK~\cite{dipdeck}, UNSEEN~\cite{unseen}) and intrinsic strategies (e.g., SCDE~\cite{scde}, DDC~\cite{ddc}, SHADE~\cite{shade2024}, DeepDPM~\cite{Deepdpm}, DPPC~\cite{dppc}). Meanwhile, AutoProPos~\cite{autopropos} uses an extended Silhouette to infer $k$. Benchmarking how these automatic deep clustering approaches perform across heterogeneous domains remains an open and highly relevant future direction.

\section{Conclusion}
\label{sec:conclusion}

We presented a systematic benchmark of post-hoc and automatic methods for estimating the number of clusters. We proposed a comprehensive test suite to test their robustness across diverse data challenges. Our empirical results highlight key weaknesses across methods, enabling us to formulate precise guidelines based on characteristics of the data at hand. In particular, we demonstrated that no single method consistently outperforms its competitors across all test settings. For instance, we observe strong performance from \texttt{BIC}, \texttt{Eigengap}, and \texttt{XMeans} when dealing with high-dimensional data, whereas \texttt{HDBSCAN}, \texttt{SIL}, and \texttt{DipMeans} prove more robust in the presence of outliers. Automatic clustering methods frequently outperform post-hoc approaches, highlighting a critical gap in prior benchmarks. Our open benchmark is not only suitable for evaluating existing methods, but provides a rigorous baseline for evaluating future $k$-estimation techniques against established procedures under diverse data conditions.

% Acknowledgements should only appear in the accepted version.
\section*{Acknowledgements}

We thank Kenichi Kurihara for the \texttt{BayesianKMeans} code.

We thank the Technology Industries of Finland Centennial Foundation, the Helsinki Institute for Information Technology HIIT, and the Research Council of Finland, grants 368654, 345704 (FCAI), and 364226 (VILMA) for funding. We further thank the Finnish Computing Competence Infrastructure (FCCI) and CSC – IT Center for Science, Finland – for computational and data storage resources. The authors acknowledge the research environment provided by ELLIS Institute Finland.

\bibliography{bibliography}

@article{aghayengejeh2026predefined,
  author={Aghayengejeh, Nazila Pourhaji and Balafar, M. A. and Tanha, Jafar and Selver, M. Alper},
  journal={IEEE Transactions on Knowledge and Data Engineering}, 
  title={Beyond Predefined Clusters: A Comprehensive Review of Clustering Methods for Unknown Numbers of Clusters}, 
  year={2026},
  volume={38},
  number={7},
  pages={4121-4138},
  doi={10.1109/TKDE.2026.3680286}}

@article{pegado-bardayo2024review,
  title = {A Review of Unsupervised K-Value Selection Techniques in Clustering Algorithms},
  author = {{Pegado-Bardayo}, Ana and {Lorenzo-Espejo}, Antonio and Mu{\~n}uzuri, Jes{\'u}s and {Escudero-Santana}, Alejandro},
  year = {2024},
  month = {aug},
  journal = {Journal of Industrial Engineering and Management},
  volume = {17},
  number = {3},
  pages = {641--649},
  issn = {2013-0953},
  doi = {10.3926/jiem.6791}
}

@article{yuan2019research,
  title = {Research on {k}-Value Selection Method of {k}-Means Clustering Algorithm},
  author = {Yuan, Chunhui and Yang, Haitao},
  year = {2019},
  month = {jun},
  journal = {J},
  volume = {2},
  number = {2},
  pages = {226--235},
  publisher = {Multidisciplinary Digital Publishing Institute},
  issn = {2571-8800}
}

@article{chicco2025silhouette,
  title = {The {{Silhouette}} Coefficient and the {{Davies-Bouldin}} Index Are More Informative than {{Dunn}} Index, {{Calinski-Harabasz}} Index, {{Shannon}} Entropy, and {{Gap}} Statistic for Unsupervised Clustering Internal Evaluation of Two Convex Clusters},
  author = {Chicco, Davide and Campagner, Andrea and Spagnolo, Andrea and Ciucci, Davide and Jurman, Giuseppe},
  year = {2025},
  journal = {PeerJ Computer Science},
  volume = {11},
  pages = {e3309},
  publisher = {PeerJ Inc.},
  issn = {2376-5992},
  doi = {10.7717/peerj-cs.3309}
}

@article{xu2016reviews,
  title = {Reviews on {{Determining}} the {{Number}} of {{Clusters}}},
  author = {Xu, Shuo and Qiao, Xiaodong and Zhu, Lijun and Zhang, Yunliang and Xue, Chunxiang and Li, Lin},
  year = {2016},
  month = {jul},
  journal = {Applied Mathematics \& Information Sciences},
  volume = {10},
  number = {4},
  pages = {1493--1512},
  issn = {1935-0090, 2325-0399},
  doi = {10.18576/amis/100428}
}

@article{steinley2011choosing,
  title = {Choosing the Number of Clusters in {{K-means}} Clustering.},
  author = {Steinley, Douglas and Brusco, Michael J.},
  year = {2011},
  journal = {Psychological methods},
  volume = {16},
  number = {3},
  pages = {285},
  publisher = {American Psychological Association},
  url = {https://psycnet.apa.org/record/2011-13404-001}
}

@article{schubert2023stop,
  title = {Stop Using the Elbow Criterion for K-Means and How to Choose the Number of Clusters Instead},
  author = {Schubert, Erich},
  year = {2023},
  month = {jul},
  journal = {ACM SIGKDD Explorations Newsletter},
  volume = {25},
  number = {1},
  pages = {36--42},
  issn = {1931-0145},
  doi = {10.1145/3606274.3606278}
}

@article{arbelaitz2013extensive,
  title = {An Extensive Comparative Study of Cluster Validity Indices},
  author = {Arbelaitz, Olatz and Gurrutxaga, Ibai and Muguerza, Javier and P{\'e}rez, Jes{\'u}s M. and Perona, I{\~n}igo},
  year = {2013},
  month = {jan},
  journal = {Pattern Recognition},
  volume = {46},
  number = {1},
  pages = {243--256},
  issn = {0031-3203},
  doi = {10.1016/j.patcog.2012.07.021}
}

@article{gurrutxaga2011standard,
  title = {Towards a Standard Methodology to Evaluate Internal Cluster Validity Indices},
  author = {Gurrutxaga, Ibai and Muguerza, Javier and Arbelaitz, Olatz and P{\'e}rez, Jes{\'u}s M. and Mart{\'i}n, Jos{\'e} I.},
  year = {2011},
  month = {feb},
  journal = {Pattern Recognition Letters},
  volume = {32},
  number = {3},
  pages = {505--515},
  issn = {0167-8655},
  doi = {10.1016/j.patrec.2010.11.006}
}

@article{ikotun2025cluster,
  title = {Cluster Validity Indices for Automatic Clustering: {{A}} Comprehensive Review},
  shorttitle = {Cluster Validity Indices for Automatic Clustering},
  author = {Ikotun, Abiodun M. and Habyarimana, Faustin and Ezugwu, Absalom E.},
  year = {2025},
  journal = {Heliyon},
  volume = {11},
  number = {2},
  pages = {e41953},
  issn = {2405-8440},
  doi = {10.1016/j.heliyon.2025.e41953}
}

@article{hassan2024atoz,
  title = {From {{A-to-Z}} Review of Clustering Validation Indices},
  author = {Hassan, Bryar A. and Tayfor, Noor Bahjat and Hassan, Alla A. and Ahmed, Aram M. and Rashid, Tarik A. and Abdalla, Naz N.},
  year = {2024},
  month = {oct},
  journal = {Neurocomputing},
  volume = {601},
  pages = {128198},
  issn = {0925-2312},
  doi = {10.1016/j.neucom.2024.128198}
}

@article{gupta2018fast,
  title = {Fast Automatic Estimation of the Number of Clusters from the Minimum Inter-Center Distance for {{k}}-Means Clustering},
  author = {Gupta, Avisek and Datta, Shounak and Das, Swagatam},
  year = {2018},
  month = {dec},
  journal = {Pattern Recognition Letters},
  volume = {116},
  pages = {72--79},
  issn = {0167-8655},
  doi = {10.1016/j.patrec.2018.09.003}
}

@article{chiang2010intelligent,
  title = {Intelligent {{Choice}} of the {{Number}} of {{Clusters}} in {{K-Means Clustering}}: {{An Experimental Study}} with {{Different Cluster Spreads}}},
  shorttitle = {Intelligent {{Choice}} of the {{Number}} of {{Clusters}} in {{K-Means Clustering}}},
  author = {Chiang, Mark Ming-Tso and Mirkin, Boris},
  year = {2010},
  journal = {Journal of Classification},
  volume = {27},
  number = {1},
  pages = {3--40},
  issn = {1432-1343},
  doi = {10.1007/s00357-010-9049-5}
}

@article{ikotun2025benchmarking,
  title = {Benchmarking Validity Indices for Evolutionary {{K-means}} Clustering Performance},
  author = {Ikotun, Abiodun M. and Habyarimana, Faustin and Ezugwu, Absalom E.},
  year = {2025},
  journal = {Scientific Reports},
  volume = {15},
  number = {1},
  pages = {21842},
  publisher = {Nature Publishing Group},
  issn = {2045-2322},
  doi = {10.1038/s41598-025-08473-6}
}

@article{simpson2026benchmarking,
author = {Simpson, Connor and Campello, Ricardo J. G. B. and Stojanovski, Elizabeth},
title = {Benchmarking of Clustering Validity Measures Revisited},
journal = {Statistical Analysis and Data Mining: An ASA Data Science Journal},
volume = {19},
number = {1},
pages = {e70061},
doi = {https://doi.org/10.1002/sam.70061},
year = {2026}
}

@article{charrad2014nbclust,
  title = {{{NbClust}}: {{An R Package}} for {{Determining}} the {{Relevant Number}} of {{Clusters}} in a {{Data Set}}},
  shorttitle = {{{NbClust}}},
  author = {Charrad, Malika and Ghazzali, Nadia and Boiteau, V{\'e}ronique and Niknafs, Azam},
  year = {2014},
  month = {nov},
  journal = {Journal of Statistical Software},
  volume = {61},
  pages = {1--36},
  issn = {1548-7660},
  doi = {10.18637/jss.v061.i06}
}

@misc{bai2025graphbased,
  title = {A {{Graph-based Approach}} to {{Estimating}} the {{Number}} of {{Clusters}} in {{High-dimensional Settings}}},
  author = {Bai, Yichuan and Chu, Lynna},
  year = {2025},
  month = {jun},
  number = {arXiv:2402.15600},
  eprint = {2402.15600},
  primaryclass = {stat.ME},
  publisher = {arXiv},
  doi = {10.48550/arXiv.2402.15600},
  archiveprefix = {arXiv}
}

@article{milligan1985examination,
  title = {An Examination of Procedures for Determining the Number of Clusters in a Data Set},
  author = {Milligan, Glenn W. and Cooper, Martha C.},
  year = {1985},
  month = {jun},
  journal = {Psychometrika},
  volume = {50},
  number = {2},
  pages = {159--179},
  issn = {1860-0980},
  doi = {10.1007/BF02294245}
}

@article{silhouetteScore,
  title={Silhouettes: a graphical aid to the interpretation and validation of cluster analysis},
  author={Rousseeuw, Peter J},
  journal={Journal of computational and applied mathematics},
  volume={20},
  pages={53--65},
  year={1987},
  publisher={Elsevier}
}

@article{daviesBouldin,
  author       = {David L. Davies and
                  Donald W. Bouldin},
  title        = {A Cluster Separation Measure},
  journal      = {{IEEE} Trans. Pattern Anal. Mach. Intell.},
  volume       = {1},
  number       = {2},
  pages        = {224--227},
  year         = {1979},
  url          = {https://doi.org/10.1109/TPAMI.1979.4766909},
  doi          = {10.1109/TPAMI.1979.4766909},
}

@article{calinskiHarabasz,
  title={A dendrite method for cluster analysis},
  author={Cali{\'n}ski, Tadeusz and Harabasz, Jerzy},
  journal={Communications in Statistics-theory and Methods},
  volume={3},
  number={1},
  pages={1--27},
  year={1974},
  publisher={Taylor \& Francis}
}

@article{dunnIndex,
author = {J. C. Dunn},
title = {A Fuzzy Relative of the ISODATA Process and Its Use in Detecting Compact Well-Separated Clusters},
journal = {Journal of Cybernetics},
volume = {3},
number = {3},
pages = {32--57},
year = {1973},
publisher = {Taylor \& Francis},
doi = {10.1080/01969727308546046},
}

@article{cvnn,
  author       = {Yanchi Liu and
                  Zhongmou Li and
                  Hui Xiong and
                  Xuedong Gao and
                  Junjie Wu and
                  Sen Wu},
  title        = {Understanding and Enhancement of Internal Clustering Validation Measures},
  journal      = {{IEEE} Trans. Cybern.},
  volume       = {43},
  number       = {3},
  pages        = {982--994},
  year         = {2013},
  url          = {https://doi.org/10.1109/TSMCB.2012.2220543},
  doi          = {10.1109/TSMCB.2012.2220543},
}

@inproceedings{simplSilhouetteAnalysis,
  author       = {Fei Wang and
                  Hector{-}Hugo Franco{-}Penya and
                  John D. Kelleher and
                  John Pugh and
                  Robert J. Ross},
  title        = {An Analysis of the Application of Simplified Silhouette to the Evaluation
                  of k-means Clustering Validity},
  booktitle    = {Machine Learning and Data Mining in Pattern Recognition - 13th International
                  Conference, {MLDM} 2017, New York, NY, USA, July 15-20, 2017, Proceedings},
  series       = {Lecture Notes in Computer Science},
  pages        = {291--305},
  publisher    = {Springer},
  year         = {2017},
  url          = {https://doi.org/10.1007/978-3-319-62416-7\_21},
  doi          = {10.1007/978-3-319-62416-7\_21},
}

@inproceedings{simplSilhouette,
  author       = {Eduardo R. Hruschka and
                  Leandro Nunes de Castro and
                  Ricardo J. G. B. Campello},
  title        = {Evolutionary Algorithms for Clustering Gene-Expression Data},
  booktitle    = {Proceedings of the 4th {IEEE} International Conference on Data Mining
                  {(ICDM} 2004), 1-4 November 2004, Brighton, {UK}},
  pages        = {403--406},
  publisher    = {{IEEE} Computer Society},
  year         = {2004},
  url          = {https://doi.org/10.1109/ICDM.2004.10073},
  doi          = {10.1109/ICDM.2004.10073},
}

@inproceedings{kneedle,
  author       = {Ville Satopaa and
                  Jeannie R. Albrecht and
                  David Irwin and
                  Barath Raghavan},
  title        = {Finding a "Kneedle" in a Haystack: Detecting Knee Points in System
                  Behavior},
  booktitle    = {{ICDCS} Workshops},
  pages        = {166--171},
  organization    = {{IEEE}},
  year         = {2011}
}

@inproceedings{dbcv,
  author       = {Davoud Moulavi and
                  Pablo A. Jaskowiak and
                  Ricardo J. G. B. Campello and
                  Arthur Zimek and
                  J{\"{o}}rg Sander},
  title        = {Density-Based Clustering Validation},
  booktitle    = {Proceedings of the 2014 {SIAM} International Conference on Data Mining,
                  Philadelphia, Pennsylvania, USA, April 24-26, 2014},
  pages        = {839--847},
  publisher    = {{SIAM}},
  year         = {2014},
  url     = {https://doi.org/10.1137/1.9781611973440.96},
  doi          = {10.1137/1.9781611973440.96},
}

@article{disco,
  title = {Internal {{Evaluation}} of {{Density-Based Clusterings}} with {{Noise}}},
  author = {Beer, Anna and Krieger, Lena and Weber, Pascal and Ritzert, Martin and Assent, Ira and Plant, Claudia},
  year = 2026,
  month = apr,
  journal = {International Conference on Learning Representations},
  volume = {2026},
  pages = {86149--86172},
  url = {https://proceedings.iclr.cc/paper_files/paper/2026/hash/8ab1d14d822936a9bf95a012640c70bd-Abstract-Conference.html}
}

@inproceedings{Sdbw,
  author       = {Maria Halkidi and
                  Michalis Vazirgiannis},
  title        = {Clustering Validity Assessment: Finding the Optimal Partitioning of
                  a Data Set},
  booktitle    = {Proceedings of the 2001 {IEEE} International Conference on Data Mining,
                  29 November - 2 December 2001, San Jose, California, {USA}},
  pages        = {187--194},
  publisher    = {{IEEE} Computer Society},
  year         = {2001},
  url          = {https://doi.org/10.1109/ICDM.2001.989517},
  doi          = {10.1109/ICDM.2001.989517},
}

@article{gapStatistic,
  title={Estimating the number of clusters in a data set via the gap statistic},
  author={Tibshirani, Robert and Walther, Guenther and Hastie, Trevor},
  journal={Journal of the royal statistical society: series b (statistical methodology)},
  volume={63},
  number={2},
  pages={411--423},
  year={2001},
  publisher={Wiley Online Library}
}

@misc{nonLogGap,
  title = {A Comparison of {{Gap}} Statistic Definitions with and without Logarithm Function},
  author = {Mohajer, Mojgan and Englmeier, Karl-Hans and Schmid, Volker J.},
  journal = {arXiv.org},
  url = {https://arxiv.org/abs/1103.4767v1},
  year={2011}
}

@inproceedings{xmeans,
  author       = {Dan Pelleg and
                  Andrew W. Moore},
  title        = {X-means: Extending K-means with Efficient Estimation of the Number
                  of Clusters},
  booktitle    = {Proceedings of the Seventeenth International Conference on Machine
                  Learning {(ICML} 2000), Stanford University, Stanford, CA, USA, June
                  29 - July 2, 2000},
  pages        = {727--734},
  publisher    = {Morgan Kaufmann},
  year         = {2000},
}

@inproceedings{xmeansMerge,
  author       = {Tsunenori Ishioka},
  title        = {An Expansion of X-Means for Automatically Determining the Optimal
                  Number of Clusters - Progressive Iterations of K-Means and
                  Merging of the Clusters},
  booktitle    = {{IASTED} International Conference on Computational Intelligence, Calgary,
                  Alberta, Canada, July 4-6, 2005},
  pages        = {91--96},
  publisher    = {{IASTED/ACTA} Press},
  year         = {2005},
}

@misc{bicCorrected,
  author       = {Bob Hancock and Dan Frank and Anthony Foglia and Ralph Yozzo},
  title        = {Notes on Bayesian Information Criterion Calculation for X-Means Clustering},
    year = {2012},
    url = {https://github.com/bobhancock/goxmeans/blob/master/doc/BIC_notes.pdf},
    note = {Accessed: 2026-07-27}
}

@article{aic,
  title={A new look at the statistical model identification},
  author={Akaike, Hirotugu},
  journal={IEEE transactions on automatic control},
  volume={19},
  number={6},
  pages={716--723},
  year={1974},
  publisher={Ieee}
}

@article{bic,
  title = {Estimating the {{Dimension}} of a {{Model}}},
  author = {Schwarz, Gideon},
  year = 1978,
  journal = {The Annals of Statistics},
  volume = {6},
  number = {2},
  eprint = {2958889},
  eprinttype = {jstor},
  pages = {461--464},
  publisher = {Institute of Mathematical Statistics},
  issn = {0090-5364},
}

@inproceedings{pgmeans,
  author       = {Yu Feng and
                  Greg Hamerly},
  title        = {PG-means: learning the number of clusters in data},
  booktitle    = {Advances in Neural Information Processing Systems 19, Proceedings
                  of the Twentieth Annual Conference on Neural Information Processing
                  Systems, Vancouver, British Columbia, Canada, December 4-7, 2006},
  pages        = {393--400},
  publisher    = {{MIT} Press},
  year         = {2006},
  url          = {https://proceedings.neurips.cc/paper/2006/hash/a9986cb066812f440bc2bb6e3c13696c-Abstract.html},
}

@article{meanshift,
  author       = {Yizong Cheng},
  title        = {Mean Shift, Mode Seeking, and Clustering},
  journal      = {{IEEE} Trans. Pattern Anal. Mach. Intell.},
  volume       = {17},
  number       = {8},
  pages        = {790--799},
  year         = {1995},
  url          = {https://doi.org/10.1109/34.400568},
  doi          = {10.1109/34.400568},
}

@inproceedings{gmeans,
  author       = {Greg Hamerly and
                  Charles Elkan},
  title        = {Learning the k in k-means},
  booktitle    = {Advances in Neural Information Processing Systems 16 [Neural Information
                  Processing Systems, {NIPS} 2003, December 8-13, 2003, Vancouver and
                  Whistler, British Columbia, Canada]},
  pages        = {281--288},
  publisher    = {{MIT} Press},
  year         = {2003},
  url          = {https://proceedings.neurips.cc/paper/2003/hash/234833147b97bb6aed53a8f4f1c7a7d8-Abstract.html},
}

@article{bischofMDL,
  author       = {Horst Bischof and
                  Ales Leonardis and
                  Alexander Selb},
  title        = {{MDL} Principle for Robust Vector Quantisation},
  journal      = {Pattern Anal. Appl.},
  volume       = {2},
  number       = {1},
  pages        = {59--72},
  year         = {1999},
  url          = {https://doi.org/10.1007/s100440050015},
  doi          = {10.1007/S100440050015},
}

@inproceedings{dipmeans,
  author       = {Argyris Kalogeratos and
                  Aristidis Likas},
  title        = {Dip-means: an incremental clustering method for estimating the number
                  of clusters},
  booktitle    = {Advances in Neural Information Processing Systems 25: 26th Annual
                  Conference on Neural Information Processing Systems 2012. Proceedings
                  of a meeting held December 3-6, 2012, Lake Tahoe, Nevada, United States},
  pages        = {2402--2410},
  year         = {2012},
  url          = {https://proceedings.neurips.cc/paper/2012/hash/a8240cb8235e9c493a0c30607586166c-Abstract.html},
}

@inproceedings{projectedDipmeans,
  author       = {Theofilos Chamalis and
                  Aristidis Likas},
  title        = {The Projected Dip-means Clustering Algorithm},
  booktitle    = {Proceedings of the 10th Hellenic Conference on Artificial Intelligence,
                  {SETN} 2018, Patras, Greece, July 09-12, 2018},
  pages        = {14:1--14:7},
  publisher    = {{ACM}},
  year         = {2018},
  url          = {https://doi.org/10.1145/3200947.3201008},
  doi          = {10.1145/3200947.3201008},
}

@inproceedings{specialK,
  author       = {Sibylle Hess and
                  Wouter Duivesteijn},
  title        = {k Is the Magic Number - Inferring the Number of Clusters Through Nonparametric
                  Concentration Inequalities},
  booktitle    = {Machine Learning and Knowledge Discovery in Databases - European Conference,
                  {ECML} {PKDD} 2019, W{\"{u}}rzburg, Germany, September 16-20,
                  2019, Proceedings, Part {I}},
  series       = {Lecture Notes in Computer Science},
  pages        = {257--273},
  publisher    = {Springer},
  year         = {2019},
  url          = {https://doi.org/10.1007/978-3-030-46150-8\_16},
  doi          = {10.1007/978-3-030-46150-8\_16},
}

@article{dpc,
  title={Clustering by fast search and find of density peaks},
  author={Rodriguez, Alex and Laio, Alessandro},
  journal={science},
  volume={344},
  number={6191},
  pages={1492--1496},
  year={2014},
  publisher={American Association for the Advancement of Science}
}

@inproceedings{hdbscan,
  author       = {Ricardo J. G. B. Campello and
                  Davoud Moulavi and
                  J{\"{o}}rg Sander},
  title        = {Density-Based Clustering Based on Hierarchical Density Estimates},
  booktitle    = {Advances in Knowledge Discovery and Data Mining, 17th Pacific-Asia
                  Conference, {PAKDD} 2013, Gold Coast, Australia, April 14-17, 2013,
                  Proceedings, Part {II}},
  series       = {Lecture Notes in Computer Science},
  pages        = {160--172},
  publisher    = {Springer},
  year         = {2013},
  url          = {https://doi.org/10.1007/978-3-642-37456-2\_14},
  doi          = {10.1007/978-3-642-37456-2\_14},
}

@inproceedings{shade2024,
  author       = {Anna Beer and
                  Pascal Weber and
                  Lukas Miklautz and
                  Collin Leiber and
                  Walid Durani and
                  Christian B{\"{o}}hm and
                  Claudia Plant},
  title        = {SHADE: Deep Density-based Clustering},
  booktitle    = {{IEEE} International Conference on Data Mining, {ICDM} 2024, Abu Dhabi,
                  United Arab Emirates, December 9-12, 2024},
  pages        = {675--680},
  publisher    = {{IEEE}},
  year         = {2024},
  url     = {https://doi.org/10.1109/ICDM59182.2024.00075},
  doi          = {10.1109/ICDM59182.2024.00075},
}

@inproceedings{dipdeck,
  author       = {Collin Leiber and
                  Lena G. M. Bauer and
                  Benjamin Schelling and
                  Christian B{\"{o}}hm and
                  Claudia Plant},
  title        = {Dip-based Deep Embedded Clustering with k-Estimation},
  booktitle    = {{KDD} '21: The 27th {ACM} {SIGKDD} Conference on Knowledge Discovery
                  and Data Mining, Virtual Event, Singapore, August 14-18, 2021},
  pages        = {903--913},
  publisher    = {{ACM}},
  year         = {2021},
  url          = {https://doi.org/10.1145/3447548.3467316},
  doi          = {10.1145/3447548.3467316},
}

@article{ddc,
  author       = {Yazhou Ren and
                  Ni Wang and
                  Mingxia Li and
                  Zenglin Xu},
  title        = {Deep density-based image clustering},
  journal      = {Knowl. Based Syst.},
  volume       = {197},
  pages        = {105841},
  year         = {2020},
  url          = {https://doi.org/10.1016/j.knosys.2020.105841},
  doi          = {10.1016/J.KNOSYS.2020.105841},
}

@inproceedings{scde,
  author       = {Liang Duan and
                  Charu C. Aggarwal and
                  Shuai Ma and
                  Saket Sathe},
  title        = {Improving Spectral Clustering with Deep Embedding and Cluster Estimation},
  booktitle    = {2019 {IEEE} International Conference on Data Mining, {ICDM} 2019,
                  Beijing, China, November 8-11, 2019},
  pages        = {170--179},
  publisher    = {{IEEE}},
  year         = {2019},
  url          = {https://doi.org/10.1109/ICDM.2019.00027},
  doi          = {10.1109/ICDM.2019.00027},
}

@inproceedings{Deepdpm,
  author       = {Meitar Ronen and
                  Shahaf E. Finder and
                  Oren Freifeld},
  title        = {DeepDPM: Deep Clustering With an Unknown Number of Clusters},
  booktitle    = {{IEEE/CVF} Conference on Computer Vision and Pattern Recognition,
                  {CVPR} 2022, New Orleans, LA, USA, June 18-24, 2022},
  pages        = {9851--9860},
  publisher    = {{IEEE}},
  year         = {2022},
  url          = {https://doi.org/10.1109/CVPR52688.2022.00963},
  doi          = {10.1109/CVPR52688.2022.00963},
}

@inproceedings{unseen,
  author       = {Collin Leiber and
                  Niklas Strau{\ss} and
                  Matthias Schubert and
                  Thomas Seidl},
  title        = {Dying Clusters Is All You Need - Deep Clustering With an Unknown Number
                  of Clusters},
  booktitle    = {{IEEE} International Conference on Data Mining, {ICDM} 2024 - Workshops,
                  Abu Dhabi, United Arab Emirates, December 9, 2024},
  pages        = {726--733},
  publisher    = {{IEEE}},
  year         = {2024},
  url          = {https://doi.org/10.1109/ICDMW65004.2024.00100},
  doi          = {10.1109/ICDMW65004.2024.00100},
}

@article{dppc,
  author       = {An Xiao and
                  Hanting Chen and
                  Tianyu Guo and
                  Qinghua Zhang and
                  Yunhe Wang},
  title        = {Deep Plug-and-Play Clustering with Unknown Number of Clusters},
  journal      = {Trans. Mach. Learn. Res.},
  volume       = {2023},
  year         = {2023},
  url          = {https://openreview.net/forum?id=6rbcq0qacA},
}

@inproceedings{ric,
  author       = {Christian B{\"{o}}hm and
                  Christos Faloutsos and
                  Jia{-}Yu Pan and
                  Claudia Plant},
  title        = {Robust information-theoretic clustering},
  booktitle    = {Proceedings of the Twelfth {ACM} {SIGKDD} International Conference
                  on Knowledge Discovery and Data Mining, Philadelphia, PA, USA, August
                  20-23, 2006},
  pages        = {65--75},
  publisher    = {{ACM}},
  year         = {2006},
  url          = {https://doi.org/10.1145/1150402.1150414},
  doi          = {10.1145/1150402.1150414},
}

@inproceedings{skinnydip,
  author       = {Samuel Maurus and
                  Claudia Plant},
  title        = {Skinny-dip: Clustering in a Sea of Noise},
  booktitle    = {Proceedings of the 22nd {ACM} {SIGKDD} International Conference on
                  Knowledge Discovery and Data Mining, San Francisco, CA, USA, August
                  13-17, 2016},
  pages        = {1055--1064},
  publisher    = {{ACM}},
  year         = {2016},
  url          = {https://doi.org/10.1145/2939672.2939740},
  doi          = {10.1145/2939672.2939740},
}

@inproceedings{optics,
  author       = {Mihael Ankerst and
                  Markus M. Breunig and
                  Hans{-}Peter Kriegel and
                  J{\"{o}}rg Sander},
  title        = {{OPTICS:} Ordering Points To Identify the Clustering Structure},
  booktitle    = {{SIGMOD} 1999, Proceedings {ACM} {SIGMOD} International Conference
                  on Management of Data, June 1-3, 1999, Philadelphia, Pennsylvania,
                  {USA}},
  pages        = {49--60},
  publisher    = {{ACM} Press},
  year         = {1999},
  url          = {https://doi.org/10.1145/304182.304187},
  doi          = {10.1145/304182.304187},
}

@article{adpc,
  title={Fast clustering using adaptive density peak detection},
  author={Wang, Xiao-Feng and Xu, Yifan},
  journal={Statistical methods in medical research},
  volume={26},
  number={6},
  pages={2800--2811},
  year={2017},
  publisher={SAGE Publications Sage UK: London, England}
}

@article{dpcSurvey,
  author       = {Yizhang Wang and
                  Jiaxin Qian and
                  Muhammad Hassan and
                  Xinyu Zhang and
                  Tao Zhang and
                  Chao Yang and
                  Xingxing Zhou and
                  Fengjin Jia},
  title        = {Density peak clustering algorithms: {A} review on the decade 2014-2023},
  journal      = {Expert Syst. Appl.},
  volume       = {238},
  number       = {Part {A}},
  pages        = {121860},
  year         = {2024},
  url          = {https://doi.org/10.1016/j.eswa.2023.121860},
  doi          = {10.1016/J.ESWA.2023.121860},
}

@article{apclustering,
  title={Clustering by passing messages between data points},
  author={Frey, Brendan J and Dueck, Delbert},
  journal={science},
  volume={315},
  number={5814},
  pages={972--976},
  year={2007},
  publisher={American Association for the Advancement of Science}
}

@book{hartiganIndex,
  title={Clustering algorithms},
  author={Hartigan, John A},
  year={1975},
  publisher={John Wiley \& Sons, Inc.}
}

@article{vendramin2010relative,
  title = {Relative Clustering Validity Criteria: {A} Comparative Overview},
  shorttitle = {Relative Clustering Validity Criteria},
  author = {Vendramin, Lucas and Campello, Ricardo J. G. B. and Hruschka, Eduardo R.},
  year = 2010,
  journal = {Statistical Analysis and Data Mining: The ASA Data Science Journal},
  volume = {3},
  number = {4},
  pages = {209--235},
  issn = {1932-1872},
  doi = {10.1002/sam.10080}
}

@inproceedings{karanikola2021comparative,
  title = {A Comparative Study of Validity Indices on Estimating the Optimal Number of Clusters},
  booktitle = {International Conference on Information, Intelligence, Systems \& Applications ({IISA})},
  author = {Karanikola, Aikaterini and Liapis, Charalampos M. and Kotsiantis, Sotiris},
  year = {2021},
  month = {jul},
  pages = {1--8},
  doi = {10.1109/IISA52424.2021.9555497}
}

@article{bayesianKMeans,
  title = {Bayesian K-{{Means}} as a ``{{Maximization-Expectation}}'' {{Algorithm}}},
  author = {Kurihara, Kenichi and Welling, Max},
  year = {2009},
  month = {apr},
  journal = {Neural Computation},
  volume = {21},
  number = {4},
  pages = {1145--1172},
  issn = {0899-7667},
  doi = {10.1162/neco.2008.12-06-421}
}

@article{hartigan1985dip,
  title = {The {{Dip Test}} of {{Unimodality}}},
  author = {Hartigan, J. A. and Hartigan, P. M.},
  year = {1985},
  journal = {The Annals of Statistics},
  volume = {13},
  number = {1},
  eprint = {2241144},
  eprinttype = {jstor},
  pages = {70--84},
  publisher = {Institute of Mathematical Statistics},
  issn = {0090-5364},
  url = {https://www.jstor.org/stable/2241144}
}

@inproceedings{ester_dbscan,
  author       = {Martin Ester and
                  Hans{-}Peter Kriegel and
                  J{\"{o}}rg Sander and
                  Xiaowei Xu},
  title        = {A Density-Based Algorithm for Discovering Clusters in Large Spatial
                  Databases with Noise},
  booktitle    = {Proceedings of the Second International Conference on Knowledge Discovery
                  and Data Mining (KDD-96), Portland, Oregon, {USA}},
  pages        = {226--231},
  publisher    = {{AAAI} Press},
  year         = {1996},
  url          = {http://www.aaai.org/Library/KDD/1996/kdd96-037.php},
}

@article{weightedGap,
  title={Determining the number of clusters using the weighted gap statistic},
  author={Yan, Mingjin and Ye, Keying},
  journal={Biometrics},
  volume={63},
  number={4},
  pages={1031--1037},
  year={2007},
  publisher={Oxford University Press}
}

@article{miller1956magical,
  title = {The Magical Number Seven, plus or Minus Two: {{Some}} Limits on Our Capacity for Processing Information.},
  shorttitle = {The Magical Number Seven, plus or Minus Two},
  author = {Miller, George A.},
  year = {1956},
  month = {mar},
  journal = {Psychological Review},
  volume = {63},
  number = {2},
  pages = {81--97},
  issn = {1939-1471, 0033-295X},
  doi = {10.1037/h0043158},
  urldate = {2026-06-24}
}

@article{cowan2001magical,
  title = {The Magical Number 4 in Short-Term Memory: {{A}} Reconsideration of Mental Storage Capacity},
  shorttitle = {The Magical Number 4 in Short-Term Memory},
  author = {Cowan, Nelson},
  year = {2001},
  month = {feb},
  journal = {Behavioral and Brain Sciences},
  volume = {24},
  number = {1},
  pages = {87--114},
  issn = {0140-525X, 1469-1825},
  doi = {10.1017/S0140525X01003922},
  urldate = {2026-06-24},
  copyright = {https://www.cambridge.org/core/terms}
}

@article{pyclustering,
    doi         = {10.21105/joss.01230},
    url         = {https://doi.org/10.21105/joss.01230},
    year        = {2019},
    month       = {apr},
    publisher   = {The Open Journal},
    volume      = {4},
    number      = {36},
    pages       = {1230},
    author      = {Andrei Novikov},
    title       = {PyClustering: Data Mining Library},
    journal     = {Journal of Open Source Software}
}

@inproceedings{lmethod,
  author       = {Stan Salvador and
                  Philip Chan},
  title        = {Determining the Number of Clusters/Segments in Hierarchical Clustering/Segmentation
                  Algorithms},
  booktitle    = {16th {IEEE} International Conference on Tools with Artificial Intelligence
                  {(ICTAI} 2004), 15-17 November 2004, Boca Raton, FL, {USA}},
  pages        = {576--584},
  publisher    = {{IEEE} Computer Society},
  year         = {2004},
  url          = {https://doi.org/10.1109/ICTAI.2004.50},
  doi          = {10.1109/ICTAI.2004.50},
}

@article{kneeliverse,
  author       = {M{\'{a}}rio Antunes and
                  Tyler Estro and
                  Pranav Bhandari and
                  Anshul Gandhi and
                  Geoff Kuenning and
                  Yifei Liu and
                  Carl A. Waldspurger and
                  Avani Wildani and
                  Erez Zadok},
  title        = {Kneeliverse: {A} universal knee-detection library for performance
                  curves},
  journal      = {SoftwareX},
  volume       = {30},
  pages        = {102161},
  year         = {2025},
  url          = {https://doi.org/10.1016/j.softx.2025.102161},
  doi          = {10.1016/J.SOFTX.2025.102161},
}

@inproceedings{dfdt,
  title={Knee/elbow estimation based on first derivative threshold},
  author={Antunes, M{\'a}rio and Gomes, Diogo and Aguiar, Rui L},
  booktitle={2018 IEEE Fourth International Conference on Big Data Computing Service and Applications (BigDataService)},
  pages={237--240},
  year={2018},
  organization={IEEE}
}

@article{hubert1985comparing,
author={Hubert, Lawrence
and Arabie, Phipps},
title={Comparing partitions},
journal={Journal of Classification},
year={1985},
month={Dec},
day={01},
volume={2},
number={1},
pages={193-218},
issn={1432-1343},
doi={10.1007/BF01908075},
}

@article{ridler1978picture,
  title={Picture thresholding using an iterative selection method},
  author={Ridler, Thomas Wilhelm and Calvard, S and others},
  journal={IEEE Trans. Syst. Man Cybern},
  volume={8},
  number={8},
  pages={630--632},
  year={1978}
}

@article{dpa,
  author       = {Maria d'Errico and
                  Elena Facco and
                  Alessandro Laio and
                  Alex Rodriguez},
  title        = {Automatic topography of high-dimensional data sets by non-parametric
                  density peak clustering},
  journal      = {Inf. Sci.},
  volume       = {560},
  pages        = {476--492},
  year         = {2021},
  url          = {https://doi.org/10.1016/j.ins.2021.01.010},
  doi          = {10.1016/J.INS.2021.01.010},
}

@article{torque,
  author       = {Jie Yang and
                  Chin{-}Teng Lin},
  title        = {Autonomous Clustering by Fast Find of Mass and Distance Peaks},
  journal      = {{IEEE} Trans. Pattern Anal. Mach. Intell.},
  volume       = {47},
  number       = {7},
  pages        = {5336--5349},
  year         = {2025},
  url          = {https://doi.org/10.1109/TPAMI.2025.3535743},
  doi          = {10.1109/TPAMI.2025.3535743},
}

@inproceedings{beer2023connecting,
  author       = {Anna Beer and
                  Andrew Draganov and
                  Ellen Hohma and
                  Philipp Jahn and
                  Christian M. M. Frey and
                  Ira Assent},
  title        = {Connecting the Dots - Density-Connectivity Distance unifies DBSCAN,
                  k-Center and Spectral Clustering},
  booktitle    = {Proceedings of the 29th {ACM} {SIGKDD} Conference on Knowledge Discovery
                  and Data Mining, {KDD} 2023, Long Beach, CA, USA, August 6-10, 2023},
  pages        = {80--92},
  publisher    = {{ACM}},
  year         = {2023},
  url          = {https://doi.org/10.1145/3580305.3599283},
  doi          = {10.1145/3580305.3599283},
}

@article{spectralClustering,
  author       = {Ulrike von Luxburg},
  title        = {A tutorial on spectral clustering},
  journal      = {Stat. Comput.},
  volume       = {17},
  number       = {4},
  pages        = {395--416},
  year         = {2007},
  url          = {https://doi.org/10.1007/s11222-007-9033-z},
  doi          = {10.1007/S11222-007-9033-Z},
}

@ARTICLE{scikit-learn,
  AUTHOR = {Pedregosa, F. and Varoquaux, G. and Gramfort, A. and Michel, V. and Thirion, B. and Grisel, O. and Blondel, M. and Prettenhofer, P. and Weiss, R. and Dubourg, V. and Vanderplas, J. and Passos, A. and Cournapeau, D. and Brucher, M. and Perrot, M. and Duchesnay, E.},
  YEAR = {2011},
  JOURNAL = {J. Mach. Learn. Res.},
  PAGES = {2825--2830},
  TITLE = {Scikit-learn: Machine Learning in {P}ython},
  VOLUME = {12},
}

@article{autopropos,
  title={AutoProPos: An Extension of Prototype Scattering and Positive Sampling Clustering for an Unknown Number of Clusters},
  author={Kana Tepakbong, Cyril and Bouchard, K{\'e}vin and Maitre, Julien},
  journal={Applied Sciences},
  volume={15},
  number={18},
  pages={10052},
  year={2025},
  publisher={MDPI},
}

@inproceedings{tailoreddip,
  author       = {Lena G. M. Bauer and
                  Collin Leiber and
                  Christian B{\"{o}}hm and
                  Claudia Plant},
  title        = {Extension of the Dip-test Repertoire - Efficient and Differentiable
                  p-value Calculation for Clustering},
  booktitle    = {Proceedings of the 2023 {SIAM} International Conference on Data Mining,
                  {SDM} 2023, Minneapolis-St. Paul Twin Cities, MN, USA, April 27-29,
                  2023},
  pages        = {109--117},
  publisher    = {{SIAM}},
  year         = {2023},
  url          = {https://doi.org/10.1137/1.9781611977653.ch13},
  doi          = {10.1137/1.9781611977653.CH13},
}

@inproceedings{stsc2004,
  author       = {Lihi Zelnik{-}Manor and
                  Pietro Perona},
  title        = {Self-Tuning Spectral Clustering},
  booktitle    = {Advances in Neural Information Processing Systems 17 [Neural Information
                  Processing Systems, {NIPS} 2004, December 13-18, 2004, Vancouver,
                  British Columbia, Canada]},
  pages        = {1601--1608},
  year         = {2004},
  url          = {https://proceedings.neurips.cc/paper/2004/hash/40173ea48d9567f1f393b20c855bb40b-Abstract.html},
}

@inproceedings{asc2010,
  title={Automatic spectral clustering and its application},
  author={Kong, Wanzeng and Sun, Changsihe and Hu, Sanqing and Zhang, Jianhai},
  booktitle={2010 International Conference on Intelligent Computation Technology and Automation},
  volume={1},
  pages={841--845},
  year={2010},
  organization={IEEE}
}

@article{uniforce,
  author       = {Georgios Vardakas and
                  Argyris Kalogeratos and
                  Aristidis Likas},
  title        = {UniForCE: The Unimodality Forest method for Clustering and Estimation
                  of the number of clusters},
  journal      = {Pattern Recognit.},
  volume       = {172},
  pages        = {112357},
  year         = {2026},
  url          = {https://doi.org/10.1016/j.patcog.2025.112357},
  doi          = {10.1016/J.PATCOG.2025.112357},
}

@article{lloyd82least,
  title = {Least squares quantization in {PCM}},
  author = {Lloyd, Stuart P.},
  journal = {IEEE Trans. Inf. Theory},
  volume = {28},
  number = {2},
  pages = {129--136},
  year = {1982},
}

@article{Hajian2026Clustering,
title = {Clustering energy performance certificates: a methodology for selecting representative buildings in scalable energy simulations},
journal = {Energy and Buildings},
volume = {350},
pages = {116592},
year = {2026},
issn = {0378-7788},
doi = {https://doi.org/10.1016/j.enbuild.2025.116592},
url = {https://www.sciencedirect.com/science/article/pii/S0378778825013222},
author = {Hatef Hajian and Collin Leiber and Kalevi Härkönen and Heikki Mannila and Andrea Ferrantelli},
}

@article{segar2020phenomapping,
  title={Phenomapping of patients with heart failure with preserved ejection fraction using machine learning-based unsupervised cluster analysis},
  author={Segar, Matthew W and Patel, Kershaw V and Ayers, Colby and Basit, Mujeeb and Tang, WH Wilson and Willett, Duwayne and Berry, Jarett and Grodin, Justin L and Pandey, Ambarish},
  journal={European journal of heart failure},
  volume={22},
  number={1},
  pages={148--158},
  year={2020},
  publisher={Oxford University Press}
}

@article{hruschka2006evolving,
  title={Evolving clusters in gene-expression data},
  author={Hruschka, Eduardo R and Campello, Ricardo JGB and De Castro, Leandro N},
  journal={Information Sciences},
  volume={176},
  number={13},
  pages={1898--1927},
  year={2006},
  publisher={Elsevier}
}

@article{khalil2017clustering,
  title={Clustering patterns of engagement in Massive Open Online Courses (MOOCs): the use of learning analytics to reveal student categories},
  author={Khalil, Mohammad and Ebner, Martin},
  journal={Journal of computing in higher education},
  volume={29},
  number={1},
  pages={114--132},
  year={2017},
  publisher={Springer}
}

@article{bholowalia2014ebk,
  title={EBK-means: A clustering technique based on elbow method and k-means in WSN},
  author={Bholowalia, Purnima and Kumar, Arvind},
  journal={International Journal of Computer Applications},
  volume={105},
  number={9},
  year={2014},
  publisher={Foundation of Computer Science}
}

@article{masiero2024machine,
  title={Machine Learning Clustering Techniques to Support Structural Monitoring of the Valgadena Bridge Viaduct (Italy)},
  author={Masiero, Andrea and Guarnieri, Alberto and Baiocchi, Valerio and Visintini, Domenico and Pirotti, Francesco},
  journal={Remote Sensing},
  volume={16},
  number={21},
  pages={3971},
  year={2024},
  publisher={MDPI}
}

@article{thorndike1953belongs,
  title={Who belongs in the family?},
  author={Thorndike, Robert L},
  journal={Psychometrika},
  volume={18},
  number={4},
  pages={267--276},
  year={1953},
  publisher={Springer-Verlag}
}

@article{rissanen1978modeling,
  title={Modeling by shortest data description},
  author={Rissanen, Jorma},
  journal={Automatica},
  volume={14},
  number={5},
  pages={465--471},
  year={1978},
  publisher={Elsevier}
}

@article{anderson1952asymptotic,
  title={Asymptotic theory of certain" goodness of fit" criteria based on stochastic processes},
  author={Anderson, Theodore W and Darling, Donald A},
  journal={The annals of mathematical statistics},
  number = {2},
  volume = {23},
  pages={193--212},
  year={1952},
  publisher={JSTOR}
}

@article{dempster1977maximum,
  title={Maximum likelihood from incomplete data via the EM algorithm},
  author={Dempster, Arthur P and Laird, Nan M and Rubin, Donald B},
  journal={Journal of the royal statistical society: series B (methodological)},
  volume={39},
  number={1},
  pages={1--22},
  year={1977},
  publisher={Wiley Online Library}
}

@article{massey1951kolmogorov,
  title={The Kolmogorov-Smirnov test for goodness of fit},
  author={Massey Jr, Frank J},
  journal={Journal of the American statistical Association},
  volume={46},
  number={253},
  pages={68--78},
  year={1951},
  publisher={Taylor \& Francis}
}

@inproceedings{clustpy,
  author       = {Collin Leiber and
                  Lukas Miklautz and
                  Claudia Plant and
                  Christian B{\"{o}}hm},
  title        = {Benchmarking Deep Clustering Algorithms With ClustPy},
  booktitle    = {{IEEE} International Conference on Data Mining, {ICDM} 2023 - Workshops,
                  Shanghai, China, December 4, 2023},
  pages        = {625--632},
  publisher    = {{IEEE}},
  year         = {2023},
  url          = {https://doi.org/10.1109/ICDMW60847.2023.00087},
  doi          = {10.1109/ICDMW60847.2023.00087},
}

@inproceedings{densired,
  author       = {Philipp Jahn and
                  Christian M. M. Frey and
                  Anna Beer and
                  Collin Leiber and
                  Thomas Seidl},
  title        = {Data with Density-Based Clusters: {A} Generator for Systematic Evaluation
                  of Clustering Algorithms},
  booktitle    = {Machine Learning and Knowledge Discovery in Databases. Research Track
                  - European Conference, {ECML} {PKDD} 2024, Vilnius, Lithuania, September
                  9-13, 2024, Proceedings, Part {VII}},
  series       = {Lecture Notes in Computer Science},
  volume       = {14947},
  pages        = {3--21},
  publisher    = {Springer},
  year         = {2024},
  url          = {https://doi.org/10.1007/978-3-031-70368-3\_1},
  doi          = {10.1007/978-3-031-70368-3\_1},
}

@article{wang2025deep,
author = {Zeya Wang and Chenglong Ye},
title = {Deep Clustering Evaluation: How to Validate Internal Clustering Validation Measures},
journal = {Journal of the American Statistical Association},
volume = {121},
number = {553},
pages = {223--236},
year = {2026},
publisher = {Taylor \& Francis},
doi = {10.1080/01621459.2025.2592926},
}

@article{poulakis2024survey,
  author       = {Yannis Poulakis and
                  Christos Doulkeridis and
                  Dimosthenis Kyriazis},
  title        = {A Survey on AutoML Methods and Systems for Clustering},
  journal      = {{ACM} Trans. Knowl. Discov. Data},
  volume       = {18},
  number       = {5},
  pages        = {120:1--120:30},
  year         = {2024},
  url          = {https://doi.org/10.1145/3643564},
  doi          = {10.1145/3643564},
}

@inproceedings{kleinberg2002impossibility,
  author       = {Jon M. Kleinberg},
  title        = {An Impossibility Theorem for Clustering},
  booktitle    = {Advances in Neural Information Processing Systems 15 [Neural Information
                  Processing Systems, {NIPS} 2002, December 9-14, 2002, Vancouver, British
                  Columbia, Canada]},
  pages        = {446--453},
  publisher    = {{MIT} Press},
  year         = {2002},
}

@article{sugar2003finding,
  title={Finding the number of clusters in a dataset: An information-theoretic approach},
  author={Sugar, Catherine A and James, Gareth M},
  journal={Journal of the American Statistical Association},
  volume={98},
  number={463},
  pages={750--763},
  year={2003},
  publisher={Taylor \& Francis}
}

@inproceedings{azran2006spectral,
  author       = {Arik Azran and
                  Zoubin Ghahramani},
  title        = {Spectral Methods for Automatic Multiscale Data Clustering},
  booktitle    = {2006 {IEEE} Computer Society Conference on Computer Vision and Pattern
                  Recognition {(CVPR} 2006), 17-22 June 2006, New York, NY, {USA}},
  pages        = {190--197},
  publisher    = {{IEEE} Computer Society},
  year         = {2006},
  url          = {https://doi.org/10.1109/CVPR.2006.289},
  doi          = {10.1109/CVPR.2006.289},
}

@inproceedings{kingma2015adam,
  author       = {Diederik P. Kingma and
                  Jimmy Ba},
  title        = {Adam: {A} Method for Stochastic Optimization},
  booktitle    = {3rd International Conference on Learning Representations, {ICLR} 2015,
                  San Diego, CA, USA, May 7-9, 2015, Conference Track Proceedings},
  year         = {2015},
  url          = {http://arxiv.org/abs/1412.6980},
}

@article{mcinnes2017hdbscan,
  title={hdbscan: Hierarchical density based clustering},
  author={McInnes, Leland and Healy, John and Astels, Steve},
  journal={The Journal of Open Source Software},
  volume={2},
  number={11},
  pages={205},
  year={2017}
}

@inproceedings{nrletters,
  author       = {Collin Leiber and
                  Dominik Mautz and
                  Claudia Plant and
                  Christian B{\"{o}}hm},
  title        = {Automatic Parameter Selection for Non-Redundant Clustering},
  booktitle    = {Proceedings of the 2022 {SIAM} International Conference on Data Mining,
                  {SDM} 2022, Alexandria, VA, USA, April 28-30, 2022},
  pages        = {226--234},
  publisher    = {{SIAM}},
  year         = {2022},
  url          = {https://doi.org/10.1137/1.9781611977172.26},
  doi          = {10.1137/1.9781611977172.26},
}

@misc{uciRepository,
  author = {Kelly, Markelle and Longjohn, Rachel and Nottingham, Kolby},
  url = {https://archive.ics.uci.edu},
  title = {The {UCI} Machine Learning Repository},
  note = {Accessed: 2026-07-27}
}

@inproceedings{greene2006practical,
  author       = {Derek Greene and
                  Padraig Cunningham},
  title        = {Practical solutions to the problem of diagonal dominance in kernel
                  document clustering},
  booktitle    = {{ICML}},
  volume       = {148},
  pages        = {377--384},
  organization    = {{ACM}},
  year         = {2006}
}

@InProceedings{coil100,
author = {S.A. Nene and S.K. Nayar and and H. Murase},
title = {{C}olumbia {O}bject {I}mage {L}ibrary ({C}{O}{I}{L}-100)},
booktitle = {Technical Report, Department of Computer Science, Columbia University CUCS-006-96},
month = {Feb},
year = {1996}
}

@inproceedings{mddbscan,
  author       = {Wesam M. Ashour and
                  Saad Sunoallah},
  title        = {Multi Density {DBSCAN}},
  booktitle    = {Intelligent Data Engineering and Automated Learning - {IDEAL} 2011
                  - 12th International Conference, Norwich, UK, September 7-9, 2011.
                  Proceedings},
  series       = {Lecture Notes in Computer Science},
  volume       = {6936},
  pages        = {446--453},
  publisher    = {Springer},
  year         = {2011},
  url          = {https://doi.org/10.1007/978-3-642-23878-9\_53},
  doi          = {10.1007/978-3-642-23878-9\_53}
}

@article{nmi,
  title={Entropy and correlation: Some comments},
  author={Kvalseth, Tarald O},
  journal={IEEE Transactions on Systems, Man, and Cybernetics},
  volume={17},
  number={3},
  pages={517--519},
  year={1987},
  publisher={IEEE}
}

@article{acc,
  title={Image clustering using local discriminant models and global integration},
  author={Yang, Yi and Xu, Dong and Nie, Feiping and Yan, Shuicheng and Zhuang, Yueting},
  journal={IEEE Transactions on Image Processing},
  volume={19},
  number={10},
  pages={2761--2773},
  year={2010},
  publisher={IEEE}
}

@misc{hennig2026fpc,
    title = {fpc: Flexible Procedures for Clustering},
    author = {Christian Hennig},
    note = {R package version 2.2-15},
    year = {2026},
    url = {https://CRAN.R-project.org/package=fpc},
}
\bibliographystyle{icml2027}

%%%%%%%%%%%%%%%%%%%%%%%%%%%%%%%%%%%%%%%%%%%%%%%%%%%%%%%%%%%%%%%%%%%%%%%%%%%%%%%
%%%%%%%%%%%%%%%%%%%%%%%%%%%%%%%%%%%%%%%%%%%%%%%%%%%%%%%%%%%%%%%%%%%%%%%%%%%%%%%
% APPENDIX
%%%%%%%%%%%%%%%%%%%%%%%%%%%%%%%%%%%%%%%%%%%%%%%%%%%%%%%%%%%%%%%%%%%%%%%%%%%%%%%
%%%%%%%%%%%%%%%%%%%%%%%%%%%%%%%%%%%%%%%%%%%%%%%%%%%%%%%%%%%%%%%%%%%%%%%%%%%%%%%
\newpage
\appendix
\onecolumn

\section{Notation}
\label{sec:app-notation}

Throughout the paper, we use the following notation. We use $[k]$ to denote $\{1,\ldots,k\}$ for $k\in\mathbb{N}$. Let $X=\{x_i\}_{i \in [n]}$ denote a dataset of $n$ points with each point $x_i\in\mathbb{R}^d$ represented by a $d$-dimensional feature vector. A clustering of $X$ is a partition $\mathcal{P}=\{C_1,\dots,C_k\}$ into $k$ disjoint subsets. Equivalently, it can be represented by a label vector $\mathbf{y}=\{y_i\}_{i \in [n]}$, where $y_i \in [k]$ denotes the cluster assignment of point $x_i$. For each $j \in [k]$, we write $C_j:=\{x_i\in X : y_i=j\}$, and $n_j=|C_j|$ denotes the size of a cluster.
Let $\mu_j=\frac{1}{n_j}\sum_{x_i \in C_j}x_i$ denote the cluster center or centroid of $C_j$ and $\mathcal{M} = \{\mu_j\}_{j \in [k]}$.

Many $k$-estimation methods use the within-cluster sum of squares (WCSS), which is also the objective function of the $k$-means algorithm, in their calculations. It is defined as
\begin{equation}
    \text{WCSS} = \sum_{j = 1}^{k} \sum_{x_i \in C_j} ||x_i-\mu_j||_2^2,
\end{equation}
where $||\cdot||_2$ is the L2-norm of a vector.

\section{Previous Work}
\label{sec:app-bench}

This section summarizes the scope of previous reviews on techniques that determine the number of clusters, such as post-hoc and automatic clustering methods (ACMs). We summarize the types and the number of methods considered by previous work in \Cref{tab:prev_reviews}. It is clear that ACMs have been underrepresented so far.

\begin{table*}[thbp]
\footnotesize
\centering
\caption{List of previous reviews and benchmarks with details about the number of algorithms and types of datasets used. PH denotes post-hoc methods and ACM denotes automatic clustering methods.}
\label{tab:prev_reviews}
\begin{tabularx}{\linewidth}{c|c|c|X} 
\toprule
Paper & \#PH & \#ACM & Type of data used \\
\midrule
    \cite{aghayengejeh2026predefined} & 0 & 0 & No experiments. Compares performance metrics taken from the literature, e.g., for Iris. \\
    \cite{pegado-bardayo2024review} & 0 & 0 & No experiments. \\
    \cite{yuan2019research} & 4 & 0 & Only Iris with last two features. \\
    \cite{chicco2025silhouette} & 6 & 0 & Synthetic data (separation, different variances, elongated and non-gaussian) and 5 real datasets. \\
    \cite{xu2016reviews} & 0 & 0 & No experiments. \\
    \cite{steinley2011choosing} & 5 & 0 & Synthetic data (roughly spherical and elongated clusters). \\
    \cite{schubert2023stop} & 21 & 0 & Synthetic data (different separability, number of clusters, uniform and normal noise). \\
    \cite{arbelaitz2013extensive} & 30 & 0 & Synthetic data (number of clusters and features, overlap, dimensions, density, noise) and 20 real datasets. \\
    \cite{gurrutxaga2011standard} & 7 & 0 & Synthetic data (number of clusters, shapes, class balance, separation) and 3 real datasets. \\
     \cite{ikotun2025cluster} & 8 & 0 & Synthetic data (different non-Gaussian clusters, e.g., moons) and 6 real datasets. \\
     \cite{hassan2024atoz} & 44 & 0 & 12 datasets (no details given). \\
     \cite{gupta2018fast} & 30 & 0 & Synthetic data (number of cluster, uniform noise) and 8 real datasets. \\
     \cite{chiang2010intelligent} & 7 & 4 & Synthetic data (data size, cluster sizes, shapes, overlap and standardization). \\
     \cite{ikotun2025benchmarking} & 15 & 0 & Synthetic data (different non-Gaussian clusters, e.g., moons) and 6 real datasets. \\
     \cite{bai2025graphbased} & 13 & 0 & Synthetic data (different scales, cluster imbalance, elongation) and 2 real datasets. \\
     \cite{milligan1985examination} & 30 & 0 & Synthetic data (features, number of clusters, cluster imbalance). \\
     \cite{simpson2026benchmarking} & 26 & 0 & Synthetic data (data size, cluster count, features, overlap, variance, different shapes, cluster imbalance, noise). \\
     \cite{vendramin2010relative} & 40 & 0 & Synthetic data (features, number of clusters). \\
     \cite{karanikola2021comparative} & 26 & 0 & Synthetic data (number of points, clusters and features, cluster imbalance) and 20 real datasets. \\
\bottomrule
\end{tabularx}
\end{table*}

\section{Detailed Description of $k$-Estimation Methods}
\label{sec:app-methods}
In this section, we give a detailed description of the methods considered in our benchmark.

\subsection{Post-hoc Methods}
\label{sec:app-cvi}

\subsubsection{Finding the Elbow or Knee}

The \texttt{NaiveElbow} baseline, e.g., used in Pyclustering~\citep{pyclustering}, defines the elbow using the maximum distance of each point $(k, z_k)$, where $z_k=\text{WCSS}_k$, to the straight line between $(k_\text{min}, z_{k_\text{min}})$ and $(k_\text{max}, z_{k_\text{max}})$. Thus, the elbow is calculated as
\begin{equation*}
    \underset{k\in{\{k_\text{min}, \dots, k_\text{max}\}}}{\text{argmax}}
    \frac{ ( z_{k_\text{min}} - z_{k_\text{max}} )k + ( k_\text{max} - k_\text{min} )z_{k} + ( k_\text{min} z_{k_\text{max}} - k_\text{max}z_{k_\text{min}} )}{\sqrt{( k_\text{max} - k_\text{min} )^{2} + ( z_{k_\text{max}} - z_{k_\text{min}} )^{2}}}.
\end{equation*}

The \texttt{Kneedle}~\citep{kneedle} algorithm extends the naive baseline by $\min$-$\max$ normalizing the $x$- and $y$-axes and fitting a smoothing spline to the objective curve. The knee is then identified by maximizing the vertical distance between the line connecting the normalized endpoints and the smoothed curve:
\begin{equation*}
    \underset{k\in{\{k_\text{min}, \dots, k_\text{max}\}}}{\text{argmax}} \quad
    (1-\tilde{k}) - S(\tilde{k}),
\end{equation*}
where $\tilde{k}=\frac{k - k_\text{min}}{k_\text{max} - k_\text{min}}$ denotes the normalized values of $k$ and $S(\tilde{k})$ is the value of the smoothed curve at $\tilde{k}$ .

The \texttt{Menger} method~\cite{kneedle} defines the elbow as the point of maximum Menger curvature. For each $k \in \{k_\text{min}+1, \dots, k_\text{max}-1\}$, it considers the circle circumscribing the points $(k_\text{min}, z_{k_\text{min}})$, $(k, z_k)$, and $(k_\text{max}, z_{k_\text{max}})$ with radius $R$. The Menger curvature is then calculated as $\frac{1}{R}$. For our experiments, we applied $\min$-$\max$ normalization to the $x$- and $y$-axes.

As a derivative-based method, \texttt{DFDT}~\citep{dfdt} examines changes in the first derivative of the objective curve and identifies the transition from large initial improvements to marginal improvements by applying the IsoData thresholding algorithm~\citep{ridler1978picture}.

The \texttt{L-method}~\citep{lmethod} fits two line segments to the objective curve such that the overall Root Mean Squared Error (RMSE) to the data is minimized, selecting the value of $k$ as the closest point to the intersection of the two lines.

\subsubsection{Change of Distortion}

\texttt{Hartigan}'s index~\citep{hartiganIndex} examines the relative decrease in WCSS when moving from $k$ to $k+1$ clusters. It measures the potential statistical gain from adding another cluster and is calculated as 
\begin{equation*}
    H(k) = \left( \frac{\text{WCSS}_k}{\text{WCSS}_{k+1}}-1 \right)(n-k-1).
\end{equation*}
The original heuristic recommends selecting $k$ as the smallest cluster count such that $H(k) \le 10$~\citep{hartiganIndex}. In our experiments, we choose $k$ such that $H(k-1)-H(k)$ is maximized, thereby avoiding fixed data-dependent thresholds. This decision rule is also adopted in \texttt{NbClust}~\cite{charrad2014nbclust}.

The \texttt{Jump} method~\cite{sugar2003finding} builds on information theory by defining distortion $\widehat{f}_k$ as the mean squared error per dimension
\begin{equation*}
    \widehat{f}_k = \frac{\text{WCSS}_k}{nd}.
\end{equation*}
Given a transformation power $t>0$, typically $t=d/2$, the recommended $k$ is identified as the maximum jump in transformed distortion
\begin{equation*}
    \underset{k\in{\{k_\text{min}, \dots, k_\text{max}\}}}{\text{argmax}} \widehat{f}_k^{-t} - \widehat{f}_{k-1}^{-t}.
\end{equation*}

\subsubsection{Reference-based Methods}

The \texttt{GAP} statistic~\citep{gapStatistic} selects the optimal number of clusters by comparing the dispersion of a given partition against the average dispersion from clustering $B \in \mathbb{N}$ simulated reference datasets of the same size. These reference datasets are generated by uniformly sampling within a bounding box that is typically aligned with the principal components of the original data. The \textit{gap} for a specific $k$ is defined as
\begin{equation*}
    \text{Gap}_n(k)=\frac{1}{B}\sum_{b=1}^B \log(\text{WCSS}^b_k) - \log(\text{WCSS}_k),
\end{equation*}
where $\text{WCSS}^b_k$ is the within-cluster sum of squares when partitioning the $b$-th reference dataset into $k$ clusters. The original stopping criterion selects the smallest $k$ satisfying 
\begin{equation*}
    \text{Gap}_n(k)\ge \text{Gap}_n(k+1) - s(k+1),
\end{equation*}
where $s(k+1)=\text{std}(\log(\text{WCSS}^b_{k+1})) \sqrt{(1+1/B)}$ accounts for the variance of the simulated results. In our benchmark, we also consider \texttt{GAP-full}, which selects the $k$ that globally maximizes $\text{Gap}_n(k)$ across all candidate $k$.

Beyond the standard formulation, we explore some established modifications. \citet{nonLogGap} argue that the logarithm in the original GAP statistic is unjustified and introduces a dampening effect. They propose \texttt{GAP*}, which operates on the raw dispersion without applying the logarithm, enforcing a stricter stopping criterion that can lead to a lower number of clusters. Weighted-GAP (\texttt{WGAP})~\citep{weightedGap} adjusts the original \texttt{GAP} by weighting each cluster's dispersion by its number of point-pairs. Lastly, while \texttt{GAP*} and Weighted-GAP rely on the original stopping criterion, DD-Weighted-GAP (\texttt{DD-WGAP})~\citep{weightedGap} evaluates all potential values of $k$ and returns the result that maximizes 
\begin{equation*}
    \text{DD-WGAP}(k)=2 \cdot \text{WGAP}(k)-\text{WGAP}(k-1)-\text{WGAP}(k+1),
\end{equation*}
thus selecting the $k$ that maximizes this discrete second derivative.

\subsubsection{Cluster Validity Indices}
Given a dataset and a clustering result, CVIs directly score the clustering result. Thus, in contrast to elbow, change of distortion, and reference-based approaches, they can also compare results with the same number of clusters in a straight-forward manner.

\noindent\textbf{Information theory.}
Akaike information criterion (\texttt{AIC})~\cite{aic} is defined as 
\begin{equation*}
    AIC(X) = 2\log\mathcal{L}(X, \theta) - 2p.
\end{equation*}
where $p$ is the number of model parameters ($\theta$) and $\mathcal{L}(X, \theta)$ denotes the likelihood given the  data $X$ and the parameters $\theta$. Adding complexity, e.g., by additional clusters, typically increases the statistical fit measured by the likelihood but also increases the penalty term.

The Bayesian information criterion (\texttt{BIC}) \cite{bic} slightly adjusts the balance between likelihood and penalty and is defined as
\begin{equation*}
    BIC(X) = \log\mathcal{L}(X, \theta) - \frac{p}{2}\log(n).
\end{equation*}

Our likelihood function for \texttt{AIC} and \texttt{BIC} is based on a $k$-means model using a cluster-shared covariance matrix $\sigma^2 \mathbb{I}_d$, where $\sigma^2$ is the cluster variance and $\mathbb{I}_d$ the $d\times d$ identity matrix. Additional information regarding the likelihood function can be found in the section describing \texttt{XMeans}.

\noindent\textbf{Euclidean inter- and intra-cluster distances.}
The Silhouette index (\texttt{SIL}) \cite{silhouetteScore} evaluates clustering quality by calculating the normalized difference between the mean intra-cluster distance and the mean distance to the closest neighboring cluster. The measure is an average of individual point Silhouette values and is defined as
\begin{equation*}
    SIL(X)=\frac{1}{n} \sum_{j \in [k]} \sum_{x_i \in C_j} \frac{b(x_i, j) - a(x_i, j)}{\max(a(x_i, j), b(x_i,j))},
\end{equation*}
where \begin{align*}
    a(x_i, j) =& \frac{1}{n_j - 1} \sum_{x_l\in C_j, i\neq l} ||x_i - x_l||_2 \qquad \text{and} \\
    b(x_i, j) =& \min_{t \in [k] \setminus j} \frac{1}{n_t} \sum_{x_l \in C_t} || x_i-x_l||_2.
\end{align*}
The metric is normalized within $[-1 , 1]$, where higher values are better.

Due to the pairwise distance calculations, the computational complexity of the Silhouette index is $O(dn^2)$, making it prohibitive for large datasets. Simplified Silhouette (\texttt{SIL-simpl}) \cite{simplSilhouette,simplSilhouetteAnalysis} mitigates this bottleneck by replacing pairwise computations with distance-to-centroid evaluations, reducing the overall complexity to a more scalable $O(ndk)$. The score is defined as
\begin{equation*}
    SIL'(X)=\frac{1}{n} \sum_{j \in [k]} \sum_{x_i \in C_j} \frac{b'(x_i, j) - a'(x_i, j)}{\max(a'(x_i, j), b'(x_i,j))},
\end{equation*}
where
\begin{align*}
    a'(x_i, j) =& ||x_i - \mu_j||_2, \qquad \text{and} \\
    b'(x_i, j) =& \min_{t \in [k] \setminus j}  || x_i - \mu_t ||_2.
\end{align*}
As with the standard Silhouette index, it is normalized within $[-1, 1]$, where higher values are better.

The Davies-Bouldin index (\texttt{DB}) \cite{daviesBouldin} compares within-cluster distances with the distance between neighboring cluster centroids. The index is defined as
\begin{equation*}
    DB(X) = \frac{1}{k} \sum_{j=1}^k \max_{t\in [k] \setminus j} \frac{S_j + S_t}{|| \mu_j - \mu_t||_2},
\end{equation*}
where
\begin{align*}
    S_j = \frac{1}{|C_j|} \sum_{x_i \in C_j} ||x_i - \mu_j||_2.
\end{align*}
Lower values are better and the metric is bounded by zero.

The Cali\'nski-Harabasz (\texttt{CH}) \cite{calinskiHarabasz} index is a scaled ratio between cluster separation and within-cluster cohesion.
The score is defined as
\begin{equation*}
    CH(X) = \frac{(n - k)\sum_{j \in [k]} n_j || \mu_j - \bar{\mu} ||_2^2}{(k - 1) \cdot WCSS},
\end{equation*}
where $\bar{\mu} = \frac{1}{n} \sum_{x_i \in X} x_i$ is the mean of the complete dataset.
Higher values are better.

The \texttt{Dunn} index  \cite{dunnIndex} is the ratio of the minimum inter-cluster distance to the maximum intra-cluster distance. It is defined as
\begin{equation*}
    DUNN(X)=\frac{\min_{j,t \in [k], j \neq t} \min_{x_i \in C_j, x_l \in C_t} ||x_i - x_l||_2)}{\max_{j \in [k]} \max_{x_i, x_l \in C_j} ||x_i - x_l||_2}.
\end{equation*}
Because the score relies on extreme distances, it can be sensitive to noise and outliers.
Higher values are better. 

\noindent\textbf{Local densities.}
The \texttt{S\_Dbw} index \cite{Sdbw} compares the compactness of a cluster with the separation between clusters. It calculates compactness by comparing the average variance of the clusters against the overall spread of the dataset. To assess separation, it checks for overlap by comparing the data density at the exact midpoint between two cluster centers against the density around the centers themselves. The score is defined as
\begin{equation*}
    \text{S\_Dbw}(X) = \text{Scat}(X) + \text{Dens}\_\text{bw}(X).
\end{equation*}
The scattering term is defined by
\begin{equation*}
    \text{Scat}(X) = \frac{1}{k} \sum_{j \in [k]} \frac{|| \sigma^2(C_j, \mu_j) ||_2}{|| \sigma^2(X, \bar{\mu}) ||_2},
\end{equation*}
where $\bar{\mu} = \frac{1}{n} \sum_{x_i \in X} x_i$ and $\sigma^2(X, \mu)$ is defined in a feature-wise manner as
\begin{equation*}
    \sigma^2_m(X, \mu) = \frac{1}{|X|} \sum_{x_i \in X} (x_{i,m} - \mu_m)^2
\end{equation*}
for $m\in[d]$ (note that in the original paper, the authors use $\sigma$ for the variance instead of $\sigma^2$). The inter-cluster density is defined as
\begin{equation*}
    \text{Dens}\_\text{bw}(X, z) = \frac{1}{k (k-1)} \sum_{j \in [k]} \sum_{t \in [k] \setminus j} \frac{\text{den}(C_j, C_t)}{\max \big( \text{den}(C_j), \text{den}(C_t) \big)},
\end{equation*}
where
\begin{align*}
    \text{den}(C_j) &= \sum_{x_i \in C_j} f(x_i, \mu_j), \\
    \text{den}(C_j, C_t) &= \sum_{x_i \in C_j \cup C_t} f(x_i, \frac{1}{2}(\mu_j + \mu_t)), \qquad \text{and}\\
    f(x_i, \mu_j) &= \begin{cases}
        0 & \text{if } || x_i - \mu_j ||_2 > \frac{1}{k} \sqrt{\sum_{j \in [k]} || \sigma^2(C_j, \mu_j) ||_2} \\
        1 & \text{otherwise}
    \end{cases}.
\end{align*}
Lower values are better.

\texttt{CVNN} \cite{cvnn} is a composite score of nearest neighbor separation and within-cluster compactness. To equalize the contributions of both terms, they are normalized by the maximum across the different values of $k$ being tested. The final score is defined as
\begin{equation*}
    \text{CVNN}(X, k, \kappa) = \frac{SEP(X, k, \kappa)}{ \max_{k' \in \{k_\text{min}, \dots, k_\text{max}\}} SEP(X, k', \kappa)} + \frac{COM(X, k)}{\max_{k' \in \{k_\text{min}, \dots, k_\text{max}\}} COM(X, k')}.
\end{equation*}
The nearest neighbor separability is 
\begin{equation*}
    SEP(X, k, \kappa) = \max_{j \in [k]} \frac{1}{n_j} \sum_{x_i \in C_j} \frac{q_\kappa(x_i)}{\kappa},
\end{equation*}
where $q_\kappa(x_i)$ denotes the number of $\kappa$-nearest neighbors of $x_i$ that are not contained in cluster $j$ (the cluster of $x_i$). The compactness is defined as the sum of average intra-cluster distances
\begin{equation*}
    COM(X, k) = \sum_{j \in [k]} \Bigg[ \frac{1}{n_j(n_j - 1)} \sum_{x_i, x_l \in C_j, i \neq l} || x_i - x_l ||_2 \Bigg].
\end{equation*}
Due to the normalization by the maximum value, the score is upper bounded by 2. Lower values are better.

The \texttt{DBCV} index~\cite{dbcv} can be interpreted as a density-based analog of the Silhouette index. The overall score is defined as the weighted average of the scores across all $k$ clusters:
\begin{equation*}
    \text{DBCV}(X) = \frac{1}{n}\sum_{j\in[k]} n_j \frac{\min_{t \in [k] \setminus j}(\text{DSPC}(j, t)) - \text{DSC}(j)}{\text{max}(\min_{t \in [k] \setminus j}(\text{DSPC}(j, t)), \text{DSC}(j))},
\end{equation*}
where $\text{DSC}(j)$ is defined as the maximum edge weight of the minimum spanning tree built over cluster $j$ using point core distances. $\text{DSPC}(j, t)$ denotes the density separation between clusters $j$ and $t$, defined as the minimum mutual reachability distance between any two points in clusters $j$ and $t$. The \texttt{DBCV} score is bounded by $[-1, 1]$, where higher values are better.

\citet{disco} propose \texttt{DISCO} which differentiates between cluster points and outliers using the concept of density-connectivity. The \texttt{DISCO} index \cite{disco} is calculated as
\begin{equation*}
    \text{DISCO}(X) = \frac{1}{n} \sum_{x_i \in X} \rho(x_i),\qquad \rho(x_i) = \begin{cases} \rho_{cluster}(x_i) & \text{if } x_i \text{ is cluster point}\\
    \rho_{noise}(x_i) & \text{if } x_i \text{ is an outlier}
    \end{cases}.
\end{equation*}
For point $x_i$ assigned to cluster $C_j$, the individual point score is
\begin{equation*}
    \rho_{cluster}(x_i) = \min_{t\in [k] \setminus j} \frac{\widetilde{d_{dc}}(x_i, C_t) - \widetilde{d_{dc}}(x_i, C_j)}{\max\big(\widetilde{d_{dc}}(x_i, C_t), \widetilde{d_{dc}}(x_i, C_j) \big)},
\end{equation*}
where $\widetilde{d_{dc}}(x_i, C_j) = \frac{1}{|C_j|} \sum_{x_l \in C_j} d_{dc}(x_i, x_l)$ and $d_{dc}(x_i, x_l)$ is the density-connectivity distance~\cite{beer2023connecting}. It is defined as the maximum edge weight along the path connecting $x_i$ and $x_l$ in a minimum spanning tree, constructed using the pairwise mutual reachability distances, given by $d_m(x_i, x_l) = \max\big( \kappa(x_i), \kappa(x_l), || x_i - x_l||_2 \big)$. Here, $\kappa(x_i)$ denotes the core-distance (see, e.g., \cite{hdbscan}).
For noise points, the score is the minimum of two terms measuring sparsity and distance from existing clusters:
\begin{equation*}
    \rho_{noise}(x_i) = \min\big( \rho_{sparse}(x_i), \rho_{far}(x_i) \big),
\end{equation*}
where the sparsity and distance terms are defined as
\begin{align*}
    \rho_{sparse}(x_i) &= \min_{j \in [k]} \frac{\kappa(x_i) - \kappa(C_j)}{\max\big( \kappa(x_i), \kappa(C_j) \big)}
    \\
    \rho_{far}(x_i) &= \min_{j \in [k]} \frac{\min_{l \in C_j} d_{dc}(x_i, x_l) - \kappa(C_j)}{\max\big( \min_{l \in C_j} d_{dc}(x_i, x_l), \kappa(C_j) \big)}.
\end{align*}
Here, the term $\kappa(C_j) = \max_{x_l \in C_j} \kappa(x_l)$ represents the largest core-distance within a cluster. The \texttt{DISCO} scores are bounded by $[-1, 1]$, where higher values are better.

\subsection{Automatic Clustering Methods}
\label{sec:app-sm}

\noindent\textbf{Top-down methods.} 
XMeans \cite{xmeans} utilizes BIC internally to test whether one of the current clusters should be split into two. It does so by running a local $2$-Means ($k$-means with $k=2$) for each cluster and computing the BIC for both the single-cluster and two-cluster results. If any split yields a better BIC score, it keeps the best result and continues splitting until no additional split improves the BIC score or a user-specified upper bound on the cluster count is reached. 
XMeans assumes spherical Gaussian clusters with a cluster-shared variance and defines the log-likelihood as follows
\begin{align*}
\log\mathcal{L}(X, \theta) =& -n \left( \log(n) + \frac{\log(2\pi) + d \log(\hat{\sigma}^2)}{2} \right) - \frac{n - k^2}{2} + \sum_{j \in [k]} n_j \log(n_j).
\end{align*}
The formulation contains algebraic errors, e.g., missing the $d$ factor on the $2\pi$ term. Furthermore, the estimated variance $\hat{\sigma}^2$ is defined incorrectly ignoring the division by $d$, which yields
\begin{equation*}
    \hat{\sigma}^2 = \frac{1}{n - k} \sum_{x_i \in X} ||x_i - \mu_{y_i}||_2^2.
\end{equation*}
The correct variance estimate and log-likelihood, used for \texttt{XMeans-cor\-rec\-ted}, are derived by \cite{bicCorrected} and result in
\begin{align*}
\log\mathcal{L}_\text{fixed}(X, \theta) =& -n \left( \log(n) + \frac{d \log(2\pi\hat{\sigma}^2_\text{fixed})}{2} \right) - \frac{d (n - k)}{2} + \sum_{j \in [k]} n_j \log(n_j)
\end{align*}
with
\begin{equation*}
    \hat{\sigma}_\text{fixed}^2 = \frac{1}{d(n - k)} \sum_{x_i \in X} ||x_i - \mu_{y_i}||_2^2.
\end{equation*}

\texttt{XMeans-merge}~\cite{xmeansMerge} extends the original workflow by introducing a final merging step after the splitting mechanism finished. In this case, each cluster is allowed to merge once if doing so improves the \texttt{BIC} score.

Another prevalent top-down strategy is to use statistical tests with a user-specified significance level $\alpha$ for adjusting the model complexity. 
\texttt{GMeans} \cite{gmeans} uses the Anderson-Darling test for normality~\cite{anderson1952asymptotic} to decide which clusters to split. To achieve a one-dimensional representation of the data, it splits clusters into two using a local $2$-Means and projects the data onto the connection line between the resulting cluster centroids. If normality is rejected, the two resulting clusters are kept; otherwise, it will return to the original cluster. This process is repeated until all clusters are deemed Gaussian by the test.

\texttt{DipMeans} \cite{dipmeans} iteratively selects clusters for splitting using the Dip-test of unimodality~\cite{hartigan1985dip}. In each iteration, all clusters are tested for unimodality. For cluster $j$, a total of $n_j$ Dip-tests are performed using the point-wise within-cluster distances. If the proportion of rejected unimodal tests is at least $v$, cluster $j$ is marked as multimodal. If at least one cluster is considered mutlimodal, the cluster with the highest multimodality score is split. The algorithm terminates when all clusters are distributed unimodally. 

Instead of considering pair-wise distances, projected DipMeans (\texttt{pDipMeans})~\cite{projectedDipmeans} uses raw features and PCA-projections to receive a univariate representation of a clusters as input for the Dip-test. Here, a single multimodal result is sufficient to perform another split, thereby eliminating the required specification of a threshold $v$.

\texttt{PGMeans} \cite{pgmeans} uses several univariate Kolmogorov-Smirnov tests~\cite{massey1951kolmogorov} via random projections to iteratively increase the cluster count if the underlying GMM does not represent the data well. Here, the GMM is fitted via expectation-maximization (EM). If all Kolmogorov-Smirnov tests regarding all clusters accept the null hypothesis, the algorithm terminates, else a new cluster is added.

\texttt{BayesianKMeans} \cite{bayesianKMeans} is a top-down algorithm using a finite GMM with conjugate priors, maintaining posterior distributions over cluster parameters while optimizing point estimates of cluster assignments. It minimizes a variational bound on the negative marginal log-likelihood, termed the ``free energy''. The free energy objective penalizes over-para\-meteri\-zation. \texttt{BayesianKMeans} updates assignments to minimize an adapted Mahalanobis distance that includes a constant also penalizing model complexity. The algorithm uses both iterative split and merge proposals; a new structure is retained only if they decrease the free energy.

\texttt{SkinnyDip-Uni}~\cite{skinnydip} applies the Dip-test directly to each feature of the data. Rather than splitting pre-existing clusters using $k$-means, it analyzes the empirical cumulative distribution function and splits multimodal distributions until all resulting clusters are considered unimodal using the sub-process UniDip. UniDip constructs cluster bounds by recursively extracting mode intervals in the projected data. This strategy allows the identification of outliers, which are points lying outside of all identified modes. To better account for the tails of distributions, we also consider a version using TailoredDip~\cite{tailoreddip} (\texttt{SkinnyDip-Tailored}) instead of UniDip.

In contrast to the aforementioned methods, \texttt{SpecialK}~\cite{specialK} is not building on $k$-means or Gaussian Mixture Models but on spectral clustering~\cite{spectralClustering}. First, the spectral embedding is computed. Then, $k$-means is used to cluster the embedded data across increasing numbers of clusters. After each increase, the algorithm checks, for each pair of clusters, whether they can be better modeled by a single structure using the matrix Bernstein inequality. If that is the case, these clusters are merged again, and the algorithm terminates.

{\bf Bottom-up methods.}
The algorithms \textit{Robust Information-theoretic Clustering} (\texttt{RIC})~\cite{ric} and \textit{MDL Principle for Robust Vector Quantisation} (\texttt{MDL-RVQ})~\cite{bischofMDL} both start with $k_\text{max}$ clusters, often obtained by running $k$-means, and use the minimum description length~\cite{rissanen1978modeling} to identify good clustering solutions. \texttt{MDL-RVQ} first checks if merging two clusters can reduce the overall encoding cost. Afterward, it defines outliers as points that reduce the encoding cost if they are encoded as independent vectors instead of using cluster centroids and variances. This process is repeated until the encoding cost cannot be reduced any further. \texttt{RIC} extends this idea by encoding points not only based on the Gaussian distribution but also the Laplacian and Uniform distributions. In addition, it identifies cluster-specific rotation matrices. As a first step, \texttt{RIC} splits each cluster into inliers and outliers. Here, inliers are encoded using the feature-wise distribution after rotation that leads to the minimum costs. Outliers are always encoded using a uniform distribution. After each cluster has been separated into an inlier and outlier cluster, the algorithm tries to reduce the encoding costs by merging pairs of clusters. This involves updating the rotation and the distributions used for the feature-wise encoding. 

A downside of MDL-based approaches is that the user has to define a precision $\delta$ and the cost of encoding a vector $\zeta$. In our experiments, we assume that the data was generated with some precision that can be estimated through $\delta=\min\{X_{i l} - X_{j l} \mid i,j \in [n], l \in [d] \wedge X_{i l} - X_{j l} > 0\}$. For the vector encoding cost, we use a uniform distribution over the whole feature space, i.e., $\zeta=\sum_{l \in [d]}\left(\log_2(\max(X_{\cdot l})-\min(X_{\cdot l}))-\log_2(\delta)\right)$.

The \texttt{UniForCE} algorithm~\cite{uniforce} initially obtains $k_\text{max}$ so-called sub-clusters, e.g., by running $k$-means. Afterward, for each pair of sub-clusters it tests for unimodality using the Dip-test. This information is used to construct a unimodality-graph from which the final clusters are
extracted.

{\bf Density-based methods.}
\texttt{OPTICS} \cite{optics} extends traditional density-based methods like DBSCAN \cite{ester_dbscan} by eliminating the need for a rigid, global density threshold. Instead of outputting discrete cluster labels, it computes core and reachability distances to produce a linear ordering of the dataset, visualized as a reachability plot in which continuous ``valleys'' represent dense clusters. To automatically extract a flat partition, the $\xi$-method can be applied that identifies cluster boundaries by analyzing the steepness of the descents and ascents within the reachability plot.

\texttt{HDBSCAN} \cite{hdbscan} extends DBSCAN \cite{ester_dbscan} hierarchically to avoid relying on a single global density threshold. It constructs a clustering hierarchy by building a minimum spanning tree over mutual reachability distances and iteratively dropping the highest-weighted edges. After condensing the tree by filtering out spurious splits below a minimum size threshold ($n_\text{min}$), the algorithm extracts an optimal, non-overlapping flat partition by maximizing overall cluster stability.

\texttt{MD-DBSCAN} \cite{mddbscan} is a density-based clustering algorithm that can identify clusters with varying densities. Here, a points density is defined through its $\kappa$-nearest neighbor distance. \texttt{MD-DBSCAN} creates clusters starting from the point with the highest density that has not yet been assigned to a cluster and then extends this cluster by iteratively adding available neighbors if their density is larger than $\omega \cdot \text{avg-dens}$, where $\omega$ is a hyperparameter and $\text{avg-dens}$ the average density of all points already included in the cluster.

\texttt{MeanShift} \cite{meanshift} is a non-parametric clustering algorithm that relies on kernel density estimation to discover the underlying modes of a dataset. Instead of using predefined centers, the algorithm independently optimizes candidate centers, starting from each data point and moving toward a local density maximum. It achieves this by defining a neighborhood window—determined by a user-specified bandwidth $\lambda$ around a point. The algorithm then iteratively computes the density-weighted mean of the points within the window and shifts the window's center around it. This process repeats until it converges at a local maximum. Finally, all data points whose paths converge to the exact same mode are grouped into the same cluster. To set the bandwidth parameter $\lambda$, we use the automatic selection method from sklearn~\cite{scikit-learn}\footnote{\url{https://scikit-learn.org/stable/modules/generated/sklearn.cluster.estimate\_bandwidth.html}}.

While the original Density Peak Clustering (DPC) proposal~\cite{dpc} requires human interaction and the bandwidth as a critical hyperparameter, extensions such as \texttt{ADPC}~\cite{adpc} introduce strategies to circumvent these downsides. \texttt{ADPC} automatically identifies cluster centers as local density peaks that are well separated from points of higher density, and assigns the remaining points to the nearest cluster center. To avoid manual parameter tuning, it adaptively optimizes the bandwidth and density thresholds by evaluating candidate partitions using the Silhouette score.

\texttt{DPA}~\cite{dpa} is an automatic extension of DPC that combines a local density estimate with statistical error analysis. By evaluating whether the drop in density between two peaks is statistically significant, it automatically filters out false, noise-induced modes.

\noindent\textbf{Spectral clustering.}
The most well-known spectral clustering-based technique for selecting the number of clusters is the \texttt{Eigengap} method \cite{spectralClustering}. After sorting the eigenvalues of the normalized Laplacian matrix in ascending order, the intuition is ``to choose the number $k$ such that all
eigenvalues $\lambda_1, \dots, \lambda_k$  are very small, but $\lambda_{k+1}$ is relatively large'' \cite{spectralClustering}. While many studies and tutorials (e.g., \cite{azran2006spectral}) derive the optimal $k$ directly from the maximum difference between consecutive eigenvalues, we argue this ignores the requirement that eigenvalues up to $\lambda_k$ should remain small. Therefore, we penalize eigenvalue growth prior to $k$ and define the optimal $k$ as
\begin{equation*}
    \underset{k\in{\{1, \dots, k_\text{max}\}}}{\text{argmax}} (\lambda_{k+1} - \lambda_{k}) - (\lambda_{k} - \lambda_{1}).
\end{equation*}
The resulting $k$ is subsequently used for $k$-means clustering in the spectral embedding spanned by the first $k$ eigenvectors.

\texttt{ASC}~\cite{asc2010} formalizes the best eigengap as the first local peak that strictly exceeds all preceding gaps. Given the set of eigengaps $g = \{\lambda_{i+1} - \lambda_{i} \}_{i=1}^{n-1}$, the optimal $k$ is selected as the smallest index that satisfies
\begin{equation*}
    \text{min} \left\{ k\in{\{2, \dots, k_\text{max}\}} \mid \forall_{j < k}: g_j < g_k \quad \wedge \quad g_k > g_{k+1} \right\}.
\end{equation*}
Cluster assignments are then obtained via cosine similarity between rows of the data matrix considering the first $k$ eigenvectors.

\texttt{STSC}~\cite{stsc2004} first computes the eigenvectors $V \in \mathbb{R}^{n \times n}$ of the Laplacian matrix. Let $V_k \in \mathbb{R}^{n \times k}$ represent the first $k$ columns of $V$ and $R \in \mathbb{R}^{k \times k}$ be a rotation matrix. STSC iteratively increases $k$ to minimize the cost function
\begin{equation*}
    J=\sum_{i=1}^n \sum_{j=1}^k \frac{Z_{ij}}{M_i^2}
\end{equation*}
where $Z = V_k R$ and $M_i = \text{max}_j~Z_{ij}$. While the original proposal updates $R$ using Givens rotations, we optimize $R$ via singular value decomposition and gradient descent using ADAM~\cite{kingma2015adam} with a learning rate of $0.1$ to prevent scaling issues. The final cluster assignment for sample $x_i$ corresponds to argmax of the $i$-th row of $Z$.

\noindent\textbf{Other intrinsic methods.}
Affinity Propagation (\texttt{AP})~\cite{apclustering} clusters data by allowing each data point to compete to be a potential exemplar. It iteratively exchanges real-valued messages between pairs of points to estimate both exemplar suitability and assignment preferences. Once the messages converge, the selected exemplars determine the final cluster assignments. The preference parameter controls the number of clusters and is typically initialized to the median pairwise similarity.

Torque Clustering (\texttt{Torque})~\cite{torque} is an autonomous hierarchical clustering algorithm inspired by the gravitational physics of galaxy mergers. It constructs a hierarchy by iteratively merging each cluster with its nearest neighbor of higher mass, while discouraging mergers between large, well-separated clusters. Each merge is evaluated using a criterion based on the product of the cluster masses and the squared distance between them. The final flat partition is obtained by identifying and removing abnormal connections corresponding to simultaneous peaks in mass and distance. Apart from an optional toggle to account for noise and outliers, the method is parameter-free.

\section{Synthetic Data Generation}
\label{sec:app-data}

\begin{figure}[htp!]
    \centering
    \begin{subfigure}{\linewidth}
        \centering
        \includegraphics[width=0.55\linewidth]{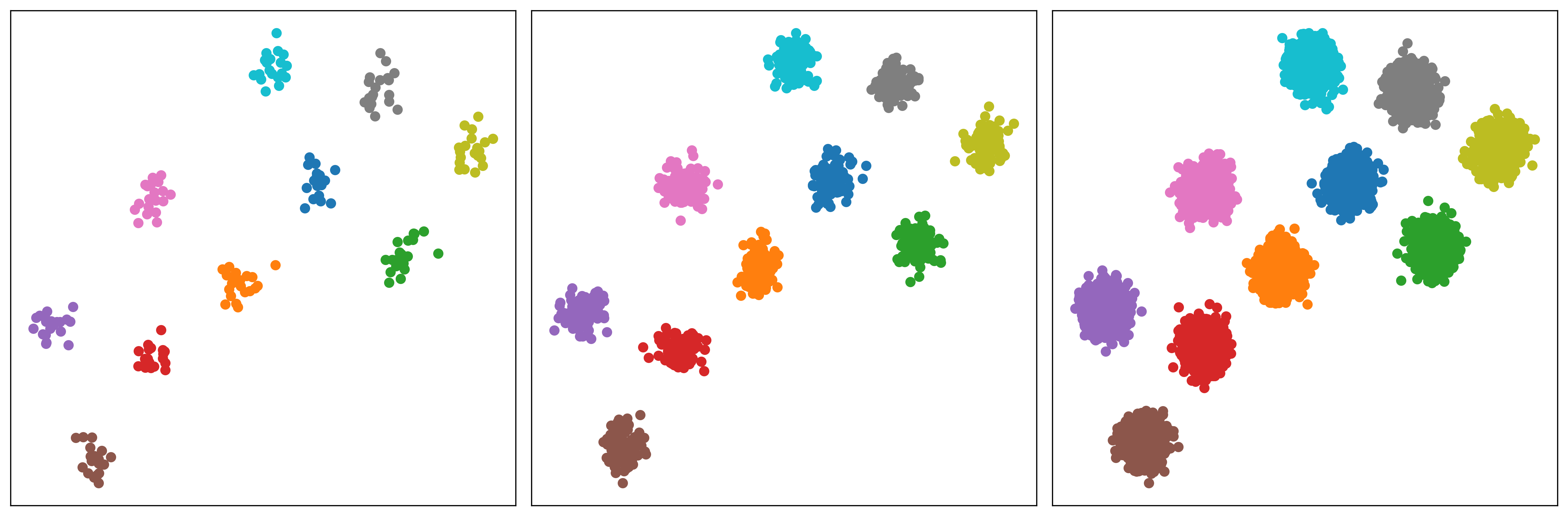}
        \caption{Data points per cluster $n_j$: $20$ (left), $100$ (center) and $1000$ (right)}
        \label{fig:gaussian_samples}
    \end{subfigure}
    \hfill
    \begin{subfigure}{\linewidth}
        \centering
        \includegraphics[width=0.55\linewidth]{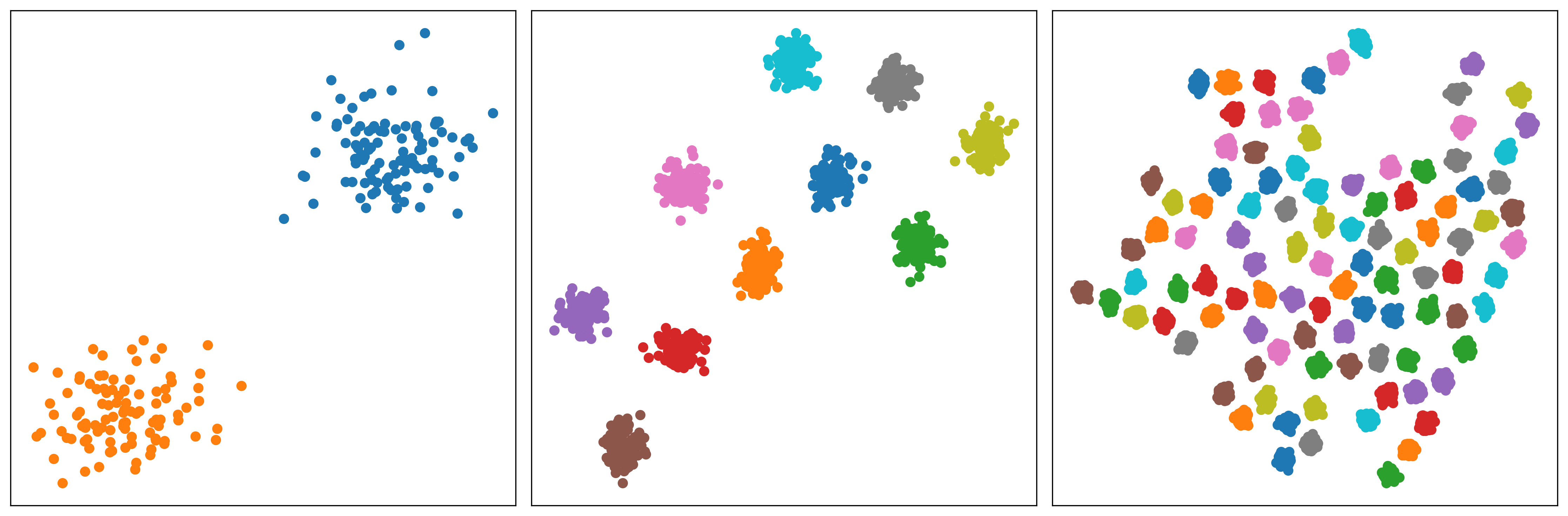}
        \caption{Number of clusters $k$: $2$ (left), $10$ (center) and $100$ (right)}
        \label{fig:gaussian_clusters}
    \end{subfigure}
    \hfill
    \begin{subfigure}{\linewidth}
        \centering
        \includegraphics[width=0.55\linewidth]{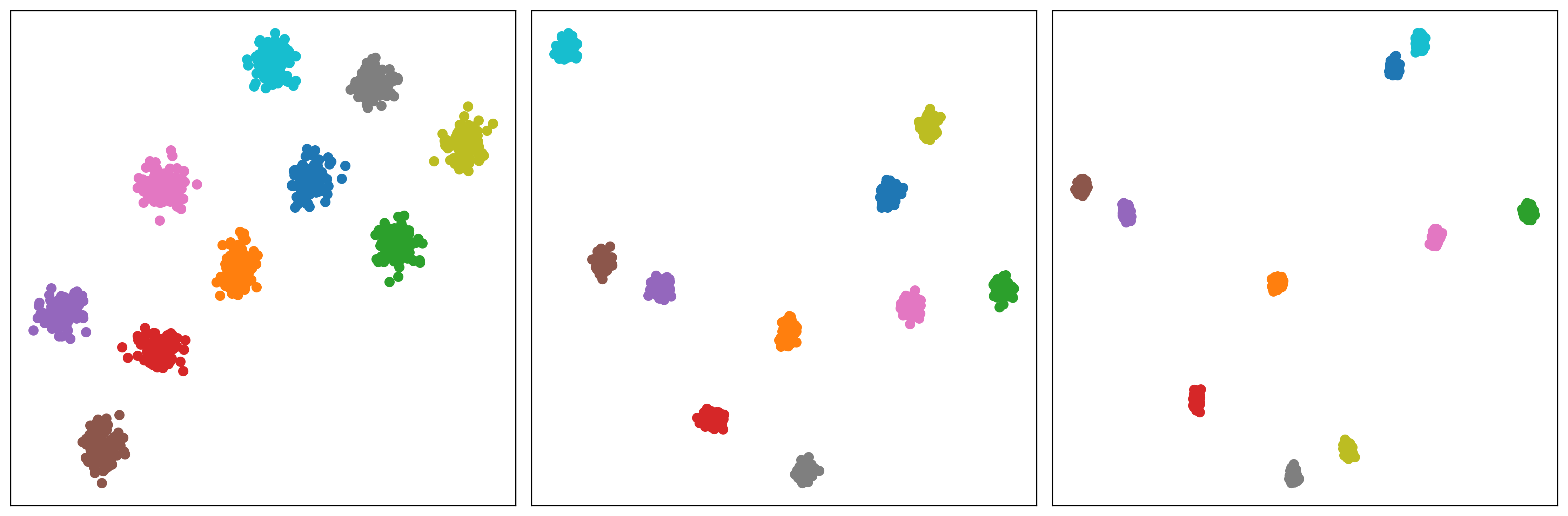}
        \caption{Spacing irregularity $\tau$: $1$ (left), $4$ (center) and $10$ (right)}
        \label{fig:gaussian_regularity}
    \end{subfigure}
    \hfill
    \begin{subfigure}{\linewidth}
        \centering
        \includegraphics[width=0.55\linewidth]{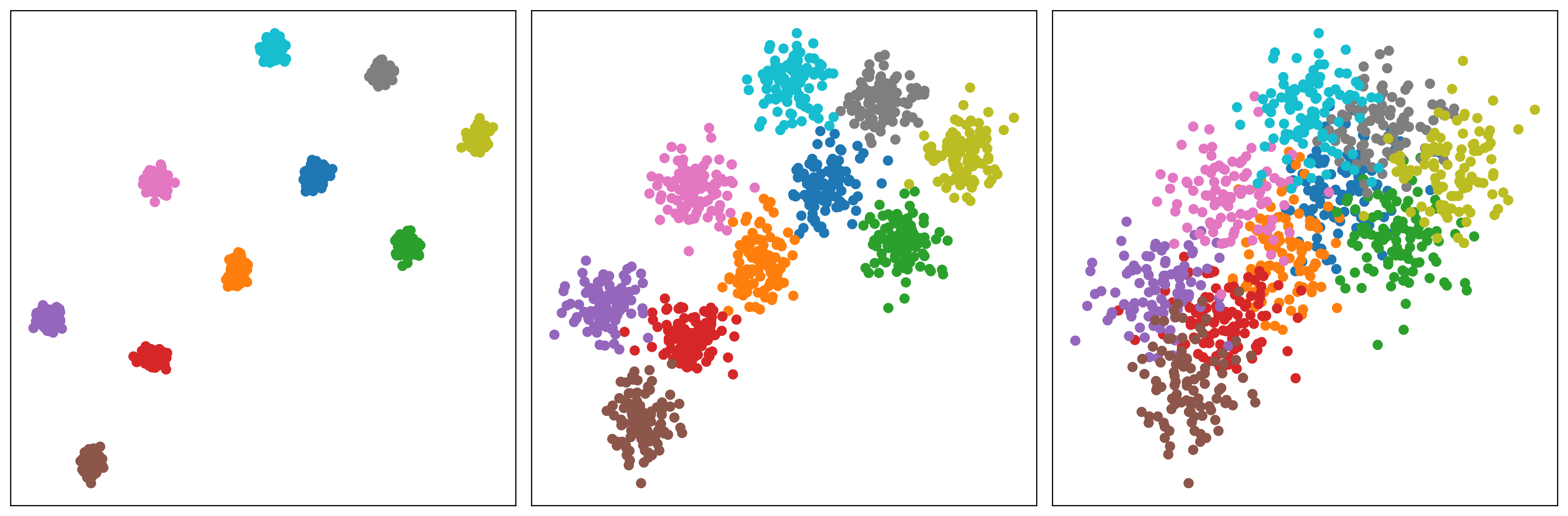}
        \caption{Gaussian variance $\sigma$: $0.05$ (left), $0.2$ (center), $0.4$ (right)}
        \label{fig:gaussian_var}
    \end{subfigure}
    \hfill
    \begin{subfigure}{\linewidth}
        \centering
        \includegraphics[width=0.55\linewidth]{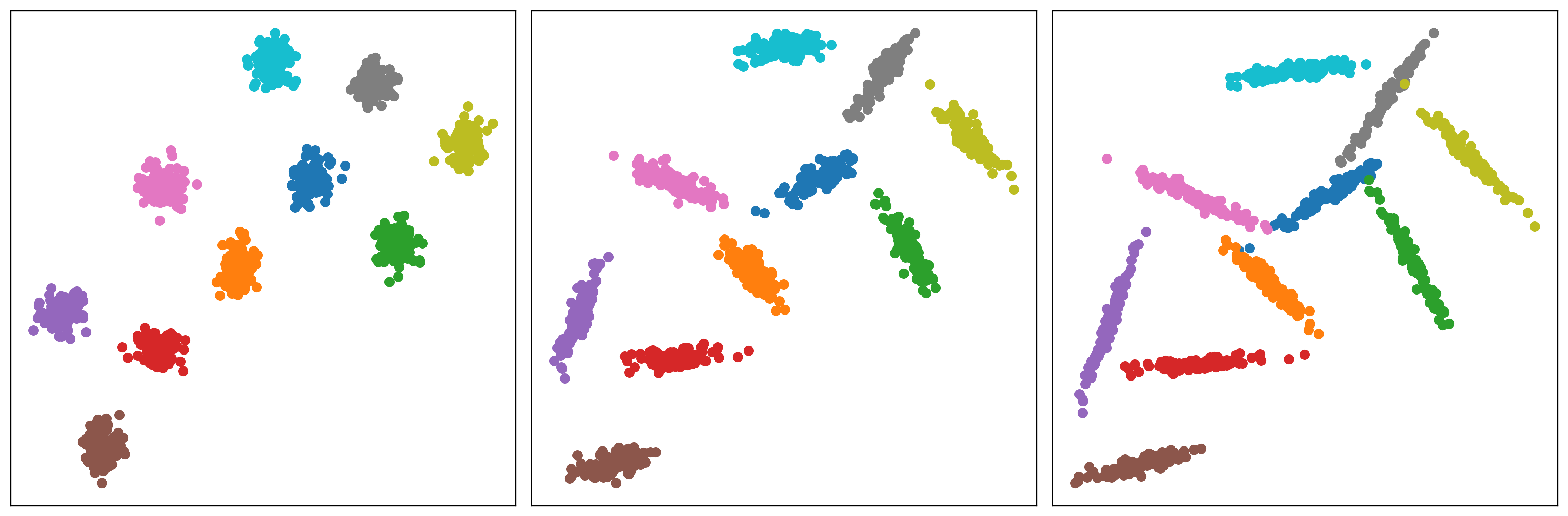}
        \caption{Anisotropic clusters with elongation factor $q$:  $1$ (left), $4$ (center), $10$ (right)}
        \label{fig:gaussian_elongation}
    \end{subfigure}
    \hfill
    \begin{subfigure}{\linewidth}
        \centering
        \includegraphics[width=0.55\linewidth]{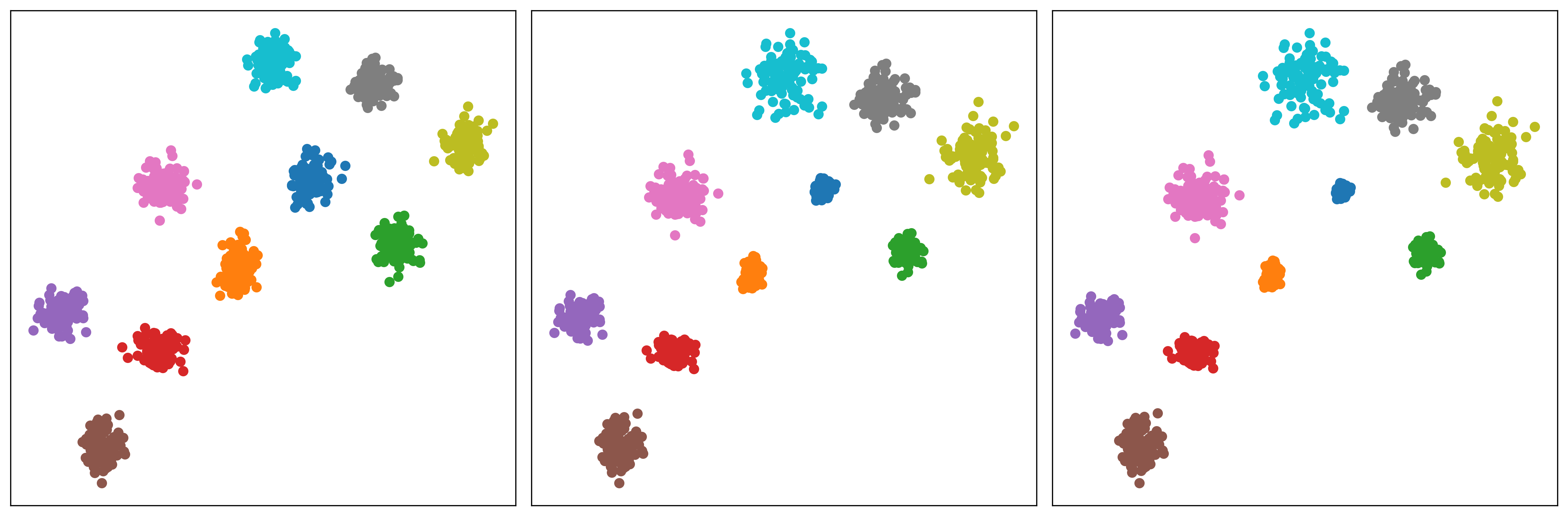}
        \caption{Density difference with ratio: $1$ (left), $4$ (center) and $6$ (right)}
        \label{fig:gaussian_density_diff}
    \end{subfigure}
    \caption{Illustration of synthetic Gaussian datasets in 2D under various parameter settings. }
    \label{fig:datasets_gaussian}
\end{figure}

\begin{figure}[htp!]
    \centering
    \begin{subfigure}{\linewidth}
        \centering
        \includegraphics[width=0.55\linewidth]{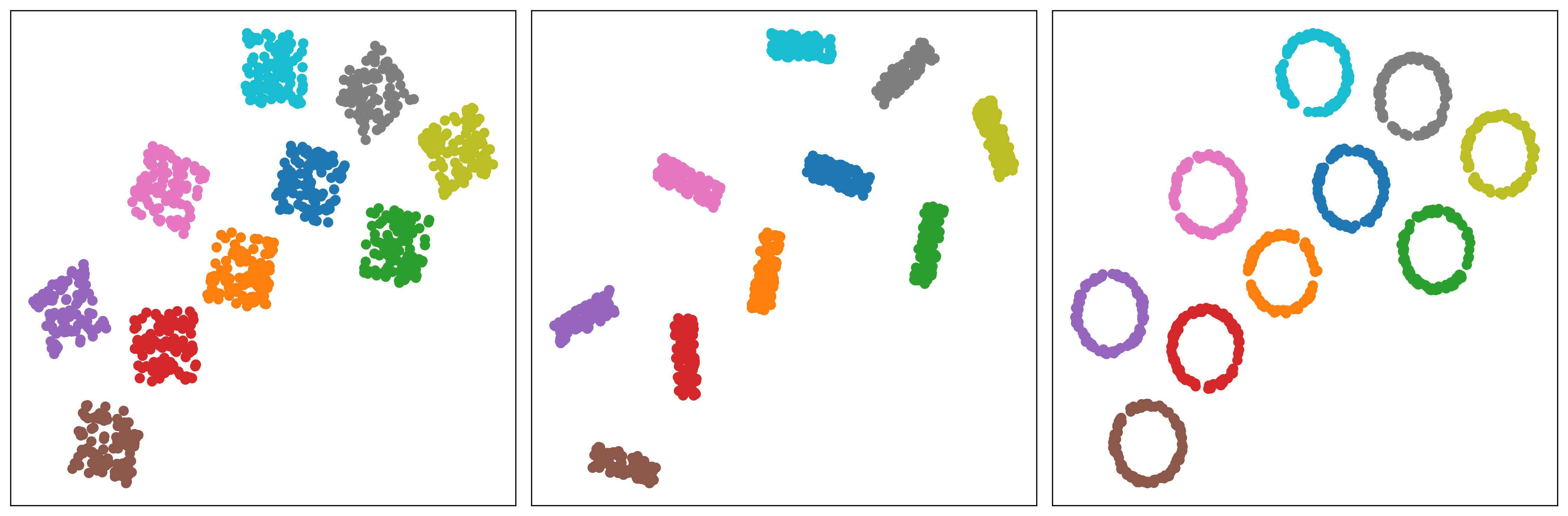}
        \caption{Cubes (left), rectangles (center), and shells (right).}
        \label{fig:rectangles}
    \end{subfigure}
    \hfill
    \begin{subfigure}{\linewidth}
        \centering
        \includegraphics[width=0.55\linewidth]{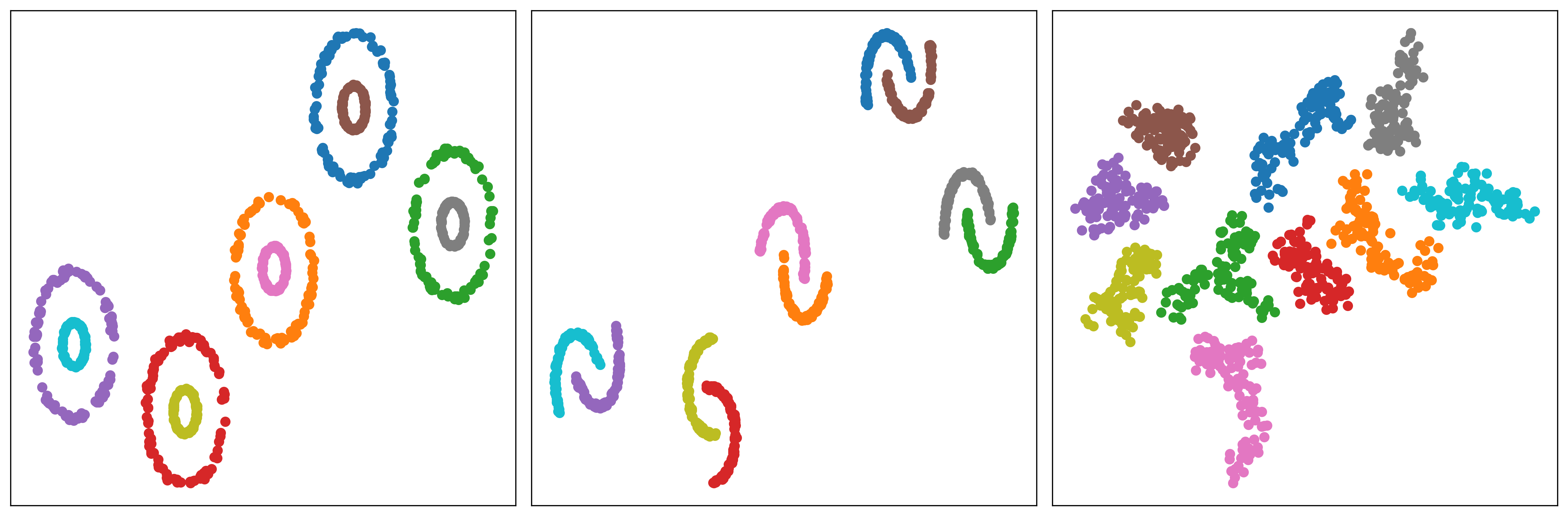}
        \caption{Nested-shells (left), Moons (center), and DENSIRED (right).}
        \label{fig:shells}
    \end{subfigure}
    \hfill
    \caption{Illustrative examples of geometric and topological benchmark datasets in 2D.}
    \label{fig:datasets_top}
\end{figure}

\begin{figure}[htp!]
    \centering
    \begin{subfigure}{\linewidth}
        \centering
        \includegraphics[width=0.55\linewidth]{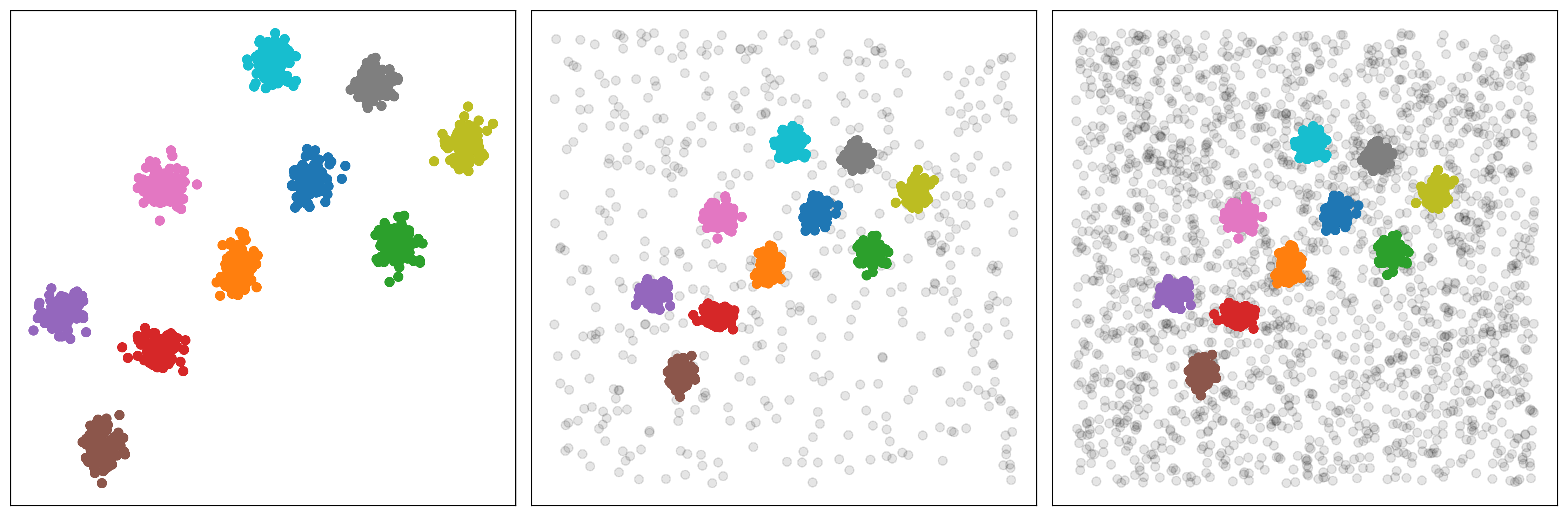}
        \caption{Ratio of outliers to inliers: $0$ (left), $0.5$ (center) and $2$ (right)}
        \label{fig:gaussian_outliers}
    \end{subfigure}
    \hfill
    \begin{subfigure}{0.66\linewidth}
        \centering
        \includegraphics[width=0.55\linewidth]{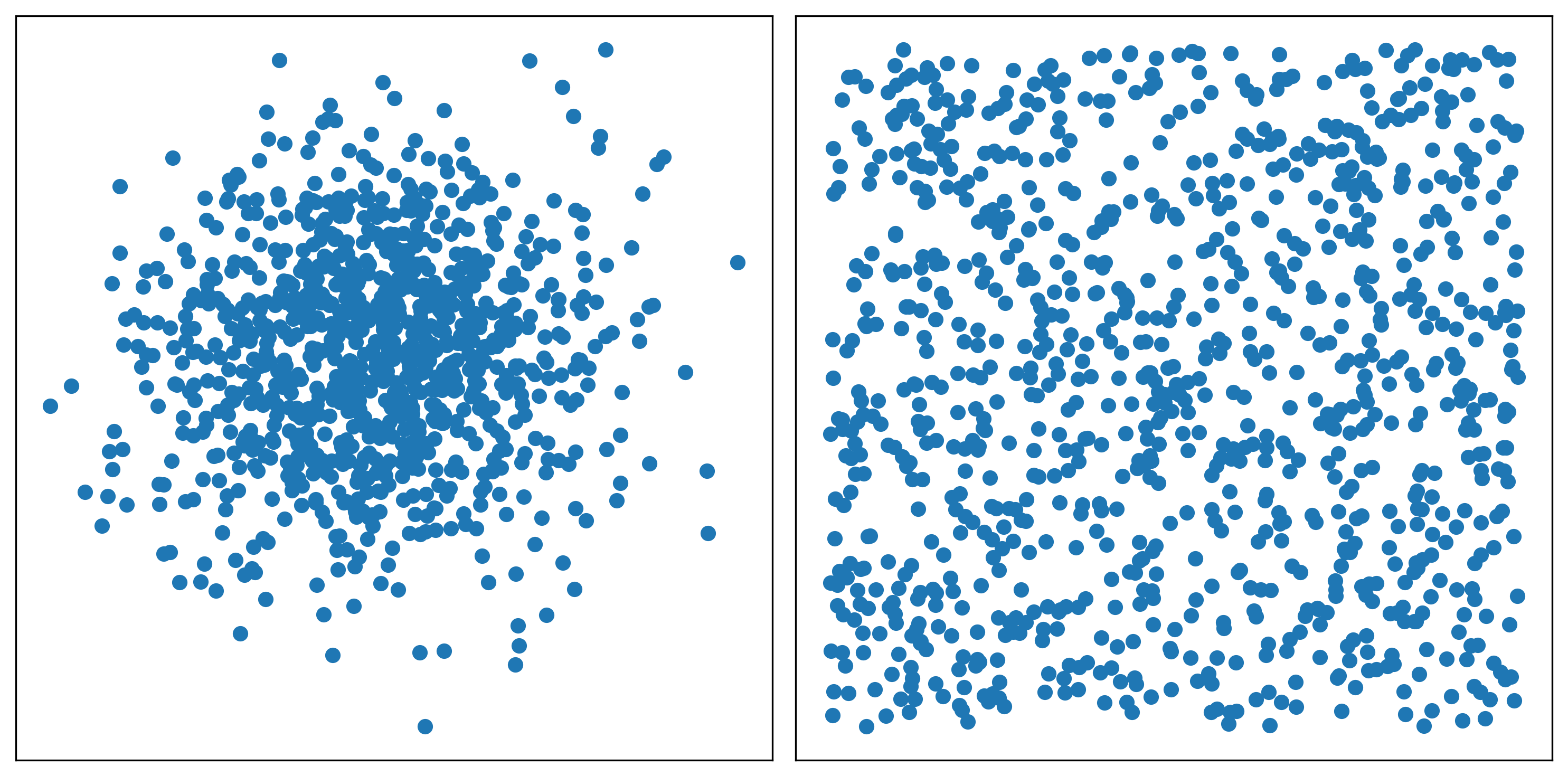}
        \caption{Gaussian (left) and Uniform noise (right).}
        \label{fig:noise}
    \end{subfigure}
    % \hfill
    \caption{The top row shows examples of datasets in 2D under different outlier ratios, while the bottom row hows datasets without any clustering structure.}
    \label{fig:datasets_noise}
\end{figure}

In this section, we describe the synthetic data generation process. We first explain the construction of Gaussian clusters, and then the generators for non-Gaussian clusters with varying geometry and topology. To illustrate the resulting datasets, \Cref{fig:datasets_gaussian}, \Cref{fig:datasets_top}, and \Cref{fig:datasets_noise} show representative examples in two dimensions.

\noindent\textbf{Gaussian data.}
We generate synthetic data in a $d$-dimen\-s\-ional Euclidean space with $k$ Gaussian clusters. Our procedure first constructs the cluster centers and then samples data points around each center. 
To make the cluster geometry comparable across datasets, we choose the centers so that the minimum Euclidean distance between any two centers is one. In our default setting, we further enforce that each center has at least one neighboring center at exactly unit distance. This fixes the scale of cluster separation and prevents configurations with either overly close or overly isolated centers. The main advantage of this design is that changes in clustering difficulty can be attributed to the parameters of interest, such as the cluster variance, dimension, or number of clusters, rather than uncontrolled variation in the relative placement of the centers.

\smallskip \noindent
\emph{Cluster centers:}
Let $\mathcal{M} \subseteq \mathbb{R}^d$ denote the set of cluster centers. We initialize $\mathcal{M}$ with a single center at the origin, i.e., $\mathcal{M} = \{(0)^d\}$ and iteratively add centers until $|\mathcal{M}| = k$. To propose a new center, we choose an existing reference center $\mu_j \in \mathcal{M}$ uniformly at random and then sample a random unit vector $\mathbf v \in \mathbb{R}^d$ such that $\|\mathbf v\|_2 = 1$ and a random scale $u \sim \text{Uniform}(1, \tau)$, with $\tau \geq 1$, and the proposed new center will be
\[
\widehat \mu=\mu_j + u\mathbf{v},
\]
$\widehat \mu$ is accepted if and only if it is at least at a distance of one unit from every center in $\mathcal{M}$, i.e., 
\[
\| \widehat \mu - \mu_t\|_2 \geq 1 \qquad \text{for every} 
\quad \mu_t \in \mathcal{M}.
\]
If the proposed center is accepted, then $\mathcal{M} \gets \mathcal{M} \cup \{\widehat{\mu}\}$; otherwise, a new proposal is drawn, and the process continues until $|\mathcal{M}|=k$.

By construction, any two centers in $\mathcal{M}$ are separated by an Euclidean distance of at least $1$ and have maximum distance of $\tau$ to the reference center. With $\tau = 1$, every center added after the initial center lies exactly unit distance away from the reference center used for generation and thus, for $k \geq 2$, every center has at least one neighboring center at distance $1$. When $\tau > 1$, the proposed centers are at most $\tau$ distance from the reference. Increasing $\tau$ generates more irregular and distant center placements.

\smallskip \noindent
\emph{Gaussian clusters:} Given centers $\mathcal{M}=\{\mu_1,\dots,\mu_k\}$, we generate the inlier points of cluster $j$ from a $d$-dimensional Gaussian distribution, $x \sim \mathcal{N}(\mu_j,\Sigma_j)$, where $\Sigma_j \in \mathbb{R}^{d \times d}$ is the cluster covariance matrix that determines the extend and shape of cluster $j$.

For isotropic clusters, all directions have the same standard deviation. We set, 
$\Sigma_j = \sigma_j^2 \mathbb{I}_d$. where $\sigma_j>0$ is the standard deviation of cluster $j$, and $\mathbb{I}_d$ is the $d\times d$ identity matrix. Thus, larger values of $\sigma_j$ produce more dispersed clusters.
To generate anisotropic, or elongated, clusters, let $q \geq 1$ denote the elongation ratio. We define the principal standard deviations as
\[
a_1 = \sigma_jq^{(d-1)/d}, \qquad a_2=\cdots=a_d = \sigma_jq^{-1/d}.
\]
The resulting ratio between the longest and shortest principal standard deviations is
$\frac{a_1}{a_2}=q$. Note that $q=1$ recovers the isotropic case, whereas larger values of $ q$ produce more elongated clusters. The axis-aligned covariance matrix is 
${\Sigma}'_j = \operatorname{diag}(a_1^2,\ldots,a_d^2)$.

Finally, to avoid restricting elongated clusters to the coordinate axes, we sample an independent random orthogonal matrix $\mathbf{Q}_j$ for cluster $j$ and receive the final covariance matrix through
${\Sigma}_j = \mathbf{Q}_j {\Sigma}'_j\mathbf{Q}_j^\top$.
This rotation preserves the cluster's scale and elongation while assigning it a random orientation in $\mathbb{R}^d$.

In \Cref{fig:datasets_gaussian}, we illustrate representative two-dimensional Gaussian datasets under several parameter settings: varying the number of points in each clusters $n_j = \{20,100, 1000\}$ in \Cref{fig:gaussian_samples}; number of clusters $k=\{2,10,100\}$ in \Cref{fig:gaussian_clusters}; maximum proposal vector length scale (cluster spacing irregularity) $\tau \in \{1, 4, 10\}$ in \Cref{fig:gaussian_regularity}; cluster spread $\sigma=\{0.05, 0.2, 0.4\}$ in \Cref{fig:gaussian_var}; elongation factor $q=\{1,4,10\}$ in \Cref{fig:gaussian_elongation}; and density variation ratio $\{1,4, 6\}$ in \Cref{fig:gaussian_density_diff}.

\noindent\textbf{Geometric and topological data.}
We generate clusters with non-ellipsoidal geometries under a diverse set of shape assumptions. The resulting datasets include rotated hypercubes, hyperrectangles, hyperspherical shells, nested hyperspherical shells, moons, and arbitrary density-based clusters.

\smallskip
\noindent
\textit{Hyperrectangles and hypercubes.}
To generate rectangular clusters, we first sample points uniformly from an axis-aligned hyperrectangle centered at the origin and then apply a random rotation followed by a translation to the cluster center $\mu_j$, which is sampled similarly to the Gaussian data. For a hypercube with side length $2w$, we sample
\[
    \mathbf{u} = (u_1, \dots, u_d), \ u_i \sim \text{Uniform}(-w,w),
\]
and set $x = \mu_j + \mathbf{Q}_j \mathbf{u}$,
where $\mu_j \in \mathbb{R}^d$ is the center of cluster $j$ and $\mathbf{Q}_j$ is the random orthogonal matrix for cluster $j$. This generates a randomly oriented hypercube centered at $\mu_j$. 

The construction for hyperrectangles is analogous, except the side lengths differ across coordinates. In our experiments, we obtain a hyperrectangle by shrinking the first coordinate by a factor $\lambda \in (0,1)$, while keeping the remaining coordinates unchanged. Thus, we sample
\[
    u_1 \sim \text{Uniform}(-\lambda w, \lambda w), \ u_i \sim \text{Uniform}(-w,w), i\neq 1,
\]
and again set $x=\mu_j+\mathbf{Q}_j \mathbf{u}$. The random rotation ensures that the resulting rectangular clusters are not aligned with the coordinate axes. 
In our experiments, we use side lengths $2w = 0.6$ and $\lambda=0.3$. See \Cref{fig:rectangles} for illustrative examples.

\smallskip
\noindent
\textit{Hyperspherical shells and nested shells.}
Next, we generate hyperspherical shell clusters, which are the $d$-dimen\-sio\-nal analogue of annuli or rings. For each point in cluster $j$, we first sample a random unit direction $\mathbf{v} \in \mathbb{R}^d$, with $\| \mathbf{v} \|_2 =1$. We then sample the radius $r \sim \text{Uniform}(a,b)$, with $0 < a < b < 1$ and generate the point as
\[
    x = \mu_j + r v.
\]
Thus, all points in the cluster will lie on the hyperspherical shell
\[
    \{x\in \mathbb{R}^d: a \leq || x - \mu_j ||_2 \leq b \}.
\]
This construction creates ring-like clusters in two dimensions and shell-like clusters in higher dimensions, with radial thickness controlled by the interval $[a,b]$.

Finally, we generate nested hyperspherical shells by sampling two shell-shaped clusters with a common center but disjoint radial intervals. Specifically, for a shared center $\mu_j = \mu_j'$, the inner shell uses radii $r_1 \in(a_1, b_1)$ and the outer shell uses radii $r_2 \in (a_2, b_2)$, where 
\[
    0 < a_1 < b_1 < a_2 < b_2 < 1.
\]
This construction creates two concentric shell clusters separated by a radial gap of $a_2-b_1$. In our experiments, we use the radius bounds $b=0.35$, $a = 0.9 \cdot b$ for regular shells and $a_2 = a, b_2 = b$ and $b_1 = 0.3 \cdot b_2$, $a_1 = 0.9 \cdot b_2$ for nested shells.

\emph{Moons}. We also generate a high-dimensional generalization of the classic interlocking two-moons dataset\footnote{\url{https://scikit-learn.org/stable/modules/generated/sklearn.datasets.make_moons.html}}. Each moon-pair $j$ and $j+1$ has a common center $\mu_j$ and an orientation $s_j = +1$ and $s_{j+1}=-1$. To generate a point for
moon $t \in \{j, j+1\}$, we first sample a direction on the half-circle by drawing $\mathbf{\tilde{v}} \sim \mathcal{N}(0, I_2)$ and replace its first component by $\mathbf{\tilde{v}} _1 \gets s_t|\mathbf{\tilde{v}}_1|$. The direction is then normalized by $\mathbf{v} = \frac{\mathbf{\tilde{v}}}{||\mathbf{\tilde{v}}||}$. Afterward, we sample a radius $r \sim \text{Uniform}(a,b)$ with $0 < a < b < 1$ as with shell data. The first two coordinates of the point are
$$
x_{1:2} = \mu_j + \begin{pmatrix} 0 \\ s_j(a+b)/4 \end{pmatrix} + r \begin{pmatrix} \alpha v_1 - s_j \beta \\ v_2 \end{pmatrix},
$$
where $\alpha = 1.2$ and $\beta= 0.2$. The factor $\alpha$ stretches the moon horizontally, and the shift $s_j\beta$ pulls its tips past the center so that the two moons interlock. The remaining coordinates $x_3, \dots, x_d$ are sampled i.i.d.\ from $\mathrm{Uniform}(0, b-a)$. In our experiments, we use $b=0.2$ and $a=0.9 \cdot b$. Finally, each moon-pair is rotated using a common rotation matrix $\mathbf{Q}_j$.

\emph{DENSIRED}. Clusters are generated using the DENSIRED data generator \cite{densired} with parameters $\texttt{radius}=1$ (a range around core centers where points can be generated), $\texttt{step}=1$ (base distance between cores), $\texttt{min\_dist} = 1.5$ (minimum distance between cores), $\text{core\_num}=200$, and $\text{clu\_ratios} = (1,\dots,1)\in \mathbb{N}^k$ (equal number of points in each cluster). All other parameters are left to their default values. 

See \Cref{fig:shells} for examples of these non-Gaussian clusters.

\noindent\textbf{Outliers, inliers and noise.}
In some benchmark instances, we add outlier points to perturb otherwise clean cluster structures. We generate $n_{\operatorname{outliers}}$ global outliers uniformly from a bounding box containing all cluster centers.
The total number of points in the generated dataset is 
\[
    n = n_{\operatorname{outliers}} + n_{\operatorname{inliers}},
\]
where $n_{\operatorname{inliers}}= \sum_{j=1}^k n_j$. The effect of adding outliers is illustrated in \Cref{fig:gaussian_outliers}

Other typical impurities are irrelevant or spurious features. We optionally add noise features by first creating the $d$ cluster-relevant feature-vectors and then append $d_\text{noise}$ feature-vectors with Gaussian noise $x = (x_1, \dots, x_d, \epsilon_{1}, \dots, \epsilon_{d_\text{noise}})$, where $\epsilon_i \sim \mathcal{N}(0,1)$ for all $i \in [d_\text{noise}]$.

Finally, we also generate data without any clustering structure, i.e., $k=1$, by sampling from a single standard Gaussian with $\mathcal{N}(0,1)$ or $\text{Uniform}(0,1)$ distribution. An illustrative example of Gaussian and uniform non-structure data is shown in \Cref{fig:noise}.

\section{Additional Details regarding the Experimental Setting}
\label{sec:app-experimentalSetting}

In this section, we provide additional details for the data and give information about their usage in the experiments. We also provide details about the hyperparameter choices and implementations of the methods considered.

\subsection{Data Factors}

\textit{Overlap} changes the Gaussian cluster spread. The setting values are standard deviations $\sigma$. 
\textit{Elongation} controls the anisotropic factor for the clusters. The setting values correspond to the elongation ratio $q$ (see \Cref{sec:app-data}).
\textit{Noise features} sets the number of irrelevant noise features. The noise features are sampled from a standard Gaussian distribution; see details in \Cref{sec:app-data}.

\textit{Varying density} adjusts the difference in the cluster spreads. Let $u_{\operatorname{dens}} \in [1, \infty)$ denote the density difference setting value. We set the cluster standard deviations such that the ratio of the largest standard deviation $\sigma_{\operatorname{max}}$ and the smallest standard deviation $\sigma_{\operatorname{min}}$ equals 
$$
u_{\operatorname{dens}} = \frac{\operatorname{max}_{j \in [k]}(\sigma_j)}{\operatorname{min}_{j \in [k]}(\sigma_j)}=\frac{\sigma_{\operatorname{max}}}{\sigma_{\operatorname{min}}}.
$$
The standard deviations of the remaining clusters are linearly interpolated between $\sigma_{\operatorname{min}}$ and  $\sigma_{\operatorname{max}}$. Finally, all standard deviations are scaled so that their mean equals $0.1$ (the base standard deviation).

\textit{Cluster size imbalance} controls the difference in cluster sizes. Let $u_{\operatorname{size}}$ denote the ratio of largest and smallest cluster sizes
$$
u_{\operatorname{size}}=\frac{\operatorname{max}_{j \in [k]}(n_j)}{\operatorname{min}_{j \in [k]}(n_j)}=\frac{n_{\operatorname{max}}}{n_{\operatorname{min}}}.
$$
We select the cluster sizes similarly by linearly interpolating the remaining cluster sizes between the smallest and the largest and scaling them such that the overall number of points is $\sum_{j\in[k]}n_j$ (usually this is equal to $1000$). 

\textit{Outliers} sets the number of outliers to inlier points. The setting values are the ratio of outliers to inliers, denoted by $o_r = \frac{n_{\operatorname{outliers}}}{n_{\operatorname{inliers}}}$, where $n_{\operatorname{inliers}}=\sum_{j\in[k]}n_j$ is the number of inlier points and $n_{\operatorname{outliers}}$ is the number of outliers.

\subsection{Real-world datasets}
\label{app:realdata}

In our benchmark, we use a diverse set of real-world datasets. We selected the datasets such that they span different domains and data characteristics such as $n$ from $210$ to $10992$, $k$ from $2$ to $100$, and $d$ from $7$ to $20531$. We consider the image datasets Optdigits~\cite{uciRepository} (written digits), NrLetters~\cite{nrletters} (colored letters), and Coil100~\cite{coil100} (objects), the text dataset BBCSport~\cite{greene2006practical} (sport articles), the timeseries dataset Symbols\footnote{\url{https://www.timeseriesclassification.com/}} (drawn symbols) as well as the tabular datasets Pendigits~\cite{uciRepository} (written digits), Soybean~\cite{uciRepository} (biology), Mult. Features~\cite{uciRepository} (written digits), Seeds~\cite{uciRepository} (biology), BreastCancer~\cite{uciRepository} (medicine), and GeneExp~\cite{uciRepository} (biology).

In \Cref{tab:real-data-char}, we report for each dataset its size $n$, number of clusters $k$, dimensionality $d$, overlap, density variation, imbalance, and elongation. All characteristics are computed after pre-processing and overlap, density variation, imbalance, and elongation use ground truth labels. Density variation and imbalance are calculated similarly as for the synthetic datasets, i.e., density variation corresponds to $\text{max}_{j,t\in[k]}\sigma_j/\sigma_t$ and imbalance to $\text{max}_{j,t\in[k]}n_j/n_t$. Overlap is calculated as the ratio of $5$-nearest neighbors in a different cluster, i.e., $\frac{1}{n}\sum_{j \in [k]}\sum_{x_i \in C_j}\frac{q_\kappa(x_i)}{5}$, where $q_\kappa(x_i)$ denotes the number of $5$-nearest neighbors of $x_i$ that are not contained in cluster $j$ (the cluster of $x_i$). Elongation is computed as $\frac{1}{k}\sum_{j \in [k]} \text{max}(s_j^{+})/\text{median}(s_j^{+})$, where $s_j^{+}$ are the non-zero singular values of cluster $j$.

\subsection{Pre-processing}

For the synthetic data, we did not use any pre-processing steps. For BBCSport, we use TF-IDF features based on the $1000$ most frequent non-stop-word terms. Furthermore, we removed all rows containing missing values in the Soybean dataset. Optdigits, Soybean, NrLetters, GeneExp, and COIL100 are standardized globally, whereas others are standardized feature-wise. We also downsample COIL100 images to $32 \times 32 \times 3$.

\subsection{Implementations}
For our experiments, we use implementations from standard Python packages whenever available. \texttt{ARI}, \texttt{SIL}, \texttt{DB}, \texttt{CH}, \texttt{OPTICS}, \texttt{HDBSCAN}, \texttt{Mean\-Shift}, and \texttt{AP} use the implementations provided by scikit-learn~\cite{scikit-learn}. The \texttt{GAP} statistic (including its extensions), \texttt{BIC}, \texttt{AIC}, \texttt{CVNN}, \texttt{XMeans}, \texttt{GMeans}, \texttt{DipMeans}, \texttt{pDipMeans}, \texttt{PGMeans}, \texttt{Skinny\-Dip-Uni}, \texttt{Skinny\-Dip-Tailored}, and \texttt{SpecialK} use the implementations provided by ClustPy~\cite{clustpy}. The elbow methods \texttt{Menger}, \texttt{DFDT}, and \texttt{L-Method} use the implementations provided by Kneeliverse~\cite{kneeliverse}. The NaiveElbow uses the implementation from Pyclustering~\cite{pyclustering}, Kneedle uses the implementation provided by the kneed package\footnote{\url{https://pypi.org/project/kneed/}}, and \texttt{DBCV} uses the implementation from the HDBSCAN package~\cite{mcinnes2017hdbscan}. For \texttt{UniForCE}\footnote{\url{https://github.com/gvardakas/UniForCE}}, \texttt{ADPC}\footnote{\url{https://github.com/ethanyxu/ADPclust}}, \texttt{DPA}\footnote{\url{https://github.com/mariaderrico/DPA}}, and \texttt{Torque}\footnote{\url{https://github.com/foxyj13/TorqueClustering}} we reference the source of the implementations via footnotes. Furthermore, for \texttt{BayesianKMeans}, we received a Matlab implementation from the authors. \texttt{ADPC} and \texttt{BayesianKMeans} were re-implemented in Python based on the original versions.
Finally, \texttt{SIL-simpl}, \texttt{Dunn}, \texttt{Hartigan}, \texttt{Jump}, \texttt{S\_dbw}, \texttt{Eigengap}, \texttt{ASC}, and \texttt{STSC} were implemented by us. 

\Cref{tab:hyperparameters} lists the required hyperparameters for each method and provides a concise explanation of how it was chosen in our benchmark experiments. For the spectral-based methods \texttt{Eigengap}, and \texttt{ASC}, we define the affinity matrix using the result of a $\kappa$-nearest neighbor graph $\tilde{A}$ and a RBF kernel with $\sigma=1$. For \texttt{SpecialK}, we follow the original implementation\footnote{\url{https://github.com/Sibylse/SpecialK}} and use a $\kappa$-nearest neighbor graph without RBF kernel. Furthermore, for \texttt{SpecialK}, the final affinity matrix $A$ is defined as $A_{ij}=\frac{1}{2}(\tilde{A}_{ij} + \tilde{A}_{ji})$, whereas for \texttt{Eigengap} and \texttt{ASC}, it is defined as $A_{ij}=\text{max}(\tilde{A}_{ij}, \tilde{A}_{ji})$.

\begin{table*}[htbp]
    \centering
    \caption{List of required hyperparameters and used parameter values.}
    \resizebox{\textwidth}{!}{
    \begin{tabular}{l c l l } 
    \toprule
        Method & Parameter & Parameter Description & Value \\
        \midrule
        \texttt{Kneedle} & $s$ & Smoothing parameters & Use default from the kneedle package \\
        \texttt{Jump} & $t$ & Transformation power & $t=d/2$ (as in the original paper) \\ 
        \texttt{GAP} (+extensions) & $B$ & Number of bootstraps & $B=50$ (used in \cite{weightedGap}) \\
        & $c$ & Indicator defining if PCA should be applied & $c=$ True (usually improves results) \\
        \texttt{CVNN} & $\kappa$ & Number of nearest neighbors & $\kappa=5$ \\
        \texttt{DISCO} & $\kappa$ & min\_points parameter & $\kappa=5$ \\
        \texttt{GMeans} & $\alpha$ & Significance threshold & $\alpha = 0.0001$ (as in the original paper)\\
        \texttt{DipMeans} & $\alpha$ & Significance threshold & $\alpha = 0.001$ (common when using a look-up table for the p-value) \\
         & $v$ & Threshold for considering multimodal clusters & $v=0.01$ (as in the original paper) \\
        \texttt{pDipMeans} & $\alpha$ & Significance threshold & $\alpha = 0.001$ (common when using a look-up table for the p-value) \\
        \texttt{PGMeans} & $\alpha$ & Significance threshold & $\alpha = 0.001$ (as in the original paper) \\
        & $\rho$ & Number of projections & $\rho = \lfloor -2.6198 \log(\alpha) \rfloor + 1 = 19$ (as in the original paper) \\
        \texttt{SkinnyDip-Uni} & $\alpha$ & Significance threshold & $\alpha = 0.05$ (as in the original paper) \\
        \texttt{SkinnyDip-Tailored} & $\alpha$ & Significance threshold & $\alpha = 0.05$ (same as SkinnyDip) \\
        & $o$ & Indicator defining if outliers should be identified & $o = $ False (most datasets do not contain outliers) \\        
        \texttt{SpecialK} & $\alpha$ & Significance threshold  & $\alpha=0.01$ (as in the original paper) \\
         & $d_\text{embed}$ & Dimensionality of the spectral embedding & $d_\text{emb}=200$ (as in the original paper) \\
         & $\kappa$ & Number of nearest neighbors for affinity matrix & $\kappa = 5$ \\
        & $A$ & Affinity matrix & Based on the $\kappa$-nearest neighbor graph \\
        \texttt{MDL-RVQ} & $k_\text{max}$ & Maximum number of clusters & $k_\text{max}=\text{min}(150, n)$ \\
        & $\delta$ & Precision when encoding probability densities & Minimum feature-wise distance larger than zero \\
        & $\zeta$ & Cost of encoding a vector & $\sum_{l \in [d]}\left(\log_2(\text{max}(X_{\cdot l})-\text{min}(X_{\cdot l}))-\log_2(\delta)\right)$\\
        \texttt{RIC} & $k_\text{max}$ & Maximum number of clusters & $k_\text{max}=\text{min}(150, n)$ \\
        & $\delta$ & Precision when encoding probability densities & Minimum feature-wise distance larger than zero \\
        & $\zeta$ & Cost of encoding a vector & $\sum_{l \in [d]}\left(\log_2(\text{max}(X_{\cdot l})-\text{min}(X_{\cdot l}))-\log_2(\delta)\right)$\\
        & $t$ & Number of unsuccessful merges before stopping & $t=10$\\
         \texttt{UniForCE} & $\alpha$ & Significance threshold & $\alpha=0.001$ (as in the original paper) \\
         & $n_\text{min}$ & Minimum cluster size & $n_\text{min}=25$ (as in the original paper) \\
         & $k_\text{max}$ & Maximum number of clusters & $k_\text{max}=\text{min}(150, n/n_\text{min})$ \\
        \texttt{OPTICS} & $\kappa$ & min\_points parameter & $\kappa=5$ \\
         & $\xi$ & Steepness threshold & $\xi=0.05$ (default in scikit-learn) \\
        \texttt{HDBSCAN} & $\kappa$ & min\_points parameter & $\kappa=5$ (also used as minimum cluster size, i.e., $\kappa = n_\text{min}$)\\
        \texttt{MD-DBSCAN} & $\kappa$ & Number of nearest neighbors & $\kappa=5$ (also used as minimum cluster size, i.e., $\kappa = n_\text{min}$)\\
        & $\omega$ & Factor specifying the allowed density difference & $\omega = 2.5$ (as in the original paper) \\
        \texttt{MeanShift} & $\lambda$ & Bandwidth & $30\%$ quantile of all pairwise distances (from scikit-learn) \\
        \texttt{ADPC} & $k_\text{max}$ & Maximum number of clusters & $k_\text{max}=150$ (same as for post-hoc methods) \\
        & $AC$ & Strategy for filtering potential centroids & We apply both available strategies ($AC1$ and $AC2$) \\
        & $a$ & Quantile used for filtering centroids & $a=0.1$ (as in the original paper) \\
        \texttt{DPA} & $z$ & Statistical confidence threshold & $z=1.0$ (default in the implementation) \\
        \texttt{Eigengap} & $\kappa$ & Number of nearest neighbors for affinity matrix & $\kappa = 5$ \\
        & $A$ & Affinity matrix & Based on the $\kappa$-nearest neighbor graph \\
        \texttt{ASC} & $\kappa$ & Number of nearest neighbors for affinity matrix & $\kappa = 5$ \\
        & $A$ & Affinity matrix & Based on the $\kappa$-nearest neighbor graph \\
        \texttt{STSC} & $\kappa$ & Number of nearest neighbors for affinity matrix & $\kappa = 5$ \\
        & $A$ & Affinity matrix & Based on a locally-scaled fully connected graph (described in the paper) \\
        & $O$ & Optimization parameters & We use the ADAM optimizer with a learning rate of $0.1$ \\
        \texttt{AP} & $\gamma$ & Damping factor & $\gamma = 0.5$ (default in scikit-learn)\\
        & $\psi$ & Preference parameter & Median of the affinity matrix (default in scikit-learn)\\
        \texttt{Torque} & $o$ & Indicator defining if outliers should be identified & $o = $ False (most datasets do not contain outliers) \\
    \bottomrule
    \end{tabular}
    }
    \label{tab:hyperparameters}
\end{table*}

\section{Relationship Between the Methods}
\label{sec:app-relationship}

\begin{figure*}[t]
    \centering
    \includegraphics[width=0.9\linewidth]{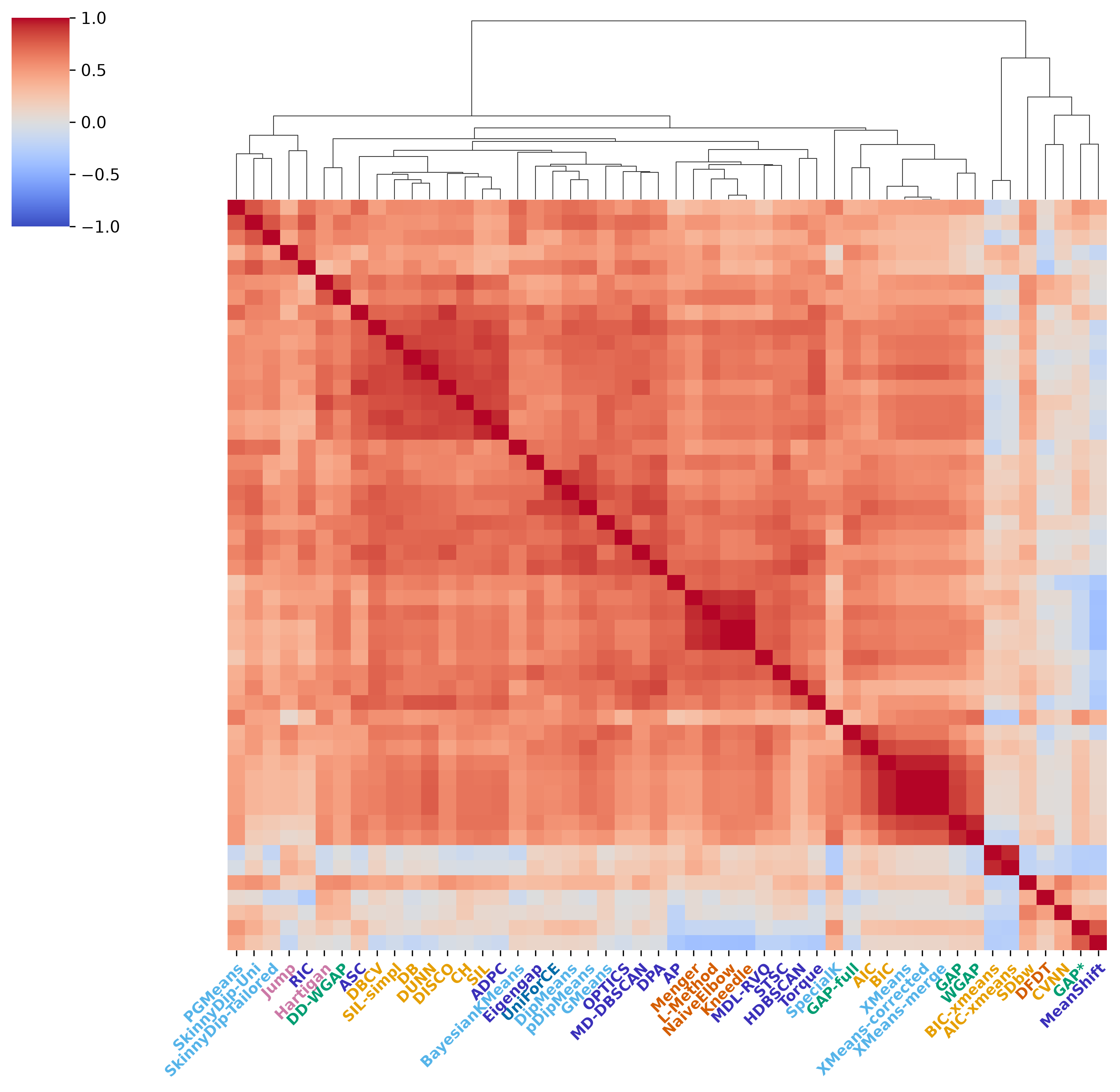}
    \caption{Correlation between the average performances of methods. The correlation matrix is ordered by hierarchical clustering using average linkage (see the dendrogram on the top).
    }
    \label{fig:heatmap}
\end{figure*}

To further analyze the methods, we computed correlations between the average performances across the different factors and levels. Specifically, we formed vectors for each method, where each element is the average ARI for a specific factor and level (e.g., one entry for the number of features $d=2$ and one for $d=10$) and computed the Pearson correlations of the vectors. The correlations are presented as a heatmap in \Cref{fig:heatmap}. We can see some clear groups, e.g., the elbow methods \texttt{Menger}, \texttt{L-Method}, \texttt{NaiveElbow}, and \texttt{Kneedle}. Furthermore, \texttt{BIC} and the \texttt{XMeans} variants form a clear cluster. Surprisingly, \texttt{XMeans} is closer to \texttt{BIC} even though it internally uses \texttt{BIC-xmeans}. Another observation is that many CVIs such as \texttt{DB}, \texttt{DUNN}, \texttt{DISCO}, and \texttt{SIL} form a cluster with \texttt{ADPC}.

\section{Complexities and Runtime}
\label{app:complexitiesAndRuntime}

The algorithm used in our benchmark show different levels of computational complexities. An overview is provided in Table~\ref{tab:complexities}. Consider that the complexities for post-hoc methods only cover the evaluation of the candidate partitions and do not include receiving the candidate partitions themselves. Since Post-hoc methods evaluate all candidate clustering results, this adds a factor of $k_\text{max}$ in most cases. Important baseline complexities are $O(n \,d \,k\,I_\text{km})$ for running $k$-means, $O(n^2\,d)$ for computing pair-wise distances, $O(n \, \log(n))$ for the Dip-test, Anderson-darling-test, and Kolmogorov-Smirnov-test, $O(n \, d^2+d^3)$ for performing PCA, and $O(n^2 \, (n + d))$ to get the spectral embedding for spectral clustering.

\begin{table*}
\tiny
    \centering
    \caption{List of computational complexities. Post-hoc complexities only cover the evaluation of the candidate partitions and the cost for generating those is given in the first row. Parameters correspond to: the number of samples $n$, features $d$, maximum clusters $k_\text{max}$, estimated clusters $k_\text{final} $ (with $k_\text{final} \le k_\text{max}$), bootstraps $B$, projection axes $\rho$, features in the spectral embedding $d_\text{embed}$ and iterations for $k$-means $I_\text{km}$, \texttt{BayesianKMeans} $I_\text{bkm}$, the EM algorithm $I_\text{em}$, \texttt{MeanShift} $I_\text{ms}$, \texttt{AP} $I_\text{ap}$, \texttt{Torque} $I_\text{torque}$, assignment loops for \texttt{ASC} $I_\text{assign}$, and rotation updates for \texttt{STSC} $I_\text{rotate}$. For more information on $k_\text{max}, B, \rho$ and $d_\text{dim}$, see \Cref{tab:hyperparameters}.}
    \begin{tabular}{l l | l l} 
    \toprule
        Method & Complexity & Method & Complexity \\
        \midrule
        Candidate generation & $O(k_\text{max}(n \,d \,k_\text{max} \, I_\text{km}+ n^2 \, d + n^2  \, \log(n)))$ & - & -\\
        \cellcolor{elbow!15} NaiveElbow & $O(n \,d \,k_\text{max})$ & \cellcolor{topdown!15} XMeans & $O(n \, d \, k_\text{final} \, I_\text{km})$ \\
        \cellcolor{elbow!15} Kneedle & $O(n \,d \,k_\text{max})$ & \cellcolor{topdown!15} XMeans-corrected & $O(n \, d \, k_\text{final} \, I_\text{km})$ \\
        \cellcolor{elbow!15} Menger & $O(n \,d \,k_\text{max})$ & \cellcolor{topdown!15} XMeans-merge & $O(n \, d \, k_\text{final} \, I_\text{km})$ \\ 
        \cellcolor{elbow!15} DFDT & $O(n \,d \,k_\text{max})$ & \cellcolor{topdown!15} GMeans & 
        $O(n \, d \, k_\text{final} \, I_\text{km} + n  \, \log(n)  \, k_\text{final})$ \\
        \cellcolor{elbow!15} L-Method & $O(n \,d \,k_\text{max})$ & \cellcolor{topdown!15} DipMeans & $O(n\,d\,k_\text{final} \, I_\text{km} + n^2 \, d + n^2 \, \log(n) \, k_\text{final})$ \\
        \cellcolor{var!15} Hartigan & $O(n \,d \,k_\text{max})$ & \cellcolor{topdown!15} pDipMeans & $O(n\,d\,k_\text{final} \, I_\text{km} + k_\text{final}^2 (n \, d^2+d^3) + k_\text{final} \, n \, \log(n) \, d)$ \\
        \cellcolor{var!15} Jump & $O(n \,d \, k_\text{max})$ & \cellcolor{topdown!15} PGMeans & $O(n \, d^3 \, k_\text{final} \, I_\text{em} + n \, \log(n) \, k_\text{final} \, \rho)$ \\
        \cellcolor{simul!15} GAP & $O(B \, n \, d \, k_\text{final}^2 \, I_\text{km}) $ & \cellcolor{topdown!15} BayesianKMeans & $O(I_\text{bkm}(n \, d^2 \, k_\text{final} + d^3 \, k_\text{final}))$\\
        \cellcolor{simul!15} GAP-full & $O(B \, n \, d \, k_\text{max}^2 \, I_\text{km})$ & \cellcolor{topdown!15} SkinnyDip-Uni & $O(n \, \log (n) \, d + n \, d \, k_\text{final})$ \\
        \cellcolor{simul!15} GAP* & $O(B \, n \, d \, k_\text{final}^2 \, I_\text{km})$ & \cellcolor{topdown!15} SkinnyDip-Tailored & $O(n \, \log (n) \, d + n \, d \, k_\text{final})$ \\
        \cellcolor{simul!15} WGAP & $O(B \, n \, d \, k_\text{final}^2 \, I_\text{km})$ & \cellcolor{topdown!15} SpecialK & $O(n^2(n+d)+n \,d_\text{embed} \,k_\text{final} \,I_\text{km} + n \, d_\text{embed} \, k_\text{final}^2)$ \\
        \cellcolor{simul!15} DD-WGAP & $O(B \, n \, d \, k_\text{max}^2 \, I_\text{km})$ & \cellcolor{bottomup!15} UniForCE & $O(n d k_\text{max} + n\log (n) + k_{max}^2 \log (k_\text{max}))$ \\
        \cellcolor{cvi!15} BIC & $O(n \,d \,k_\text{max})$ & \cellcolor{bottomup!15} RIC & $O(n \,d \,k_\text{max} \,I_\text{km} + k_\text{max}^2 (n \, d^2 + d^3) + n^2 \, d)$ \\
        \cellcolor{cvi!15} BIC-xmeans & $O(n \,d \,k_\text{max})$ & \cellcolor{bottomup!15} MDL-RVQ & $O(n \,d \,k_\text{max} \,I_\text{km})$ \\
        \cellcolor{cvi!15} AIC & $O(n \,d \,k_\text{max})$ & \cellcolor{intrinsic!15} OPTICS ($\xi$-method) & $O(n^2d)$ \\
        \cellcolor{cvi!15} AIC-xmeans & $O(n \,d \,k_\text{max})$ & \cellcolor{intrinsic!15} HDBSCAN & $O(n^2 \, d)$ \\        
        \cellcolor{cvi!15} SIL & $O(n^2 \,d \, k_\text{max})$ & \cellcolor{intrinsic!15} MD-DBSCAN & $O(n^2 \, d)$ \\
        \cellcolor{cvi!15} SIL-simpl & $O(n \, d \, k_\text{max}^2)$ & \cellcolor{intrinsic!15} MeanShift & $O(n^2 \, d \, I_\text{ms})$ \\
        \cellcolor{cvi!15} DB & $O((n \, d + k_\text{max}^2) \, k_\text{max})$ & \cellcolor{intrinsic!15} ADPC & $O(n^2 \, d + n^2 \, k_\text{max})$ \\
        \cellcolor{cvi!15} CH & $O(n d k_\text{max})$ & \cellcolor{intrinsic!15} DPA & $O(n^2 \, d)$ \\
        \cellcolor{cvi!15} Dunn & $O(n^2 d k_\text{max})$ & \cellcolor{intrinsic!15} Eigengap & $O(n^2 \, (n + d) + n \, k_\text{final}^2 I_\text{km})$ \\
        \cellcolor{cvi!15} S\_Dbw & $O(n \, d \, k_\text{max}^3)$ & \cellcolor{intrinsic!15} ASC & $O(n^2 \, (n + d + k_\text{final} + I_\text{assign}))$ \\
        \cellcolor{cvi!15} CVNN & $O(n^2 \,d \, k_\text{max})$ & \cellcolor{intrinsic!15} STSC & $O(n^2 \, (n + d) + I_\text{rotate} (k_\text{max}^3 + n \, k_\text{max}^2))$ \\
        \cellcolor{cvi!15} DBCV & $O(n^2 \,d \, k_\text{max})$ & \cellcolor{intrinsic!15} AP & $O(n^2 \, (d + I_\text{ap}))$ \\
        \cellcolor{cvi!15} DISCO & $O(n^2 \,d \, k_\text{max})$ & \cellcolor{intrinsic!15} Torque & $O(n^2 \, (d + I_\text{torque}))$ \\
    \bottomrule
    \end{tabular}
    \label{tab:complexities}
\end{table*}

Additionally, we conducted a runtime comparison by increasing the number of samples per cluster, the number of clusters and the dimensionality. The comparison results are presented in \Cref{tab:runtime}. All runtime experiments were run on an Intel Xeon Processor E7-8870 v3 using four cores and 4GB of RAM. We can see that \texttt{SIL}, \texttt{DBCV}, \texttt{DISCO}, \texttt{UniForCE}, \texttt{Eigengap}, \texttt{ASC}, \texttt{AP}, and \texttt{Torque} do not scale well with an increasing amount of samples as the runtime increase by a factor of $\ge 15$ while the number of samples only increases by a factor of $5$. \texttt{GAP}, and \texttt{BayesianKMeans} do not scale well with the number of clusters since the runtime increase is much larger than one would expect considering the additional number of samples. No method exhibits surprisingly poor performance when the number of features is increased. \texttt{UniForCE} performs the worst, but the increase is still sublinear.

\begin{table*}[t]
\caption{Runtime comparison. The column with a dark background denotes the base runtime in seconds, the columns with a white background denote the increase in runtime in reference to the base runtime (e.g., if the runtime was 10 on the base level and 15 on the second level we denote the increase with $\times 1.5$). Note that increasing clusters also increases samples (each cluster has 100 samples). For the post-hoc methods the runtime includes only the method itself. The runtime for generating the candidate partitions using $k$-means and agglomerative methods ($k \in \{1, \dots, 150\}$) is shown on the first row.}
\label{tab:runtime}
\resizebox{\textwidth}{!}{
\begin{tabular}{l | Acccc | Acccc | Accccc}
\toprule
 & \multicolumn{5}{c}{Samples per cluster} & \multicolumn{5}{c}{Clusters} & \multicolumn{6}{c}{Features} \\
& \cellcolor{white} 50 ($\times 1$) & 100 ($\times 2$) & 150 ($\times 3$) & 200 ($\times 4$) & 250 ($\times 5$)
& \cellcolor{white} 5 ($\times 1$) & 10 ($\times 2$) & 15($\times 3$) & 20 ($\times 4$) & 25 ($\times 5$)
& \cellcolor{white} 5 ($\times 1$) & 10 ($\times 2$) & 15 ($\times 3$) & 20 ($\times 4$) & 25 ($\times 5$) & 30 ($\times 6$) \\
\midrule
\cellcolor{gray!15} ClusteringBaseline & $29.07$ & $\times 1.48$ & $\times 2.22$ & $\times 3.27$ & $\times 4.40$ & $49.84$ & $\times 0.87$ & $\times 0.84$ & $\times 0.91$ & $\times 0.81$ & $43.66$ & $\times 0.98$ & $\times 1.01$ & $\times 1.18$ & $\times 1.09$ & $\times 1.08$ \\
\cellcolor{elbow!15} NaiveElbow & $0.00$ & $\times 0.92$ & $\times 0.75$ & $\times 0.70$ & $\times 0.77$ & $0.00$ & $\times 1.82$ & $\times 1.44$ & $\times 1.18$ & $\times 1.57$ & $0.00$ & $\times 1.27$ & $\times 1.18$ & $\times 0.86$ & $\times 1.58$ & $\times 1.39$ \\
\cellcolor{elbow!15} Kneedle & $0.00$ & $\times 0.36$ & $\times 0.56$ & $\times 0.87$ & $\times 0.57$ & $0.00$ & $\times 1.08$ & $\times 1.20$ & $\times 1.79$ & $\times 1.38$ & $0.00$ & $\times 1.52$ & $\times 1.56$ & $\times 1.09$ & $\times 1.54$ & $\times 1.04$ \\
\cellcolor{elbow!15} Menger & $0.00$ & $\times 0.92$ & $\times 0.76$ & $\times 0.88$ & $\times 0.65$ & $0.00$ & $\times 1.11$ & $\times 0.96$ & $\times 0.77$ & $\times 1.04$ & $0.00$ & $\times 1.22$ & $\times 1.22$ & $\times 1.27$ & $\times 1.27$ & $\times 1.31$ \\
\cellcolor{elbow!15} DFDT & $0.00$ & $\times 0.96$ & $\times 0.67$ & $\times 0.68$ & $\times 0.84$ & $0.00$ & $\times 1.23$ & $\times 1.18$ & $\times 0.87$ & $\times 0.82$ & $0.00$ & $\times 1.10$ & $\times 1.00$ & $\times 0.82$ & $\times 0.86$ & $\times 1.03$ \\
\cellcolor{elbow!15} L-Method & $0.00$ & $\times 0.95$ & $\times 0.63$ & $\times 0.64$ & $\times 0.81$ & $0.00$ & $\times 1.54$ & $\times 1.47$ & $\times 1.04$ & $\times 0.99$ & $0.00$ & $\times 1.11$ & $\times 0.99$ & $\times 0.81$ & $\times 0.81$ & $\times 1.03$ \\
\cellcolor{var!15} Hartigan & $0.28$ & $\times 1.07$ & $\times 1.19$ & $\times 1.35$ & $\times 1.53$ & $0.30$ & $\times 1.01$ & $\times 1.01$ & $\times 1.06$ & $\times 1.04$ & $0.29$ & $\times 1.03$ & $\times 1.03$ & $\times 1.10$ & $\times 1.11$ & $\times 1.09$ \\
\cellcolor{var!15} Jump & $0.28$ & $\times 1.07$ & $\times 1.21$ & $\times 1.35$ & $\times 1.48$ & $0.30$ & $\times 1.00$ & $\times 1.01$ & $\times 1.06$ & $\times 1.03$ & $0.29$ & $\times 1.03$ & $\times 1.03$ & $\times 1.10$ & $\times 1.11$ & $\times 1.09$ \\
\cellcolor{simul!15} GAP & $1.58$ & $\times 1.11$ & $\times 1.49$ & $\times 1.90$ & $\times 2.03$ & $0.80$ & $\times 2.25$ & $\times 3.61$ & $\times 6.37$ & $\times 7.61$ & $1.88$ & $\times 0.96$ & $\times 0.97$ & $\times 1.24$ & $\times 1.23$ & $\times 1.15$ \\
\cellcolor{simul!15} GAP-full & $87.11$ & $\times 1.01$ & $\times 1.21$ & $\times 1.51$ & $\times 1.73$ & $97.53$ & $\times 0.90$ & $\times 0.90$ & $\times 1.15$ & $\times 1.00$ & $93.56$ & $\times 0.94$ & $\times 0.97$ & $\times 1.22$ & $\times 1.21$ & $\times 1.08$ \\
\cellcolor{simul!15} GAP* & $0.16$ & $\times 0.99$ & $\times 1.04$ & $\times 1.28$ & $\times 1.57$ & $0.17$ & $\times 0.88$ & $\times 0.89$ & $\times 1.02$ & $\times 0.84$ & $0.13$ & $\times 1.16$ & $\times 1.33$ & $\times 1.40$ & $\times 3.90$ & $\times 6.47$ \\
\cellcolor{simul!15} WGAP & $1.65$ & $\times 1.14$ & $\times 1.49$ & $\times 1.93$ & $\times 2.03$ & $0.89$ & $\times 2.11$ & $\times 3.41$ & $\times 6.18$ & $\times 5.97$ & $1.98$ & $\times 0.96$ & $\times 0.97$ & $\times 1.32$ & $\times 1.28$ & $\times 1.16$ \\
\cellcolor{simul!15} DD-WGAP & $97.27$ & $\times 1.03$ & $\times 1.24$ & $\times 1.51$ & $\times 1.71$ & $108.51$ & $\times 0.93$ & $\times 0.92$ & $\times 1.11$ & $\times 1.03$ & $104.85$ & $\times 0.95$ & $\times 0.99$ & $\times 1.25$ & $\times 1.22$ & $\times 1.09$ \\
\cellcolor{cvi!15} BIC & $0.04$ & $\times 0.98$ & $\times 1.23$ & $\times 1.65$ & $\times 2.07$ & $0.04$ & $\times 1.02$ & $\times 0.98$ & $\times 1.15$ & $\times 1.08$ & $0.05$ & $\times 0.98$ & $\times 0.98$ & $\times 1.22$ & $\times 1.10$ & $\times 0.94$ \\
\cellcolor{cvi!15} BIC-xmeans & $0.05$ & $\times 0.94$ & $\times 1.42$ & $\times 1.64$ & $\times 1.69$ & $0.04$ & $\times 1.02$ & $\times 1.01$ & $\times 1.16$ & $\times 1.30$ & $0.05$ & $\times 0.96$ & $\times 0.98$ & $\times 1.10$ & $\times 1.38$ & $\times 1.15$ \\
\cellcolor{cvi!15} AIC & $0.04$ & $\times 1.04$ & $\times 1.31$ & $\times 1.65$ & $\times 2.20$ & $0.04$ & $\times 1.00$ & $\times 0.97$ & $\times 1.17$ & $\times 1.04$ & $0.04$ & $\times 0.98$ & $\times 0.99$ & $\times 1.25$ & $\times 1.08$ & $\times 0.91$ \\
\cellcolor{cvi!15} AIC-xmeans & $0.04$ & $\times 0.97$ & $\times 1.17$ & $\times 1.50$ & $\times 1.94$ & $0.04$ & $\times 1.04$ & $\times 1.00$ & $\times 1.13$ & $\times 1.04$ & $0.05$ & $\times 1.00$ & $\times 0.98$ & $\times 1.09$ & $\times 1.07$ & $\times 0.93$ \\
\cellcolor{cvi!15} SIL & $3.33$ & $\times 2.29$ & $\times 4.72$ & $\times 9.38$ & $\times 15.65$ & $7.77$ & $\times 1.02$ & $\times 1.03$ & $\times 1.11$ & $\times 1.02$ & $8.19$ & $\times 0.98$ & $\times 0.94$ & $\times 1.03$ & $\times 1.05$ & $\times 1.00$ \\
\cellcolor{cvi!15} SIL-simpl & $0.88$ & $\times 1.24$ & $\times 1.51$ & $\times 1.84$ & $\times 2.15$ & $1.08$ & $\times 1.03$ & $\times 1.02$ & $\times 1.06$ & $\times 1.01$ & $0.98$ & $\times 1.14$ & $\times 1.26$ & $\times 1.44$ & $\times 1.56$ & $\times 1.57$ \\
\cellcolor{cvi!15} DB & $17.44$ & $\times 0.94$ & $\times 0.93$ & $\times 0.94$ & $\times 0.93$ & $16.41$ & $\times 1.01$ & $\times 1.01$ & $\times 1.05$ & $\times 1.00$ & $16.42$ & $\times 1.01$ & $\times 1.01$ & $\times 1.08$ & $\times 1.07$ & $\times 1.00$ \\
\cellcolor{cvi!15} CH & $1.45$ & $\times 1.02$ & $\times 1.09$ & $\times 1.16$ & $\times 1.25$ & $1.49$ & $\times 1.03$ & $\times 1.02$ & $\times 1.07$ & $\times 1.02$ & $1.44$ & $\times 1.07$ & $\times 1.07$ & $\times 1.14$ & $\times 1.13$ & $\times 1.07$ \\
\cellcolor{cvi!15} DUNN & $2.78$ & $\times 1.72$ & $\times 2.88$ & $\times 4.55$ & $\times 6.49$ & $4.78$ & $\times 1.03$ & $\times 1.05$ & $\times 1.11$ & $\times 1.03$ & $3.81$ & $\times 1.30$ & $\times 1.52$ & $\times 1.77$ & $\times 1.99$ & $\times 1.98$ \\
\cellcolor{cvi!15} S\_Dbw & $2.06$ & $\times 1.14$ & $\times 1.07$ & $\times 1.15$ & $\times 1.21$ & $2.10$ & $\times 1.15$ & $\times 1.02$ & $\times 1.07$ & $\times 1.03$ & $2.06$ & $\times 1.19$ & $\times 1.08$ & $\times 1.15$ & $\times 1.15$ & $\times 1.08$ \\
\cellcolor{cvi!15} CVNN & $1.85$ & $\times 1.10$ & $\times 1.29$ & $\times 1.54$ & $\times 1.76$ & $2.17$ & $\times 0.96$ & $\times 0.95$ & $\times 1.02$ & $\times 0.97$ & $2.04$ & $\times 1.02$ & $\times 1.06$ & $\times 1.13$ & $\times 1.16$ & $\times 1.08$ \\
\cellcolor{cvi!15} DBCV & $10.31$ & $\times 5.06$ & $\times 7.85$ & $\times 9.68$ & $\times 11.77$ & $37.21$ & $\times 1.43$ & $\times 1.35$ & $\times 1.22$ & $\times 0.76$ & $46.17$ & $\times 1.15$ & $\times 1.07$ & $\times 1.05$ & $\times 0.79$ & $\times 0.96$ \\
\cellcolor{cvi!15} DISCO & $14.84$ & $\times 2.71$ & $\times 5.89$ & $\times 10.91$ & $\times 15.57$ & $44.11$ & $\times 0.92$ & $\times 0.90$ & $\times 0.95$ & $\times 0.90$ & $42.31$ & $\times 0.96$ & $\times 0.98$ & $\times 1.05$ & $\times 1.05$ & $\times 0.99$ \\
\cellcolor{topdown!15} XMeans & $0.35$ & $\times 0.71$ & $\times 1.18$ & $\times 1.27$ & $\times 1.46$ & $0.15$ & $\times 1.65$ & $\times 2.89$ & $\times 3.85$ & $\times 4.81$ & $0.25$ & $\times 1.00$ & $\times 1.31$ & $\times 1.49$ & $\times 1.28$ & $\times 1.04$ \\
\cellcolor{topdown!15} XMeans-corrected & $0.35$ & $\times 0.71$ & $\times 1.12$ & $\times 1.21$ & $\times 1.46$ & $0.17$ & $\times 1.59$ & $\times 2.68$ & $\times 3.50$ & $\times 4.34$ & $0.25$ & $\times 1.03$ & $\times 1.26$ & $\times 1.52$ & $\times 1.30$ & $\times 1.06$ \\
\cellcolor{topdown!15} XMeans-merge & $0.36$ & $\times 0.70$ & $\times 1.12$ & $\times 1.23$ & $\times 1.46$ & $0.15$ & $\times 1.66$ & $\times 2.87$ & $\times 3.85$ & $\times 4.73$ & $0.26$ & $\times 0.98$ & $\times 1.23$ & $\times 1.42$ & $\times 1.20$ & $\times 1.02$ \\
\cellcolor{topdown!15} GMeans & $0.37$ & $\times 0.71$ & $\times 1.25$ & $\times 1.23$ & $\times 1.49$ & $0.19$ & $\times 1.41$ & $\times 2.48$ & $\times 3.35$ & $\times 4.63$ & $0.27$ & $\times 1.01$ & $\times 1.25$ & $\times 1.78$ & $\times 2.51$ & $\times 2.26$ \\
\cellcolor{topdown!15} DipMeans & $0.50$ & $\times 1.72$ & $\times 2.87$ & $\times 3.94$ & $\times 4.63$ & $0.46$ & $\times 1.94$ & $\times 3.14$ & $\times 3.78$ & $\times 5.25$ & $0.85$ & $\times 1.06$ & $\times 1.18$ & $\times 1.04$ & $\times 1.14$ & $\times 0.99$ \\
\cellcolor{topdown!15} pDipMeans & $0.25$ & $\times 0.83$ & $\times 0.96$ & $\times 1.04$ & $\times 1.24$ & $0.08$ & $\times 2.93$ & $\times 5.57$ & $\times 6.84$ & $\times 11.70$ & $0.19$ & $\times 1.06$ & $\times 1.66$ & $\times 1.29$ & $\times 1.74$ & $\times 6.14$ \\
\cellcolor{topdown!15} PGMeans & $3.13$ & $\times 1.76$ & $\times 2.66$ & $\times 3.00$ & $\times 3.26$ & $4.15$ & $\times 1.36$ & $\times 1.20$ & $\times 1.62$ & $\times 1.68$ & $3.43$ & $\times 1.64$ & $\times 1.51$ & $\times 1.10$ & $\times 1.04$ & $\times 0.79$ \\
\cellcolor{topdown!15} BayesianKMeans & $1.44$ & $\times 2.35$ & $\times 3.80$ & $\times 6.21$ & $\times 6.80$ & $2.29$ & $\times 1.45$ & $\times 3.87$ & $\times 6.09$ & $\times 8.58$ & $4.15$ & $\times 0.90$ & $\times 1.37$ & $\times 0.89$ & $\times 0.40$ & $\times 0.81$ \\
\cellcolor{topdown!15} SkinnyDip-Uni & $0.02$ & $\times 1.23$ & $\times 1.16$ & $\times 1.36$ & $\times 2.33$ & $0.02$ & $\times 1.51$ & $\times 2.08$ & $\times 1.68$ & $\times 1.20$ & $0.02$ & $\times 1.17$ & $\times 1.31$ & $\times 0.93$ & $\times 1.29$ & $\times 1.00$ \\
\cellcolor{topdown!15} SkinnyDip-Tailored & $0.05$ & $\times 1.39$ & $\times 1.58$ & $\times 1.75$ & $\times 2.02$ & $0.07$ & $\times 1.18$ & $\times 1.18$ & $\times 1.03$ & $\times 1.12$ & $0.04$ & $\times 2.14$ & $\times 3.19$ & $\times 2.78$ & $\times 5.41$ & $\times 4.43$ \\
\cellcolor{topdown!15} SpecialK & $0.38$ & $\times 2.37$ & $\times 2.91$ & $\times 4.41$ & $\times 5.20$ & $0.75$ & $\times 1.11$ & $\times 0.69$ & $\times 0.71$ & $\times 0.88$ & $0.98$ & $\times 0.91$ & $\times 1.11$ & $\times 1.01$ & $\times 1.08$ & $\times 1.06$ \\
\cellcolor{bottomup!15} UniForCE & $0.41$ & $\times 2.42$ & $\times 22.64$ & $\times 56.61$ & $\times 82.13$ & $1.12$ & $\times 0.88$ & $\times 1.04$ & $\times 0.78$ & $\times 1.11$ & $0.97$ & $\times 1.04$ & $\times 3.09$ & $\times 5.20$ & $\times 6.72$ & $\times 7.37$ \\
\cellcolor{bottomup!15} RIC & $35.98$ & $\times 0.83$ & $\times 0.96$ & $\times 1.01$ & $\times 0.94$ & $35.74$ & $\times 0.88$ & $\times 0.98$ & $\times 0.82$ & $\times 0.99$ & $22.21$ & $\times 1.33$ & $\times 2.83$ & $\times 3.23$ & $\times 4.17$ & $\times 4.83$ \\
\cellcolor{bottomup!15} MDL-RVQ & $0.87$ & $\times 1.64$ & $\times 2.32$ & $\times 2.78$ & $\times 3.19$ & $1.51$ & $\times 0.97$ & $\times 1.05$ & $\times 0.91$ & $\times 1.00$ & $1.49$ & $\times 0.97$ & $\times 1.08$ & $\times 0.97$ & $\times 1.03$ & $\times 0.94$ \\
\cellcolor{intrinsic!15} OPTICS & $0.37$ & $\times 1.95$ & $\times 3.08$ & $\times 4.19$ & $\times 5.06$ & $0.73$ & $\times 0.96$ & $\times 1.03$ & $\times 0.98$ & $\times 1.04$ & $0.72$ & $\times 1.03$ & $\times 1.08$ & $\times 1.22$ & $\times 1.37$ & $\times 1.17$ \\
\cellcolor{intrinsic!15} HDBSCAN & $0.01$ & $\times 1.72$ & $\times 2.70$ & $\times 4.39$ & $\times 7.40$ & $0.02$ & $\times 1.10$ & $\times 0.97$ & $\times 1.12$ & $\times 1.14$ & $0.02$ & $\times 1.16$ & $\times 2.01$ & $\times 1.98$ & $\times 2.68$ & $\times 4.06$ \\
\cellcolor{intrinsic!15} MD-DBSCAN & $0.01$ & $\times 1.54$ & $\times 2.18$ & $\times 3.42$ & $\times 5.32$ & $0.02$ & $\times 1.02$ & $\times 0.88$ & $\times 0.84$ & $\times 0.92$ & $0.02$ & $\times 1.15$ & $\times 1.58$ & $\times 2.16$ & $\times 1.43$ & $\times 1.90$ \\
\cellcolor{intrinsic!15} MeanShift & $2.20$ & $\times 2.41$ & $\times 3.45$ & $\times 5.45$ & $\times 6.31$ & $4.24$ & $\times 1.22$ & $\times 0.94$ & $\times 1.26$ & $\times 1.16$ & $2.16$ & $\times 2.51$ & $\times 1.78$ & $\times 2.42$ & $\times 3.48$ & $\times 3.01$ \\
\cellcolor{intrinsic!15} ADPC & $6.73$ & $\times 2.18$ & $\times 4.31$ & $\times 8.28$ & $\times 12.60$ & $15.18$ & $\times 0.97$ & $\times 1.03$ & $\times 0.99$ & $\times 1.04$ & $15.27$ & $\times 1.02$ & $\times 1.04$ & $\times 0.99$ & $\times 1.04$ & $\times 0.96$ \\
\cellcolor{intrinsic!15} DPA & $0.17$ & $\times 1.47$ & $\times 2.22$ & $\times 3.02$ & $\times 3.51$ & $0.23$ & $\times 1.01$ & $\times 1.09$ & $\times 1.12$ & $\times 1.18$ & $0.25$ & $\times 0.96$ & $\times 1.05$ & $\times 0.91$ & $\times 0.93$ & $\times 0.85$ \\
\cellcolor{intrinsic!15} Eigengap & $0.29$ & $\times 1.59$ & $\times 2.91$ & $\times 5.07$ & $\times 7.35$ & $0.61$ & $\times 0.77$ & $\times 0.86$ & $\times 0.89$ & $\times 0.78$ & $0.42$ & $\times 1.09$ & $\times 1.13$ & $\times 1.27$ & $\times 1.30$ & $\times 1.13$ \\
\cellcolor{intrinsic!15} ASC & $0.26$ & $\times 1.58$ & $\times 3.20$ & $\times 5.74$ & $\times 8.50$ & $0.47$ & $\times 0.87$ & $\times 1.01$ & $\times 0.91$ & $\times 1.16$ & $0.43$ & $\times 1.05$ & $\times 1.26$ & $\times 1.05$ & $\times 1.07$ & $\times 1.04$ \\
\cellcolor{intrinsic!15} STSC & $34.64$ & $\times 1.03$ & $\times 1.28$ & $\times 1.36$ & $\times 1.29$ & $41.50$ & $\times 0.86$ & $\times 1.01$ & $\times 0.85$ & $\times 1.06$ & $37.14$ & $\times 0.97$ & $\times 1.18$ & $\times 1.10$ & $\times 1.38$ & $\times 1.23$ \\
\cellcolor{intrinsic!15} AP & $0.12$ & $\times 4.46$ & $\times 10.53$ & $\times 20.74$ & $\times 42.66$ & $0.42$ & $\times 1.19$ & $\times 1.09$ & $\times 1.32$ & $\times 1.52$ & $0.90$ & $\times 0.60$ & $\times 0.41$ & $\times 0.41$ & $\times 0.54$ & $\times 0.38$ \\
\cellcolor{intrinsic!15} Torque & $1.24$ & $\times 3.80$ & $\times 8.79$ & $\times 15.47$ & $\times 22.54$ & $4.89$ & $\times 1.00$ & $\times 1.08$ & $\times 1.06$ & $\times 1.13$ & $5.07$ & $\times 1.01$ & $\times 1.02$ & $\times 0.93$ & $\times 0.99$ & $\times 0.89$ \\
\bottomrule
\end{tabular}
}
\end{table*}

\section{Extended Experimental Results}
\label{sec:app-experimentalResults}

In this section we present the full experimental results for each synthetic data setting and the real data. Additionally, we report the rankings using clustering accuracy in \Cref{tab:acc_rank} and normalized mutual information in \Cref{tab:nmi_rank}.

For each setting, we computed the mean cluster count $k$ and ARI with standard deviation (in parenthesis) over all datasets and repetitions. We include these results for changing the number of points per cluster in \Cref{tab:samples}, cluster count in \Cref{tab:clusters}, number of features in \Cref{tab:features}, spread in \Cref{tab:variance}, cluster placement irregularity in \Cref{tab:irregularity}, cluster density variation in \Cref{tab:density}, cluster size variation in \Cref{tab:unbalance}, elongation ratio in \Cref{tab:elongation}, noise features in \Cref{tab:noise_dim}, and outliers in \Cref{tab:outliers}. Furthermore, we report the results using non-Gaussian clusters in \Cref{tab:nongaussian}, noise data without structure in \Cref{tab:one_cluster}, the interaction between multiple data factors in \Cref{tab:hardness}, and real data in \Cref{tab:real_data1} and \Cref{tab:real_data2}.

\begin{table*}
\caption{Ranking based on the unsupervised clustering accuracy. Layout corresponds to \Cref{tab:ranking}.}
\label{tab:acc_rank}
\resizebox{\textwidth}{!}{
\begin{tabular}{l|lllllllllllll|l}
\toprule
 & Samples & Clusters & Features & Spread/Overlap & Irregularity & Density var. & Imbalance & Outliers & Elongation & Noise feat. & Non-Gauss. & No S. & Real data & Combined \\
\midrule
\cellcolor{intrinsic!15} Eigengap & 1.0 (0.0) & 1.1 (0.8) & 1.2 (1.3) & 16.3 (16.9) & 1.0 (0.0) & 2.0 (3.5) & 1.0 (0.0) & 7.3 (8.6) & 1.2 (0.9) & 20.0 (14.8) & 7.4 (7.2) & 1.0 (0.0) & 19.3 (16.5) & 6.1 (7.5) \\
\cellcolor{intrinsic!15} HDBSCAN & 1.0 (0.0) & 1.3 (2.5) & 9.2 (11.2) & 15.2 (11.2) & 1.0 (0.0) & 6.3 (9.1) & 1.0 (0.0) & 1.3 (1.8) & 3.4 (4.2) & 7.3 (7.1) & 11.7 (11.6) & 30.5 (3.5) & 4.7 (5.7) & 7.2 (8.4) \\
\cellcolor{topdown!15} pDipMeans & 5.7 (12.2) & 1.1 (0.8) & 5.8 (6.9) & 19.0 (18.2) & 1.0 (0.0) & 1.5 (1.8) & 8.0 (11.3) & 4.4 (6.4) & 8.1 (7.7) & 7.7 (3.9) & 12.4 (10.9) & 1.0 (0.0) & 27.9 (9.2) & 8.0 (7.9) \\
\cellcolor{topdown!15} BayesianKMeans & 9.2 (13.8) & 1.0 (0.0) & 28.0 (18.1) & 10.1 (8.0) & 1.0 (0.0) & 4.4 (8.2) & 2.7 (5.7) & 7.0 (11.3) & 1.7 (1.9) & 4.7 (4.8) & 11.8 (9.2) & 1.0 (0.0) & 32.6 (18.2) & 8.9 (10.2) \\
\cellcolor{topdown!15} DipMeans & 4.9 (12.0) & 1.1 (0.8) & 12.1 (16.6) & 20.6 (19.2) & 1.0 (0.0) & 1.5 (1.8) & 8.6 (11.7) & 1.6 (2.7) & 10.4 (11.8) & 26.8 (14.6) & 9.6 (12.5) & 1.0 (0.0) & 17.1 (15.6) & 8.9 (8.4) \\
\cellcolor{intrinsic!15} ASC & 1.0 (0.0) & 1.1 (0.8) & 8.8 (11.2) & 20.1 (14.9) & 1.0 (0.0) & 6.9 (12.6) & 1.0 (0.0) & 25.8 (11.9) & 1.1 (0.5) & 17.6 (10.7) & 13.9 (13.0) & 1.0 (0.0) & 18.2 (11.5) & 9.0 (9.0) \\
\cellcolor{cvi!15} BIC & 1.0 (0.0) & 1.1 (0.8) & 1.7 (1.6) & 1.9 (1.5) & 1.0 (0.0) & 19.3 (12.7) & 1.0 (0.0) & 12.6 (15.9) & 27.9 (12.3) & 14.2 (9.2) & 16.7 (17.8) & 1.0 (0.0) & 21.9 (13.9) & 9.3 (9.8) \\
\bottomrule
\end{tabular}
}
\end{table*}

\begin{table*}
\caption{Ranking based on the normalized mutual information. Layout corresponds to \Cref{tab:ranking}.}
\label{tab:nmi_rank}
\resizebox{\textwidth}{!}{
\begin{tabular}{l|lllllllllllll|l}
\toprule
 & Samples & Clusters & Features & Spread/Overlap & Irregularity & Density var. & Imbalance & Outliers & Elongation & Noise feat. & Non-Gauss. & No S. & Real data & Combined \\
\midrule
\cellcolor{intrinsic!15} Eigengap & 1.0 (0.0) & 1.1 (0.8) & 1.2 (1.3) & 16.8 (17.3) & 1.0 (0.0) & 2.0 (3.6) & 3.7 (6.6) & 7.2 (8.5) & 1.2 (0.7) & 24.8 (16.9) & 5.8 (6.2) & 1.0 (0.0) & 20.4 (18.6) & 6.7 (8.4) \\
\cellcolor{intrinsic!15} HDBSCAN & 1.0 (0.0) & 1.3 (2.6) & 10.3 (13.0) & 18.0 (13.4) & 1.0 (0.0) & 6.5 (9.1) & 2.6 (4.5) & 1.3 (1.8) & 2.9 (3.4) & 12.5 (11.2) & 10.4 (12.9) & 22.9 (1.5) & 5.9 (5.3) & 7.4 (7.1) \\
\cellcolor{cvi!15} BIC & 1.0 (0.0) & 1.1 (0.8) & 1.7 (1.7) & 2.0 (1.6) & 1.0 (0.0) & 18.8 (12.3) & 1.9 (2.5) & 12.7 (16.0) & 25.2 (11.2) & 16.9 (10.1) & 12.7 (15.5) & 1.0 (0.0) & 15.6 (9.8) & 8.6 (8.6) \\
\cellcolor{topdown!15} pDipMeans & 5.9 (12.9) & 1.1 (0.8) & 6.0 (7.3) & 19.9 (18.8) & 1.0 (0.0) & 1.6 (1.9) & 9.7 (12.1) & 4.4 (6.6) & 10.3 (9.5) & 15.9 (7.9) & 14.0 (13.5) & 1.0 (0.0) & 24.5 (10.7) & 8.9 (7.7) \\
\cellcolor{topdown!15} XMeans-merge & 1.0 (0.0) & 1.1 (0.8) & 3.1 (9.1) & 6.6 (6.5) & 1.0 (0.0) & 1.5 (1.7) & 2.6 (4.6) & 20.1 (17.0) & 26.5 (11.8) & 20.8 (11.3) & 14.1 (15.5) & 1.0 (0.0) & 17.7 (9.6) & 9.0 (9.4) \\
\cellcolor{topdown!15} BayesianKMeans & 9.1 (13.6) & 1.0 (0.0) & 28.1 (18.2) & 10.7 (8.8) & 1.0 (0.0) & 4.2 (7.7) & 4.7 (7.8) & 7.2 (11.6) & 1.5 (1.5) & 4.3 (5.1) & 10.0 (8.0) & 1.0 (0.0) & 34.7 (19.2) & 9.0 (10.6) \\
\cellcolor{elbow!15} Kneedle & 1.0 (0.0) & 19.9 (19.1) & 1.7 (1.7) & 3.8 (3.7) & 11.6 (14.7) & 1.6 (1.9) & 1.7 (2.1) & 10.8 (10.3) & 11.9 (8.6) & 13.7 (7.5) & 7.0 (8.2) & 22.9 (1.5) & 16.2 (9.6) & 9.5 (7.4) \\
\bottomrule
\end{tabular}
}
\end{table*}

\begin{table*}[t]
\caption{Changing the number of samples per cluster. For each setting the mean cluster count $k$ and ARI (higher the better) are presented. Note that ARI (control) scores acts as a reference method that indicate the best possible $k$-means fit in terms of ARI.}
\label{tab:samples}
\resizebox{\textwidth}{!}{
\begin{tabular}{l| cA cA cA cA cA cA}
\toprule
Samples per cluster & \multicolumn{2}{c}{20} & \multicolumn{2}{c}{50} & \multicolumn{2}{c}{100} & \multicolumn{2}{c}{250} & \multicolumn{2}{c}{500} & \multicolumn{2}{c}{1000} \\
 & $k$ & \cellcolor{white} ARI & $k$ & \cellcolor{white} ARI & $k$ & \cellcolor{white} ARI & $k$ & \cellcolor{white} ARI & $k$ & \cellcolor{white} ARI & $k$ & \cellcolor{white} ARI \\
\midrule
\cellcolor{gray!15} ARI (reference) & 10.0 (0.0) & 1.00 (0.00) & 10.0 (0.0) & 1.00 (0.00) & 10.0 (0.0) & 1.00 (0.00) & 10.0 (0.0) & 1.00 (0.00) & 10.0 (0.0) & 1.00 (0.00) & 10.0 (0.0) & 1.00 (0.00) \\
\cellcolor{elbow!15} NaiveElbow & 10.0 (0.0) & 1.00 (0.00) & 10.0 (0.0) & 1.00 (0.00) & 10.0 (0.0) & 1.00 (0.00) & 10.0 (0.0) & 1.00 (0.00) & 10.0 (0.0) & 1.00 (0.00) & 10.0 (0.0) & 1.00 (0.00) \\
\cellcolor{elbow!15} Kneedle & 10.0 (0.0) & 1.00 (0.00) & 10.0 (0.0) & 1.00 (0.00) & 10.0 (0.0) & 1.00 (0.00) & 10.0 (0.0) & 1.00 (0.00) & 10.0 (0.0) & 1.00 (0.00) & 10.0 (0.0) & 1.00 (0.00) \\
\cellcolor{elbow!15} Menger & 11.6 (0.8) & 0.96 (0.02) & 18.5 (4.5) & 0.77 (0.12) & 20.5 (8.4) & 0.73 (0.16) & 18.3 (6.1) & 0.77 (0.13) & 18.2 (4.3) & 0.76 (0.12) & 17.9 (4.3) & 0.77 (0.11) \\
\cellcolor{elbow!15} DFDT & 2.5 (0.5) & 0.25 (0.08) & 2.6 (0.5) & 0.27 (0.08) & 2.6 (0.5) & 0.27 (0.08) & 2.5 (0.5) & 0.25 (0.08) & 2.5 (0.5) & 0.25 (0.08) & 2.5 (0.5) & 0.25 (0.08) \\
\cellcolor{elbow!15} L-Method & 13.3 (0.7) & 0.91 (0.02) & 11.2 (0.7) & 0.97 (0.02) & 10.6 (0.7) & 0.98 (0.02) & 10.2 (0.4) & 0.99 (0.01) & 10.0 (0.2) & 1.00 (0.01) & 10.0 (0.0) & 1.00 (0.00) \\
\bottomrule
\end{tabular}
}
\end{table*}

\begin{table*}[t]
\caption{Changing the number of clusters $k$.}
\label{tab:clusters}
\resizebox{\textwidth}{!}{
\begin{tabular}{l| cA cA cA cA cA cA}
\toprule
Number of clusters $k$ & \multicolumn{2}{c}{2} & \multicolumn{2}{c}{5} & \multicolumn{2}{c}{10} & \multicolumn{2}{c}{20} & \multicolumn{2}{c}{50} & \multicolumn{2}{c}{100} \\
 & $k$ & \cellcolor{white} ARI & $k$ & \cellcolor{white} ARI & $k$ & \cellcolor{white} ARI & $k$ & \cellcolor{white} ARI & $k$ & \cellcolor{white} ARI & $k$ & \cellcolor{white} ARI \\
\midrule
\cellcolor{gray!15} ARI (reference) & 2.0 (0.0) & 1.00 (0.00) & 5.0 (0.0) & 1.00 (0.00) & 10.0 (0.0) & 1.00 (0.00) & 20.0 (0.0) & 1.00 (0.00) & 50.0 (0.0) & 1.00 (0.00) & 100.0 (0.0) & 1.00 (0.00) \\
\cellcolor{elbow!15} NaiveElbow & 8.5 (1.2) & 0.25 (0.04) & 5.0 (0.0) & 1.00 (0.00) & 10.0 (0.0) & 1.00 (0.00) & 20.0 (0.0) & 1.00 (0.00) & 20.8 (2.2) & 0.53 (0.05) & 22.6 (1.7) & 0.32 (0.02) \\
\cellcolor{elbow!15} Kneedle & 10.2 (1.8) & 0.21 (0.04) & 5.0 (0.0) & 1.00 (0.00) & 10.0 (0.0) & 1.00 (0.00) & 20.0 (0.0) & 1.00 (0.00) & 22.6 (2.1) & 0.56 (0.05) & 25.4 (2.7) & 0.35 (0.03) \\
\cellcolor{elbow!15} Menger & 15.4 (3.6) & 0.15 (0.04) & 10.3 (5.0) & 0.72 (0.18) & 20.5 (8.4) & 0.73 (0.16) & 19.0 (0.0) & 0.95 (0.00) & 23.7 (3.3) & 0.57 (0.06) & 29.6 (6.1) & 0.40 (0.07) \\
\cellcolor{elbow!15} DFDT & 2.0 (0.0) & 1.00 (0.00) & 3.2 (0.6) & 0.64 (0.12) & 2.6 (0.5) & 0.27 (0.08) & 3.2 (0.6) & 0.18 (0.04) & 3.3 (0.8) & 0.08 (0.03) & 3.3 (0.8) & 0.04 (0.01) \\
\cellcolor{elbow!15} L-Method & 23.4 (1.8) & 0.09 (0.01) & 14.3 (1.3) & 0.49 (0.04) & 10.6 (0.7) & 0.98 (0.02) & 20.0 (0.0) & 1.00 (0.00) & 33.0 (1.6) & 0.73 (0.02) & 32.6 (2.0) & 0.44 (0.02) \\
\bottomrule
\end{tabular}
}
\end{table*}

\begin{table*}[t]
\caption{Changing the number of features.}
\label{tab:features}
\resizebox{\textwidth}{!}{
\begin{tabular}{l| cA cA cA cA cA cA}
\toprule
Features $d$ & \multicolumn{2}{c}{2} & \multicolumn{2}{c}{10} & \multicolumn{2}{c}{20} & \multicolumn{2}{c}{50} & \multicolumn{2}{c}{200} & \multicolumn{2}{c}{500} \\
 & $k$ & \cellcolor{white} ARI & $k$ & \cellcolor{white} ARI & $k$ & \cellcolor{white} ARI & $k$ & \cellcolor{white} ARI & $k$ & \cellcolor{white} ARI & $k$ & \cellcolor{white} ARI \\
\midrule
\cellcolor{gray!15} ARI (reference) & 10.0 (0.0) & 1.00 (0.00) & 10.0 (0.0) & 1.00 (0.00) & 10.0 (0.0) & 1.00 (0.00) & 10.0 (0.0) & 1.00 (0.00) & 10.0 (0.0) & 1.00 (0.00) & 10.0 (0.0) & 1.00 (0.00) \\
\cellcolor{elbow!15} NaiveElbow & 10.0 (0.0) & 1.00 (0.00) & 10.0 (0.0) & 1.00 (0.00) & 10.0 (0.0) & 1.00 (0.00) & 10.0 (0.0) & 1.00 (0.00) & 10.0 (0.0) & 1.00 (0.00) & 10.0 (0.0) & 1.00 (0.00) \\
\cellcolor{elbow!15} Kneedle & 10.0 (0.0) & 1.00 (0.00) & 10.0 (0.0) & 1.00 (0.00) & 10.0 (0.0) & 1.00 (0.00) & 10.0 (0.0) & 1.00 (0.00) & 10.0 (0.0) & 1.00 (0.00) & 10.0 (0.0) & 1.00 (0.00) \\
\cellcolor{elbow!15} Menger & 9.7 (2.3) & 0.89 (0.04) & 20.5 (8.4) & 0.73 (0.16) & 26.8 (9.8) & 0.62 (0.15) & 18.9 (4.0) & 0.76 (0.10) & 11.7 (1.0) & 0.95 (0.03) & 12.8 (1.0) & 0.92 (0.03) \\
\cellcolor{elbow!15} DFDT & 2.3 (0.5) & 0.23 (0.08) & 2.6 (0.5) & 0.27 (0.08) & 2.7 (0.7) & 0.29 (0.09) & 2.9 (0.5) & 0.31 (0.08) & 3.1 (0.8) & 0.34 (0.11) & 3.1 (0.3) & 0.35 (0.04) \\
\cellcolor{elbow!15} L-Method & 10.0 (0.0) & 1.00 (0.00) & 10.6 (0.7) & 0.98 (0.02) & 11.1 (1.0) & 0.97 (0.03) & 11.4 (0.7) & 0.96 (0.02) & 11.5 (1.0) & 0.96 (0.03) & 10.5 (0.7) & 0.99 (0.02) \\
\bottomrule
\end{tabular}
}
\end{table*}

\begin{table*}[t]
\caption{Changing the spread (level values are Gaussian standard deviation), see \Cref{tab:features}.}
\label{tab:variance}
\resizebox{\textwidth}{!}{
\begin{tabular}{l| cA cA cA cA cA cA}
\toprule
$\sigma^2$ & \multicolumn{2}{c}{0.05} & \multicolumn{2}{c}{0.1} & \multicolumn{2}{c}{0.15} & \multicolumn{2}{c}{0.2} & \multicolumn{2}{c}{0.3} & \multicolumn{2}{c}{0.4} \\
 & $k$ & \cellcolor{white} ARI & $k$ & \cellcolor{white} ARI & $k$ & \cellcolor{white} ARI & $k$ & \cellcolor{white} ARI & $k$ & \cellcolor{white} ARI & $k$ & \cellcolor{white} ARI \\
\midrule
\cellcolor{gray!15} ARI (reference) & 10.0 (0.0) & 1.00 (0.00) & 10.0 (0.0) & 1.00 (0.00) & 10.0 (0.0) & 1.00 (0.00) & 10.0 (0.0) & 0.97 (0.01) & 10.0 (0.0) & 0.77 (0.03) & 9.8 (0.5) & 0.55 (0.02) \\
\cellcolor{elbow!15} NaiveElbow & 10.0 (0.0) & 1.00 (0.00) & 10.0 (0.0) & 1.00 (0.00) & 10.0 (0.0) & 1.00 (0.00) & 10.0 (0.0) & 0.97 (0.01) & 10.6 (0.9) & 0.76 (0.03) & 18.5 (2.2) & 0.36 (0.03) \\
\cellcolor{elbow!15} Kneedle & 10.0 (0.0) & 1.00 (0.00) & 10.0 (0.0) & 1.00 (0.00) & 10.0 (0.0) & 1.00 (0.00) & 10.0 (0.0) & 0.97 (0.01) & 11.9 (2.3) & 0.72 (0.07) & 23.4 (3.0) & 0.30 (0.03) \\
\cellcolor{elbow!15} Menger & 19.3 (9.6) & 0.74 (0.16) & 20.5 (8.4) & 0.73 (0.16) & 23.5 (13.2) & 0.69 (0.18) & 25.7 (13.2) & 0.62 (0.18) & 45.4 (19.9) & 0.30 (0.11) & 60.5 (24.2) & 0.15 (0.06) \\
\cellcolor{elbow!15} DFDT & 2.6 (0.5) & 0.26 (0.08) & 2.6 (0.5) & 0.27 (0.08) & 2.6 (0.5) & 0.26 (0.07) & 2.6 (0.5) & 0.25 (0.07) & 2.6 (0.5) & 0.23 (0.07) & 2.6 (0.5) & 0.20 (0.06) \\
\cellcolor{elbow!15} L-Method & 10.0 (0.0) & 1.00 (0.00) & 10.6 (0.7) & 0.98 (0.02) & 15.2 (1.1) & 0.84 (0.04) & 19.2 (1.3) & 0.68 (0.04) & 26.4 (1.8) & 0.40 (0.03) & 31.3 (2.2) & 0.23 (0.02) \\
\bottomrule
\end{tabular}
}
\end{table*}

\begin{table*}
\caption{Changing the cluster center spacing irregularity (maximum distance between the proposed and reference cluster centers $\tau$).}
\label{tab:irregularity}
\resizebox{\textwidth}{!}{
\begin{tabular}{l| cA cA cA cA cA cA}
\toprule
$\tau$ & \multicolumn{2}{c}{1} & \multicolumn{2}{c}{2} & \multicolumn{2}{c}{4} & \multicolumn{2}{c}{6} & \multicolumn{2}{c}{8} & \multicolumn{2}{c}{10} \\
 & $k$ & \cellcolor{white} ARI & $k$ & \cellcolor{white} ARI & $k$ & \cellcolor{white} ARI & $k$ & \cellcolor{white} ARI & $k$ & \cellcolor{white} ARI & $k$ & \cellcolor{white} ARI \\
\midrule
\cellcolor{gray!15} ARI (reference) & 10.0 (0.0) & 1.00 (0.00) & 10.0 (0.0) & 1.00 (0.00) & 10.0 (0.0) & 1.00 (0.00) & 10.0 (0.0) & 1.00 (0.00) & 10.0 (0.0) & 1.00 (0.00) & 10.0 (0.0) & 1.00 (0.00) \\
\cellcolor{elbow!15} NaiveElbow & 10.0 (0.0) & 1.00 (0.00) & 10.0 (0.0) & 1.00 (0.00) & 9.8 (0.4) & 0.98 (0.04) & 9.2 (1.0) & 0.91 (0.11) & 9.0 (0.9) & 0.89 (0.10) & 8.8 (1.2) & 0.87 (0.12) \\
\cellcolor{elbow!15} Kneedle & 10.0 (0.0) & 1.00 (0.00) & 10.0 (0.0) & 1.00 (0.00) & 9.8 (0.4) & 0.98 (0.04) & 9.2 (1.0) & 0.91 (0.11) & 9.0 (0.9) & 0.89 (0.10) & 8.8 (1.2) & 0.87 (0.12) \\
\cellcolor{elbow!15} Menger & 20.5 (8.4) & 0.73 (0.16) & 18.9 (13.5) & 0.76 (0.19) & 9.0 (0.0) & 0.90 (0.00) & 8.9 (0.3) & 0.89 (0.03) & 8.8 (0.4) & 0.88 (0.04) & 8.7 (0.5) & 0.86 (0.06) \\
\cellcolor{elbow!15} DFDT & 2.6 (0.5) & 0.27 (0.08) & 3.2 (0.9) & 0.31 (0.09) & 3.4 (1.1) & 0.30 (0.09) & 3.3 (1.2) & 0.28 (0.12) & 3.2 (1.1) & 0.26 (0.11) & 3.3 (1.1) & 0.27 (0.11) \\
\cellcolor{elbow!15} L-Method & 10.6 (0.7) & 0.98 (0.02) & 10.0 (0.0) & 1.00 (0.00) & 10.0 (0.0) & 1.00 (0.00) & 10.0 (0.0) & 1.00 (0.00) & 10.0 (0.0) & 1.00 (0.00) & 10.0 (0.0) & 1.00 (0.00) \\
\bottomrule
\end{tabular}
}
\end{table*}

\begin{table*}[t]
\caption{Changing the cluster density variation (the levels denotes the ratio between the largest and smallest spread).}
\label{tab:density}
\resizebox{\textwidth}{!}{
\begin{tabular}{l| cA cA cA cA cA cA}
\toprule
Level & \multicolumn{2}{c}{1} & \multicolumn{2}{c}{2} & \multicolumn{2}{c}{3} & \multicolumn{2}{c}{4} & \multicolumn{2}{c}{5} & \multicolumn{2}{c}{6} \\
 & $k$ & \cellcolor{white} ARI & $k$ & \cellcolor{white} ARI & $k$ & \cellcolor{white} ARI & $k$ & \cellcolor{white} ARI & $k$ & \cellcolor{white} ARI & $k$ & \cellcolor{white} ARI \\
\midrule
\cellcolor{gray!15} ARI (reference) & 10.0 (0.0) & 1.00 (0.00) & 10.0 (0.0) & 1.00 (0.00) & 10.0 (0.0) & 1.00 (0.00) & 10.0 (0.0) & 1.00 (0.00) & 10.0 (0.0) & 1.00 (0.00) & 10.0 (0.0) & 1.00 (0.00) \\
\cellcolor{elbow!15} NaiveElbow & 10.0 (0.0) & 1.00 (0.00) & 10.0 (0.0) & 1.00 (0.00) & 10.0 (0.0) & 1.00 (0.00) & 10.0 (0.0) & 1.00 (0.00) & 10.0 (0.0) & 1.00 (0.00) & 10.0 (0.0) & 1.00 (0.00) \\
\cellcolor{elbow!15} Kneedle & 10.0 (0.0) & 1.00 (0.00) & 10.0 (0.0) & 1.00 (0.00) & 10.0 (0.0) & 1.00 (0.00) & 10.0 (0.0) & 1.00 (0.00) & 10.0 (0.0) & 1.00 (0.00) & 10.0 (0.0) & 1.00 (0.00) \\
\cellcolor{elbow!15} Menger & 20.5 (8.4) & 0.73 (0.16) & 15.7 (6.6) & 0.87 (0.13) & 14.7 (5.6) & 0.90 (0.10) & 14.5 (4.1) & 0.90 (0.08) & 13.8 (3.4) & 0.92 (0.06) & 13.7 (3.3) & 0.91 (0.06) \\
\cellcolor{elbow!15} DFDT & 2.6 (0.5) & 0.27 (0.08) & 2.6 (0.5) & 0.26 (0.08) & 2.6 (0.5) & 0.26 (0.07) & 2.6 (0.5) & 0.26 (0.07) & 2.6 (0.5) & 0.26 (0.07) & 2.6 (0.5) & 0.26 (0.07) \\
\cellcolor{elbow!15} L-Method & 10.6 (0.7) & 0.98 (0.02) & 12.2 (0.7) & 0.94 (0.02) & 12.9 (0.7) & 0.92 (0.02) & 13.3 (0.9) & 0.91 (0.02) & 13.6 (0.8) & 0.91 (0.02) & 13.9 (1.1) & 0.90 (0.02) \\
\bottomrule
\end{tabular}
}
\end{table*}

\begin{table*}[t]
\caption{Changing the cluster size imbalance (level values denote the ratio between the largest and the smallest cluster size).}
\label{tab:unbalance}
\resizebox{\textwidth}{!}{
\begin{tabular}{l| cA cA cA cA cA cA}
\toprule
Level & \multicolumn{2}{c}{1} & \multicolumn{2}{c}{2} & \multicolumn{2}{c}{4} & \multicolumn{2}{c}{6} & \multicolumn{2}{c}{8} & \multicolumn{2}{c}{10} \\
 & $k$ & \cellcolor{white} ARI & $k$ & \cellcolor{white} ARI & $k$ & \cellcolor{white} ARI & $k$ & \cellcolor{white} ARI & $k$ & \cellcolor{white} ARI & $k$ & \cellcolor{white} ARI \\
\midrule
\cellcolor{gray!15} ARI (reference) & 10.0 (0.0) & 1.00 (0.00) & 10.0 (0.0) & 1.00 (0.00) & 10.0 (0.0) & 1.00 (0.00) & 10.0 (0.0) & 1.00 (0.00) & 10.0 (0.0) & 1.00 (0.00) & 10.0 (0.0) & 1.00 (0.00) \\
\cellcolor{elbow!15} NaiveElbow & 10.0 (0.0) & 1.00 (0.00) & 10.0 (0.0) & 1.00 (0.00) & 10.0 (0.0) & 1.00 (0.00) & 10.0 (0.0) & 1.00 (0.00) & 10.0 (0.0) & 1.00 (0.00) & 10.0 (0.0) & 1.00 (0.00) \\
\cellcolor{elbow!15} Kneedle & 10.0 (0.0) & 1.00 (0.00) & 10.0 (0.0) & 1.00 (0.00) & 10.0 (0.0) & 1.00 (0.00) & 10.0 (0.0) & 1.00 (0.00) & 10.0 (0.0) & 1.00 (0.00) & 10.0 (0.0) & 1.00 (0.00) \\
\cellcolor{elbow!15} Menger & 20.5 (8.4) & 0.73 (0.16) & 22.0 (12.5) & 0.70 (0.20) & 15.6 (7.7) & 0.80 (0.16) & 14.9 (7.5) & 0.81 (0.16) & 14.0 (6.0) & 0.83 (0.17) & 13.7 (4.9) & 0.82 (0.15) \\
\cellcolor{elbow!15} DFDT & 2.6 (0.5) & 0.27 (0.08) & 2.7 (0.5) & 0.31 (0.07) & 2.7 (0.5) & 0.34 (0.08) & 2.6 (0.5) & 0.33 (0.09) & 2.6 (0.5) & 0.34 (0.09) & 2.6 (0.5) & 0.35 (0.09) \\
\cellcolor{elbow!15} L-Method & 10.6 (0.7) & 0.98 (0.02) & 11.0 (0.6) & 0.96 (0.03) & 11.5 (0.7) & 0.91 (0.04) & 11.6 (0.7) & 0.89 (0.04) & 11.7 (0.7) & 0.88 (0.05) & 11.7 (0.8) & 0.88 (0.05) \\
\bottomrule
\end{tabular}
}
\end{table*}

\begin{table*}[t]
\caption{Changing the elongation ratio $q$ (Large $q$ means more elongated and $q=1$ is spherical).}
\label{tab:elongation}
\resizebox{\textwidth}{!}{
\begin{tabular}{l| cA cA cA cA cA cA}
\toprule
Elongation $q$ & \multicolumn{2}{c}{1} & \multicolumn{2}{c}{2} & \multicolumn{2}{c}{4} & \multicolumn{2}{c}{6} & \multicolumn{2}{c}{8} & \multicolumn{2}{c}{10} \\
 & $k$ & \cellcolor{white} ARI & $k$ & \cellcolor{white} ARI & $k$ & \cellcolor{white} ARI & $k$ & \cellcolor{white} ARI & $k$ & \cellcolor{white} ARI & $k$ & \cellcolor{white} ARI \\
\midrule
\cellcolor{gray!15} ARI (reference) & 10.0 (0.0) & 1.00 (0.00) & 10.0 (0.0) & 1.00 (0.00) & 10.0 (0.0) & 1.00 (0.00) & 14.8 (7.2) & 0.99 (0.02) & 25.3 (14.7) & 0.97 (0.03) & 32.4 (24.7) & 0.96 (0.05) \\
\cellcolor{elbow!15} NaiveElbow & 10.0 (0.0) & 1.00 (0.00) & 10.0 (0.0) & 1.00 (0.00) & 11.0 (1.4) & 0.96 (0.04) & 19.4 (0.7) & 0.66 (0.02) & 20.1 (0.6) & 0.64 (0.02) & 21.7 (1.7) & 0.61 (0.03) \\
\cellcolor{elbow!15} Kneedle & 10.0 (0.0) & 1.00 (0.00) & 10.0 (0.0) & 1.00 (0.00) & 12.4 (3.1) & 0.91 (0.10) & 20.0 (0.7) & 0.65 (0.02) & 20.6 (1.1) & 0.63 (0.02) & 23.9 (3.0) & 0.58 (0.04) \\
\cellcolor{elbow!15} Menger & 20.5 (8.4) & 0.73 (0.16) & 16.3 (3.1) & 0.81 (0.09) & 18.3 (2.2) & 0.74 (0.07) & 23.1 (4.3) & 0.62 (0.07) & 26.9 (3.9) & 0.55 (0.05) & 29.3 (3.9) & 0.52 (0.04) \\
\cellcolor{elbow!15} DFDT & 2.6 (0.5) & 0.27 (0.08) & 2.5 (0.5) & 0.25 (0.08) & 2.5 (0.5) & 0.24 (0.08) & 2.5 (0.5) & 0.24 (0.07) & 2.6 (0.5) & 0.24 (0.07) & 2.7 (0.6) & 0.25 (0.08) \\
\cellcolor{elbow!15} L-Method & 10.6 (0.7) & 0.98 (0.02) & 16.6 (1.1) & 0.79 (0.04) & 21.0 (0.8) & 0.64 (0.01) & 25.9 (1.6) & 0.57 (0.02) & 29.3 (1.4) & 0.52 (0.02) & 30.9 (1.2) & 0.49 (0.01) \\
\bottomrule
\end{tabular}
}
\end{table*}

\begin{table*}[t]
\caption{Changing the number of irrelevant noise features.}
\label{tab:noise_dim}
\resizebox{\textwidth}{!}{
\begin{tabular}{l| cA cA cA cA cA cA}
\toprule
Level & \multicolumn{2}{c}{0} & \multicolumn{2}{c}{1} & \multicolumn{2}{c}{2} & \multicolumn{2}{c}{5} & \multicolumn{2}{c}{10} & \multicolumn{2}{c}{20} \\
 & $k$ & \cellcolor{white} ARI & $k$ & \cellcolor{white} ARI & $k$ & \cellcolor{white} ARI & $k$ & \cellcolor{white} ARI & $k$ & \cellcolor{white} ARI & $k$ & \cellcolor{white} ARI \\
\midrule
\cellcolor{gray!15} ARI (reference) & 10.0 (0.0) & 1.00 (0.00) & 25.4 (5.6) & 0.97 (0.01) & 110.3 (18.1) & 0.81 (0.05) & 49.2 (33.1) & 0.11 (0.02) & 58.0 (30.0) & 0.04 (0.01) & 46.1 (35.6) & 0.02 (0.01) \\
\cellcolor{elbow!15} NaiveElbow & 10.0 (0.0) & 1.00 (0.00) & 22.7 (1.6) & 0.53 (0.02) & 22.3 (1.6) & 0.24 (0.02) & 26.8 (2.2) & 0.07 (0.01) & 30.3 (2.6) & 0.02 (0.01) & 32.1 (3.3) & 0.01 (0.00) \\
\cellcolor{elbow!15} Kneedle & 10.0 (0.0) & 1.00 (0.00) & 24.9 (1.7) & 0.51 (0.02) & 26.1 (2.3) & 0.25 (0.02) & 31.0 (3.1) & 0.06 (0.01) & 32.4 (4.7) & 0.02 (0.01) & 33.0 (5.4) & 0.01 (0.00) \\
\cellcolor{elbow!15} Menger & 20.5 (8.4) & 0.73 (0.16) & 29.0 (4.4) & 0.49 (0.03) & 37.0 (10.3) & 0.26 (0.02) & 61.1 (24.6) & 0.06 (0.01) & 69.8 (21.2) & 0.02 (0.01) & 58.5 (16.6) & 0.01 (0.00) \\
\cellcolor{elbow!15} DFDT & 2.6 (0.5) & 0.27 (0.08) & 3.0 (0.0) & 0.12 (0.02) & 3.6 (0.5) & 0.07 (0.06) & 4.8 (0.6) & 0.02 (0.03) & 5.3 (0.6) & 0.01 (0.01) & 5.8 (0.7) & 0.01 (0.01) \\
\cellcolor{elbow!15} L-Method & 10.6 (0.7) & 0.98 (0.02) & 31.5 (1.3) & 0.47 (0.01) & 34.4 (1.8) & 0.27 (0.02) & 37.3 (2.1) & 0.06 (0.01) & 39.5 (2.6) & 0.02 (0.01) & 40.1 (2.7) & 0.01 (0.00) \\
\bottomrule
\end{tabular}
}
\end{table*}

\begin{table*}[t]
\caption{Changing the number of outliers (the level values denote the ratio between outliers to inliers). ARI\textsuperscript{\textdagger}: we computed the ARI after filtering all outlier labels, see \Cref{tab:features}.}
\label{tab:outliers}
\resizebox{\textwidth}{!}{
\begin{tabular}{l| cA cA cA cA cA cA}
\toprule
Level & \multicolumn{2}{c}{0} & \multicolumn{2}{c}{0.1} & \multicolumn{2}{c}{0.2} & \multicolumn{2}{c}{0.5} & \multicolumn{2}{c}{1} & \multicolumn{2}{c}{2} \\
 & $k$ & \cellcolor{white} ARI\textsuperscript{\textdagger} & $k$ & \cellcolor{white} ARI\textsuperscript{\textdagger} & $k$ & \cellcolor{white} ARI\textsuperscript{\textdagger} & $k$ & \cellcolor{white} ARI\textsuperscript{\textdagger} & $k$ & \cellcolor{white} ARI\textsuperscript{\textdagger} & $k$ & \cellcolor{white} ARI\textsuperscript{\textdagger} \\
\midrule
\cellcolor{gray!15} ARI (reference) & 10.0 (0.0) & 1.00 (0.00) & 11.4 (0.9) & 1.00 (0.00) & 15.8 (1.7) & 1.00 (0.00) & 25.4 (2.5) & 1.00 (0.00) & 40.8 (4.9) & 1.00 (0.00) & 65.6 (6.8) & 1.00 (0.00) \\
\cellcolor{elbow!15} NaiveElbow & 10.0 (0.0) & 1.00 (0.00) & 30.3 (1.9) & 1.00 (0.00) & 28.6 (2.6) & 1.00 (0.00) & 32.4 (2.7) & 0.97 (0.05) & 32.0 (2.7) & 0.76 (0.10) & 31.6 (2.2) & 0.55 (0.09) \\
\cellcolor{elbow!15} Kneedle & 10.0 (0.0) & 1.00 (0.00) & 29.6 (2.9) & 1.00 (0.00) & 30.9 (4.5) & 1.00 (0.00) & 35.6 (4.0) & 0.97 (0.05) & 36.4 (5.4) & 0.81 (0.11) & 36.7 (3.7) & 0.60 (0.10) \\
\cellcolor{elbow!15} Menger & 20.5 (8.4) & 0.73 (0.16) & 22.2 (6.3) & 1.00 (0.01) & 29.9 (4.2) & 1.00 (0.00) & 48.9 (10.7) & 0.99 (0.03) & 77.2 (25.9) & 0.96 (0.09) & 77.4 (35.1) & 0.84 (0.15) \\
\cellcolor{elbow!15} DFDT & 2.6 (0.5) & 0.27 (0.08) & 2.5 (0.5) & 0.25 (0.08) & 2.5 (0.5) & 0.25 (0.08) & 3.0 (0.5) & 0.30 (0.05) & 3.2 (0.4) & 0.28 (0.05) & 3.2 (0.4) & 0.26 (0.06) \\
\cellcolor{elbow!15} L-Method & 10.6 (0.7) & 0.98 (0.02) & 39.4 (0.9) & 1.00 (0.00) & 41.4 (2.1) & 1.00 (0.00) & 40.9 (2.6) & 0.99 (0.02) & 42.2 (2.3) & 0.89 (0.08) & 41.8 (2.0) & 0.64 (0.09) \\
\bottomrule
\end{tabular}
}
\end{table*}

\begin{table*}[t]
\caption{Non-Gaussian clusters.}
\label{tab:nongaussian}
\resizebox{\textwidth}{!}{
\begin{tabular}{l| cA cA cA cA cA cA}
\toprule
 & \multicolumn{2}{c}{Cubes} & \multicolumn{2}{c}{Rectangles} & \multicolumn{2}{c}{Shells} & \multicolumn{2}{c}{Nested-Shells} & \multicolumn{2}{c}{Moons} & \multicolumn{2}{c}{DENSIRED} \\
& $k$ & \cellcolor{white} ARI & $k$ & \cellcolor{white} ARI & $k$ & \cellcolor{white} ARI & $k$ & \cellcolor{white} ARI & $k$ & \cellcolor{white} ARI & $k$ & \cellcolor{white} ARI \\
\midrule
\cellcolor{gray!15} ARI (reference) & 10.0 (0.0) & 1.00 (0.00) & 10.0 (0.0) & 1.00 (0.00) & 10.0 (0.0) & 1.00 (0.00) & 45.7 (5.8) & 0.69 (0.00) & 10.0 (0.0) & 1.00 (0.00) & 10.0 (0.0) & 1.00 (0.00) \\
\cellcolor{elbow!15} NaiveElbow & 10.0 (0.0) & 1.00 (0.00) & 10.0 (0.0) & 1.00 (0.00) & 10.0 (0.0) & 1.00 (0.00) & 5.0 (0.0) & 0.61 (0.00) & 7.7 (1.9) & 0.66 (0.03) & 14.1 (2.7) & 0.73 (0.09) \\
\cellcolor{elbow!15} Kneedle & 10.0 (0.0) & 1.00 (0.00) & 10.0 (0.0) & 1.00 (0.00) & 10.0 (0.0) & 1.00 (0.00) & 5.0 (0.0) & 0.61 (0.00) & 7.7 (1.9) & 0.66 (0.03) & 14.6 (3.1) & 0.72 (0.09) \\
\cellcolor{elbow!15} Menger & 23.8 (13.2) & 0.67 (0.19) & 22.4 (11.3) & 0.70 (0.19) & 17.8 (8.4) & 0.78 (0.15) & 13.3 (8.3) & 0.57 (0.04) & 8.2 (0.8) & 0.66 (0.02) & 18.3 (3.7) & 0.67 (0.08) \\
\cellcolor{elbow!15} DFDT & 2.5 (0.5) & 0.24 (0.08) & 2.5 (0.5) & 0.24 (0.08) & 2.6 (0.5) & 0.27 (0.07) & 3.1 (0.5) & 0.34 (0.07) & 3.0 (0.4) & 0.33 (0.06) & 2.1 (0.3) & 0.17 (0.06) \\
\cellcolor{elbow!15} L-Method & 17.8 (1.1) & 0.74 (0.04) & 17.6 (1.1) & 0.75 (0.04) & 11.2 (0.7) & 0.97 (0.02) & 10.3 (1.2) & 0.56 (0.02) & 14.5 (1.1) & 0.64 (0.02) & 23.2 (2.4) & 0.59 (0.04) \\
\bottomrule
\end{tabular}
}
\end{table*}

\begin{table*}[t]
\centering
\caption{Noise data without structure ($k=1$). We used $n=1000$, the Gaussian data is sampled from $\mathcal{N}(0, 1)$ and the uniform data from $U(0, 1)$, see \Cref{tab:features}.}
\label{tab:one_cluster}
\resizebox{0.4\textwidth}{!}{
\begin{tabular}{l| cA cA}
\toprule
 & \multicolumn{2}{c}{Gaussian Noise} & \multicolumn{2}{c}{Uniform Noise} \\
 & $k$ & \cellcolor{white} ARI & $k$ & \cellcolor{white} ARI \\
\midrule
\cellcolor{gray!15} ARI (reference) & 1.0 (0.0) & 1.00 (0.00) & 1.0 (0.0) & 1.00 (0.00) \\
\cellcolor{elbow!15} NaiveElbow & 30.2 (2.4) & 0.00 (0.00) & 31.2 (2.4) & 0.00 (0.00) \\
\cellcolor{elbow!15} Kneedle & 32.9 (5.1) & 0.00 (0.00) & 34.8 (4.0) & 0.00 (0.00) \\
\cellcolor{elbow!15} Menger & 71.6 (24.6) & 0.00 (0.00) & 72.9 (25.4) & 0.00 (0.00) \\
\cellcolor{elbow!15} DFDT & 5.4 (0.6) & 0.00 (0.00) & 5.2 (0.5) & 0.00 (0.00) \\
\cellcolor{elbow!15} L-Method & 39.8 (2.5) & 0.00 (0.00) & 40.8 (2.2) & 0.00 (0.00) \\
\bottomrule
\end{tabular}
}
\end{table*}

\begin{table*}[t]
\caption{Interaction of factors, we progressively increase multiple factor levels at the same time. The levels are $k \in \{5, 10, 15, 20, 25, 30\}$, $d \in \{5, 10, 15, 20, 25, 30\}$, $\sigma \in \{0.2, 0.24, 0.28, 0.32, 0.36, 0.4\}$, $q \in \{1, 1.5, 2, 2.5, 3, 3.5\}$, $\tau \in \{2, 2.5, 3, 3.5, 4, 4.5 \}$, density variation $[1, 2, 3, 4, 5, 6]$, and cluster size variation $[1, 2, 3, 4, 5, 6]$. Column $j$ uses the $j$-th value in each factor set (e.g., in column $3$, we use $k=15$, $d=15$, $\sigma=0.28$, $q=2$ etc.). Each level uses $100$ points per cluster and there is no noise or outliers.
}
\label{tab:hardness}
\resizebox{\textwidth}{!}{
\begin{tabular}{l cA cA cA  cA cA cA}
\toprule
Level & \multicolumn{2}{c}{1} & \multicolumn{2}{c}{2} & \multicolumn{2}{c}{3} & \multicolumn{2}{c}{4} & \multicolumn{2}{c}{5} & \multicolumn{2}{c}{6} \\
% SCORE & aak & ari & aak & ari & aak & ari & aak & ari & aak & ari \\
 & $k$ & \cellcolor{white} ARI & $k$ & \cellcolor{white} ARI & $k$ & \cellcolor{white} ARI & $k$ & \cellcolor{white} ARI & $k$ & \cellcolor{white} ARI & $k$ & \cellcolor{white} ARI \\
% method &  &  &  &  &  &  &  &  &  &  \\
\midrule
\cellcolor{gray!15} ARI (reference) & 5.0 (0.0) & 1.00 (0.00) & 10.0 (0.0) & 0.98 (0.02) & 14.7 (0.9) & 0.95 (0.04) & 16.9 (2.1) & 0.86 (0.05) & 22.6 (4.4) & 0.78 (0.03) & 25.6 (5.3) & 0.72 (0.03) \\
\cellcolor{elbow!15} NaiveElbow & 5.0 (0.0) & 0.99 (0.01) & 10.0 (0.0) & 0.98 (0.02) & 14.0 (1.6) & 0.88 (0.05) & 15.9 (2.3) & 0.78 (0.05) & 18.6 (2.7) & 0.71 (0.04) & 19.2 (2.9) & 0.67 (0.05) \\
\cellcolor{elbow!15} Kneedle & 5.0 (0.0) & 0.99 (0.01) & 10.0 (0.0) & 0.98 (0.02) & 14.7 (2.1) & 0.87 (0.05) & 16.9 (3.1) & 0.78 (0.05) & 21.2 (4.0) & 0.71 (0.04) & 20.9 (3.2) & 0.67 (0.05) \\
\cellcolor{elbow!15} Menger & 10.3 (3.5) & 0.69 (0.15) & 14.2 (4.7) & 0.84 (0.10) & 18.9 (3.1) & 0.83 (0.07) & 25.0 (4.6) & 0.74 (0.06) & 29.7 (6.1) & 0.68 (0.05) & 35.6 (9.5) & 0.65 (0.05) \\
\cellcolor{elbow!15} DFDT & 2.5 (0.7) & 0.45 (0.14) & 3.4 (1.1) & 0.33 (0.09) & 3.1 (0.9) & 0.20 (0.06) & 2.8 (0.8) & 0.17 (0.06) & 3.4 (0.8) & 0.16 (0.03) & 3.5 (0.8) & 0.15 (0.04) \\
\cellcolor{elbow!15} L-Method & 16.9 (1.5) & 0.42 (0.04) & 16.7 (1.5) & 0.73 (0.04) & 21.8 (1.6) & 0.77 (0.04) & 25.0 (2.1) & 0.74 (0.04) & 28.9 (2.4) & 0.68 (0.03) & 30.6 (2.1) & 0.65 (0.03) \\
\cellcolor{var!15} Hartigan & 4.1 (1.4) & 0.80 (0.29) & 3.5 (2.1) & 0.35 (0.23) & 2.6 (1.2) & 0.17 (0.11) & 2.3 (0.6) & 0.12 (0.06) & 2.2 (0.4) & 0.08 (0.03) & 2.7 (0.8) & 0.11 (0.04) \\
\cellcolor{var!15} Jump & 150.0 (0.0) & 0.05 (0.00) & 150.0 (0.0) & 0.15 (0.00) & 145.2 (17.9) & 0.26 (0.02) & 134.3 (26.9) & 0.34 (0.03) & 105.8 (13.4) & 0.38 (0.03) & 111.7 (12.6) & 0.40 (0.03) \\
\cellcolor{simul!15} GAP & 5.0 (0.0) & 0.99 (0.01) & 9.2 (2.8) & 0.88 (0.29) & 15.6 (1.9) & 0.87 (0.05) & 19.3 (2.5) & 0.77 (0.04) & 22.4 (3.1) & 0.70 (0.04) & 26.4 (4.3) & 0.65 (0.04) \\
\cellcolor{simul!15} GAP-full & 5.0 (0.0) & 0.99 (0.01) & 12.8 (2.1) & 0.86 (0.08) & 148.7 (0.8) & 0.26 (0.01) & 149.8 (0.4) & 0.32 (0.01) & 149.7 (0.5) & 0.34 (0.01) & 149.2 (2.5) & 0.37 (0.01) \\
\cellcolor{simul!15} GAP* & 1.3 (0.6) & 0.10 (0.21) & 1.4 (0.7) & 0.07 (0.12) & 1.0 (0.0) & 0.00 (0.00) & 1.2 (0.6) & 0.02 (0.06) & 1.0 (0.0) & 0.00 (0.00) & 1.0 (0.0) & 0.00 (0.00) \\
\cellcolor{simul!15} WGAP & 5.0 (0.0) & 0.99 (0.01) & 9.2 (1.9) & 0.91 (0.20) & 7.3 (4.2) & 0.48 (0.32) & 10.5 (3.7) & 0.60 (0.22) & 8.2 (4.6) & 0.38 (0.23) & 10.2 (4.7) & 0.43 (0.20) \\
\cellcolor{simul!15} DD-WGAP & 4.7 (4.9) & 0.80 (0.26) & 15.4 (23.0) & 0.42 (0.16) & 24.5 (32.3) & 0.35 (0.25) & 49.5 (40.5) & 0.37 (0.20) & 28.4 (39.4) & 0.30 (0.24) & 56.6 (49.2) & 0.36 (0.20) \\
\cellcolor{cvi!15} BIC & 5.0 (0.0) & 0.99 (0.01) & 11.9 (0.7) & 0.90 (0.04) & 21.6 (1.6) & 0.77 (0.03) & 31.4 (2.5) & 0.69 (0.03) & 40.2 (2.9) & 0.62 (0.03) & 50.8 (4.2) & 0.59 (0.03) \\
\cellcolor{cvi!15} BIC-xmeans & 150.0 (0.0) & 0.05 (0.00) & 150.0 (0.0) & 0.38 (0.15) & 150.0 (0.0) & 0.26 (0.01) & 150.0 (0.0) & 0.32 (0.01) & 150.0 (0.0) & 0.34 (0.01) & 150.0 (0.0) & 0.37 (0.01) \\
\cellcolor{cvi!15} AIC & 5.1 (0.3) & 0.99 (0.01) & 43.8 (47.2) & 0.69 (0.11) & 148.7 (3.3) & 0.26 (0.01) & 149.9 (0.3) & 0.32 (0.01) & 149.5 (1.2) & 0.35 (0.01) & 150.0 (0.0) & 0.37 (0.01) \\
\cellcolor{cvi!15} AIC-xmeans & 150.0 (0.0) & 0.05 (0.00) & 150.0 (0.0) & 0.38 (0.15) & 150.0 (0.0) & 0.26 (0.01) & 150.0 (0.0) & 0.32 (0.01) & 150.0 (0.0) & 0.34 (0.01) & 150.0 (0.0) & 0.37 (0.01) \\
\cellcolor{cvi!15} SIL & 4.5 (0.9) & 0.89 (0.19) & 7.0 (1.0) & 0.71 (0.11) & 5.0 (3.5) & 0.32 (0.29) & 4.9 (3.6) & 0.26 (0.26) & 5.7 (3.8) & 0.23 (0.24) & 2.1 (0.3) & 0.02 (0.04) \\
\cellcolor{cvi!15} SIL-simpl & 4.6 (0.9) & 0.91 (0.19) & 7.7 (1.4) & 0.78 (0.15) & 4.0 (3.4) & 0.20 (0.27) & 3.7 (3.3) & 0.16 (0.24) & 2.8 (2.4) & 0.05 (0.16) & 2.1 (0.3) & 0.01 (0.04) \\
\cellcolor{cvi!15} DB & 17.2 (18.7) & 0.86 (0.18) & 37.5 (37.0) & 0.37 (0.22) & 20.4 (43.9) & 0.05 (0.09) & 23.9 (41.1) & 0.05 (0.09) & 2.3 (0.9) & -0.00 (0.00) & 2.5 (0.8) & -0.00 (0.00) \\
\cellcolor{cvi!15} CH & 5.0 (0.0) & 0.99 (0.01) & 6.2 (2.7) & 0.65 (0.27) & 2.6 (1.2) & 0.17 (0.11) & 2.4 (0.7) & 0.13 (0.06) & 2.2 (0.4) & 0.08 (0.03) & 2.3 (0.5) & 0.08 (0.04) \\
\cellcolor{cvi!15} DUNN & 91.4 (70.6) & 0.33 (0.37) & 59.6 (68.4) & 0.32 (0.21) & 106.4 (56.5) & 0.38 (0.21) & 60.6 (61.0) & 0.23 (0.21) & 51.4 (58.6) & 0.18 (0.22) & 30.9 (57.9) & 0.08 (0.17) \\
\cellcolor{cvi!15} S\_Dbw & 4.5 (0.7) & 0.79 (0.13) & 2.8 (0.6) & 0.13 (0.11) & 9.1 (10.4) & 0.01 (0.03) & 24.9 (22.4) & -0.00 (0.00) & 36.3 (25.1) & -0.00 (0.00) & 22.0 (18.5) & -0.00 (0.00) \\
\cellcolor{cvi!15} CVNN & 2.0 (0.0) & 0.27 (0.08) & 2.0 (0.0) & 0.08 (0.06) & 2.0 (0.0) & 0.09 (0.05) & 2.0 (0.0) & 0.08 (0.02) & 2.0 (0.0) & 0.06 (0.02) & 2.0 (0.0) & 0.05 (0.02) \\
\cellcolor{cvi!15} DBCV & 2.9 (0.8) & 0.49 (0.23) & 3.3 (2.4) & 0.26 (0.29) & 9.3 (8.2) & 0.50 (0.36) & 22.4 (30.5) & 0.49 (0.34) & 45.0 (46.3) & 0.48 (0.28) & 87.7 (49.8) & 0.34 (0.18) \\
\cellcolor{cvi!15} DISCO & 3.5 (1.8) & 0.38 (0.20) & 3.9 (3.4) & 0.20 (0.24) & 2.2 (0.6) & 0.01 (0.04) & 2.4 (0.8) & -0.00 (0.00) & 2.0 (0.0) & -0.00 (0.00) & 2.1 (0.3) & -0.00 (0.00) \\
\cellcolor{topdown!15} XMeans & 5.2 (0.4) & 0.98 (0.02) & 10.3 (0.5) & 0.97 (0.02) & 25.0 (2.0) & 0.71 (0.04) & 34.2 (1.9) & 0.67 (0.03) & 47.2 (4.4) & 0.61 (0.02) & 62.3 (3.9) & 0.56 (0.02) \\
\cellcolor{topdown!15} XMeans-corrected & 5.2 (0.4) & 0.98 (0.02) & 10.7 (0.6) & 0.96 (0.03) & 24.8 (1.7) & 0.71 (0.04) & 34.4 (2.5) & 0.66 (0.03) & 47.6 (5.1) & 0.59 (0.03) & 63.7 (5.3) & 0.54 (0.03) \\
\cellcolor{topdown!15} XMeans-merge & 5.0 (0.0) & 0.99 (0.01) & 10.6 (0.7) & 0.96 (0.03) & 24.5 (1.5) & 0.72 (0.04) & 33.9 (2.0) & 0.66 (0.03) & 46.8 (4.8) & 0.60 (0.02) & 61.3 (4.9) & 0.56 (0.02) \\
\cellcolor{topdown!15} GMeans & 5.2 (0.4) & 0.98 (0.02) & 10.1 (0.3) & 0.98 (0.02) & 16.0 (1.0) & 0.94 (0.04) & 25.5 (2.8) & 0.86 (0.04) & 35.1 (5.2) & 0.79 (0.05) & 53.9 (5.0) & 0.71 (0.04) \\
\cellcolor{topdown!15} DipMeans & 5.0 (0.0) & 0.99 (0.01) & 9.3 (1.1) & 0.89 (0.16) & 11.1 (5.4) & 0.66 (0.36) & 16.4 (5.9) & 0.66 (0.26) & 15.8 (8.9) & 0.46 (0.29) & 26.6 (11.0) & 0.55 (0.23) \\
\cellcolor{topdown!15} pDipMeans & 4.6 (1.2) & 0.89 (0.30) & 8.5 (1.7) & 0.79 (0.23) & 9.5 (5.8) & 0.57 (0.40) & 14.4 (5.2) & 0.67 (0.26) & 13.6 (7.6) & 0.48 (0.29) & 21.6 (5.7) & 0.60 (0.09) \\
\cellcolor{topdown!15} PGMeans & 2.9 (0.6) & 0.58 (0.13) & 3.8 (0.8) & 0.43 (0.10) & 3.9 (1.1) & 0.31 (0.10) & 4.2 (1.2) & 0.27 (0.09) & 4.9 (1.4) & 0.26 (0.08) & 5.2 (1.4) & 0.24 (0.07) \\
\cellcolor{topdown!15} BayesianKMeans & 5.0 (0.0) & 0.99 (0.01) & 9.7 (0.5) & 0.95 (0.06) & 13.2 (1.0) & 0.88 (0.05) & 14.1 (0.8) & 0.79 (0.04) & 14.0 (1.0) & 0.65 (0.05) & 15.3 (2.7) & 0.60 (0.06) \\
\cellcolor{topdown!15} SkinnyDip-Uni & 4.0 (1.3) & 0.72 (0.22) & 3.9 (2.4) & 0.32 (0.22) & 2.9 (1.6) & 0.14 (0.12) & 4.3 (2.1) & 0.18 (0.09) & 5.9 (3.7) & 0.16 (0.10) & 4.8 (3.1) & 0.13 (0.08) \\
\cellcolor{topdown!15} SkinnyDip-Tailored & 4.5 (1.0) & 0.74 (0.17) & 5.0 (2.7) & 0.36 (0.21) & 3.9 (3.4) & 0.13 (0.15) & 4.6 (2.9) & 0.16 (0.11) & 3.9 (3.6) & 0.09 (0.13) & 5.1 (3.5) & 0.10 (0.08) \\
\cellcolor{topdown!15} SpecialK & 4.4 (0.7) & 0.87 (0.17) & 5.5 (2.0) & 0.54 (0.22) & 3.8 (2.3) & 0.24 (0.20) & 3.7 (2.5) & 0.18 (0.17) & 2.1 (1.6) & 0.06 (0.09) & 1.8 (1.1) & 0.03 (0.05) \\
\cellcolor{bottomup!15} UniForCE & 4.9 (0.4) & 0.94 (0.12) & 8.4 (1.4) & 0.78 (0.18) & 13.0 (1.3) & 0.81 (0.12) & 17.5 (1.3) & 0.87 (0.06) & 20.2 (1.4) & 0.76 (0.11) & 23.5 (1.7) & 0.77 (0.09) \\
\cellcolor{bottomup!15} RIC & 2.9 (1.2) & 0.47 (0.31) & 5.6 (1.1) & 0.52 (0.15) & 7.9 (1.3) & 0.45 (0.10) & 11.2 (1.4) & 0.52 (0.14) & 13.2 (1.0) & 0.48 (0.11) & 14.4 (1.6) & 0.45 (0.09) \\
\cellcolor{bottomup!15} MDL-RVQ & 5.8 (0.9) & 0.94 (0.06) & 10.7 (0.6) & 0.96 (0.03) & 16.6 (1.1) & 0.89 (0.03) & 22.2 (1.3) & 0.82 (0.04) & 27.0 (2.3) & 0.74 (0.05) & 32.1 (2.0) & 0.73 (0.03) \\
\cellcolor{intrinsic!15} OPTICS & 9.6 (2.2) & 0.74 (0.12) & 9.2 (1.5) & 0.70 (0.08) & 6.9 (1.9) & 0.33 (0.16) & 8.9 (1.9) & 0.36 (0.09) & 9.4 (1.6) & 0.27 (0.07) & 10.3 (1.8) & 0.28 (0.09) \\
\cellcolor{intrinsic!15} HDBSCAN & 4.6 (0.5) & 0.91 (0.11) & 5.5 (1.9) & 0.45 (0.24) & 9.4 (3.9) & 0.48 (0.27) & 13.3 (2.6) & 0.65 (0.17) & 16.0 (1.9) & 0.56 (0.06) & 17.7 (2.5) & 0.54 (0.11) \\
\cellcolor{intrinsic!15} MD-DBSCAN & 5.3 (1.2) & 0.82 (0.10) & 9.6 (1.9) & 0.73 (0.21) & 16.2 (1.6) & 0.67 (0.14) & 26.2 (5.1) & 0.74 (0.08) & 35.0 (5.4) & 0.68 (0.11) & 50.2 (8.2) & 0.70 (0.08) \\
\cellcolor{intrinsic!15} MeanShift & 1.8 (0.6) & 0.25 (0.19) & 1.3 (0.5) & 0.05 (0.08) & 1.1 (0.3) & 0.01 (0.04) & 1.1 (0.3) & 0.01 (0.03) & 1.0 (0.0) & 0.00 (0.00) & 1.0 (0.0) & 0.00 (0.00) \\
\cellcolor{intrinsic!15} ADPC & 4.5 (0.9) & 0.89 (0.19) & 7.1 (1.0) & 0.70 (0.11) & 5.1 (3.6) & 0.28 (0.20) & 3.8 (3.1) & 0.18 (0.18) & 5.5 (5.0) & 0.14 (0.12) & 3.0 (2.4) & 0.08 (0.09) \\
\cellcolor{intrinsic!15} DPA & 4.9 (0.3) & 0.97 (0.06) & 9.2 (1.0) & 0.84 (0.08) & 13.0 (1.8) & 0.74 (0.10) & 18.6 (2.5) & 0.72 (0.07) & 22.9 (2.2) & 0.57 (0.13) & 26.8 (2.8) & 0.58 (0.12) \\
\cellcolor{intrinsic!15} Eigengap & 5.0 (0.0) & 1.00 (0.01) & 9.9 (0.3) & 0.97 (0.05) & 11.9 (3.8) & 0.76 (0.29) & 14.8 (3.0) & 0.76 (0.15) & 16.2 (2.9) & 0.60 (0.16) & 17.2 (1.5) & 0.55 (0.11) \\
\cellcolor{intrinsic!15} ASC & 4.3 (1.1) & 0.80 (0.25) & 6.3 (0.8) & 0.56 (0.10) & 6.9 (1.8) & 0.39 (0.19) & 7.7 (2.3) & 0.35 (0.15) & 10.0 (3.0) & 0.30 (0.18) & 9.1 (3.6) & 0.22 (0.12) \\
\cellcolor{intrinsic!15} STSC & 3.9 (1.8) & 0.65 (0.33) & 6.4 (2.9) & 0.59 (0.36) & 5.3 (3.9) & 0.28 (0.28) & 8.6 (6.5) & 0.40 (0.34) & 14.0 (8.7) & 0.46 (0.35) & 8.5 (8.2) & 0.24 (0.29) \\
\cellcolor{intrinsic!15} AP & 11.7 (2.5) & 0.59 (0.10) & 21.1 (2.9) & 0.64 (0.05) & 37.6 (4.3) & 0.54 (0.05) & 52.8 (8.0) & 0.50 (0.05) & 72.3 (17.8) & 0.44 (0.04) & 78.8 (5.8) & 0.43 (0.03) \\
\cellcolor{intrinsic!15} Torque & 15.1 (30.5) & 0.90 (0.27) & 214.6 (394.3) & 0.60 (0.35) & 639.2 (708.9) & 0.37 (0.37) & 851.9 (944.0) & 0.31 (0.29) & 484.6 (690.0) & 0.25 (0.20) & 455.4 (865.5) & 0.36 (0.22) \\

\bottomrule
\end{tabular}
}
\end{table*}

\begin{table*}[t]
\caption{Real data 1. We denote missing results due to timeouts or exceptions with a dash.}
\label{tab:real_data1}
\resizebox{\textwidth}{!}{
\begin{tabular}{l cA cA cA cA cA cA}
\toprule
 & \multicolumn{2}{c}{Optdigits (1)} & \multicolumn{2}{c}{BBCSports (2)} & \multicolumn{2}{c}{Pendigits (3)} & \multicolumn{2}{c}{Soybean (4)} & \multicolumn{2}{c}{Symbols (5)} & \multicolumn{2}{c}{Mult. Features (6)} \\
& $k$ & \cellcolor{white} ARI & $k$ & \cellcolor{white} ARI & $k$ & \cellcolor{white} ARI & $k$ & \cellcolor{white} ARI & $k$ & \cellcolor{white} ARI & $k$ & \cellcolor{white} ARI \\
\midrule
\cellcolor{gray!15} ARI (reference) & 13.0 (0.0) & 0.81 (0.00) & 5.2 (0.4) & 0.89 (0.02) & 13.0 (0.0) & 0.70 (0.00) & 13.0 (0.0) & 0.55 (0.00) & 5.0 (0.0) & 0.70 (0.00) & 10.0 (0.0) & 0.90 (0.00) \\
\cellcolor{elbow!15} NaiveElbow & 21.4 (1.3) & 0.58 (0.02) & 40.0 (0.0) & 0.17 (0.00) & 19.9 (0.7) & 0.56 (0.01) & 18.5 (2.2) & 0.45 (0.05) & 12.0 (0.0) & 0.57 (0.00) & 22.1 (1.8) & 0.61 (0.04) \\
\cellcolor{elbow!15} Kneedle & 26.0 (1.7) & 0.51 (0.03) & 38.3 (5.4) & 0.18 (0.04) & 22.7 (1.9) & 0.51 (0.04) & 19.9 (2.6) & 0.44 (0.05) & 14.3 (1.8) & 0.53 (0.04) & 26.6 (2.5) & 0.53 (0.04) \\
\cellcolor{elbow!15} Menger & 39.2 (11.8) & 0.40 (0.06) & 21.8 (4.7) & 0.30 (0.06) & 29.0 (4.5) & 0.45 (0.04) & 26.7 (5.1) & 0.38 (0.05) & 17.7 (2.1) & 0.51 (0.02) & 50.4 (22.6) & 0.37 (0.12) \\
\cellcolor{elbow!15} DFDT & 6.0 (0.0) & 0.42 (0.00) & 7.2 (0.8) & 0.75 (0.11) & 3.0 (0.0) & 0.22 (0.00) & 3.0 (0.0) & 0.16 (0.00) & 4.0 (0.0) & 0.46 (0.00) & 4.0 (0.0) & 0.36 (0.00) \\
\cellcolor{elbow!15} L-Method & 34.4 (1.6) & 0.41 (0.02) & 51.0 (0.0) & 0.15 (0.00) & 30.9 (0.9) & 0.43 (0.01) & 30.4 (1.7) & 0.35 (0.02) & 23.6 (1.3) & 0.48 (0.01) & 34.4 (1.9) & 0.43 (0.02) \\
\cellcolor{var!15} Hartigan & 2.0 (0.0) & 0.13 (0.00) & 19.9 (4.8) & 0.32 (0.07) & 2.0 (0.0) & 0.13 (0.00) & 2.0 (0.0) & 0.11 (0.00) & 6.0 (0.0) & 0.67 (0.00) & 2.0 (0.0) & 0.15 (0.00) \\
\cellcolor{var!15} Jump & 147.4 (2.0) & 0.12 (0.00) & 2.0 (0.0) & 0.31 (0.07) & 143.2 (7.8) & 0.14 (0.01) & 150.0 (0.0) & 0.11 (0.00) & 150.0 (0.0) & 0.21 (0.00) & 150.0 (0.0) & 0.13 (0.00) \\
\cellcolor{simul!15} GAP & 28.1 (7.5) & 0.49 (0.10) & 17.5 (4.7) & 0.37 (0.07) & 37.2 (7.7) & 0.40 (0.04) & 12.2 (1.4) & 0.48 (0.02) & 14.4 (1.9) & 0.52 (0.03) & 21.5 (4.9) & 0.62 (0.08) \\
\cellcolor{simul!15} GAP-full & 149.5 (0.7) & 0.12 (0.00) & 150.0 (0.0) & 0.04 (0.00) & 149.6 (0.7) & 0.13 (0.00) & 150.0 (0.0) & 0.11 (0.00) & 150.0 (0.0) & 0.21 (0.00) & 150.0 (0.0) & 0.13 (0.00) \\
\cellcolor{simul!15} GAP* & 1.0 (0.0) & 0.00 (0.00) & 1.0 (0.0) & 0.00 (0.00) & 1.0 (0.0) & 0.00 (0.00) & 1.0 (0.0) & 0.00 (0.00) & 1.0 (0.0) & 0.00 (0.00) & 1.0 (0.0) & 0.00 (0.00) \\
\cellcolor{simul!15} WGAP & 15.9 (2.2) & 0.66 (0.04) & 6.0 (2.4) & 0.66 (0.26) & 17.2 (4.8) & 0.57 (0.05) & 6.2 (0.6) & 0.35 (0.03) & 3.0 (0.0) & 0.47 (0.00) & 8.0 (1.9) & 0.63 (0.08) \\
\cellcolor{simul!15} DD-WGAP & 5.0 (0.0) & 0.36 (0.00) & 19.1 (9.4) & 0.44 (0.23) & 16.4 (15.0) & 0.39 (0.03) & 6.8 (3.2) & 0.33 (0.09) & 5.5 (7.9) & 0.46 (0.01) & 36.6 (28.2) & 0.51 (0.23) \\
\cellcolor{cvi!15} BIC & 140.6 (5.1) & 0.13 (0.00) & 7.5 (0.7) & 0.74 (0.11) & 149.5 (1.1) & 0.13 (0.00) & 32.1 (2.5) & 0.34 (0.02) & 119.0 (0.0) & 0.33 (0.00) & 53.5 (5.1) & 0.31 (0.03) \\
\cellcolor{cvi!15} BIC-xmeans & 149.4 (0.7) & 0.12 (0.00) & 6.7 (1.1) & 0.78 (0.13) & 149.9 (0.3) & 0.13 (0.00) & 150.0 (0.0) & 0.11 (0.00) & 114.0 (0.0) & 0.33 (0.00) & 48.9 (4.9) & 0.34 (0.03) \\
\cellcolor{cvi!15} AIC & 149.5 (0.7) & 0.12 (0.00) & 150.0 (0.0) & 0.04 (0.00) & 149.9 (0.3) & 0.13 (0.00) & 150.0 (0.0) & 0.11 (0.00) & 150.0 (0.0) & 0.21 (0.00) & 150.0 (0.0) & 0.13 (0.00) \\
\cellcolor{cvi!15} AIC-xmeans & 149.7 (0.5) & 0.12 (0.00) & 58.0 (0.0) & 0.12 (0.00) & 149.9 (0.3) & 0.13 (0.00) & 150.0 (0.0) & 0.11 (0.00) & 150.0 (0.0) & 0.21 (0.00) & 150.0 (0.0) & 0.13 (0.00) \\
\cellcolor{cvi!15} SIL & 10.0 (0.0) & 0.67 (0.00) & 150.0 (0.0) & 0.04 (0.00) & 2.0 (0.0) & 0.00 (0.00) & 2.0 (0.0) & 0.11 (0.00) & 9.0 (0.0) & 0.65 (0.00) & 2.0 (0.0) & -0.00 (0.00) \\
\cellcolor{cvi!15} SIL-simpl & 9.0 (0.0) & 0.60 (0.00) & 2.0 (0.0) & -0.00 (0.00) & 2.0 (0.0) & 0.00 (0.00) & 149.0 (0.0) & 0.11 (0.00) & 9.0 (0.0) & 0.65 (0.00) & 2.0 (0.0) & 0.00 (0.00) \\
\cellcolor{cvi!15} DB & 15.0 (0.0) & 0.00 (0.00) & 3.0 (0.0) & -0.00 (0.00) & 2.0 (0.0) & -0.00 (0.00) & 133.0 (0.0) & 0.37 (0.00) & 145.0 (0.0) & 0.55 (0.00) & 5.0 (0.0) & -0.00 (0.00) \\
\cellcolor{cvi!15} CH & 2.0 (0.0) & 0.13 (0.00) & 2.0 (0.0) & 0.31 (0.07) & 2.0 (0.0) & 0.13 (0.00) & 2.0 (0.0) & 0.11 (0.00) & 6.0 (0.0) & 0.67 (0.00) & 2.0 (0.0) & 0.15 (0.00) \\
\cellcolor{cvi!15} DUNN & 2.0 (0.0) & 0.00 (0.00) & 2.0 (0.0) & -0.00 (0.00) & 2.0 (0.0) & -0.00 (0.00) & 6.0 (0.0) & 0.19 (0.00) & 2.0 (0.0) & -0.00 (0.00) & 2.0 (0.0) & 0.00 (0.00) \\
\cellcolor{cvi!15} S\_Dbw & 2.0 (0.0) & 0.00 (0.00) & 15.0 (0.0) & -0.00 (0.00) & 2.0 (0.0) & -0.00 (0.00) & 2.0 (0.0) & 0.11 (0.00) & 2.0 (0.0) & 0.33 (0.00) & 25.0 (0.0) & 0.00 (0.00) \\
\cellcolor{cvi!15} CVNN & 2.0 (0.0) & 0.10 (0.00) & 2.0 (0.0) & 0.20 (0.00) & 2.0 (0.0) & 0.07 (0.00) & 2.0 (0.0) & 0.03 (0.00) & 2.0 (0.0) & 0.33 (0.00) & 2.0 (0.0) & 0.18 (0.00) \\
\cellcolor{cvi!15} DBCV & 2.0 (0.0) & 0.10 (0.00) & 148.1 (6.0) & 0.04 (0.00) & 3.0 (0.0) & 0.00 (0.00) & 11.0 (0.0) & 0.32 (0.00) & -- & -- & -- & -- \\
\cellcolor{cvi!15} DISCO & 3.0 (0.0) & -0.00 (0.00) & 3.0 (0.0) & -0.00 (0.00) & 2.0 (0.0) & -0.00 (0.00) & 19.0 (0.0) & 0.22 (0.00) & 28.0 (0.0) & 0.67 (0.00) & 2.0 (0.0) & 0.00 (0.00) \\
\cellcolor{topdown!15} XMeans & 150.0 (0.0) & 0.13 (0.00) & 7.7 (0.9) & 0.85 (0.01) & 150.0 (0.0) & 0.14 (0.00) & 149.3 (1.5) & 0.12 (0.00) & 62.9 (0.3) & 0.19 (0.01) & 61.1 (1.1) & 0.29 (0.01) \\
\cellcolor{topdown!15} XMeans-corrected & 140.0 (12.9) & 0.14 (0.01) & 9.7 (1.8) & 0.67 (0.10) & 150.0 (0.0) & 0.14 (0.00) & 32.0 (0.0) & 0.37 (0.02) & 64.0 (0.0) & 0.19 (0.01) & 63.5 (0.5) & 0.28 (0.00) \\
\cellcolor{topdown!15} XMeans-merge & 139.9 (13.1) & 0.14 (0.01) & 9.5 (1.6) & 0.67 (0.10) & 150.0 (0.0) & 0.14 (0.00) & 32.0 (0.0) & 0.37 (0.02) & 63.9 (0.3) & 0.19 (0.01) & 63.5 (0.5) & 0.28 (0.00) \\
\cellcolor{topdown!15} GMeans & 71.1 (7.5) & 0.28 (0.02) & 105.4 (7.2) & 0.09 (0.01) & 133.4 (9.1) & 0.15 (0.01) & 16.2 (5.0) & 0.45 (0.03) & 10.2 (0.4) & 0.70 (0.01) & 43.7 (5.4) & 0.49 (0.07) \\
\cellcolor{topdown!15} DipMeans & 1.0 (0.0) & 0.00 (0.00) & 1.0 (0.0) & 0.00 (0.00) & 12.0 (0.0) & 0.62 (0.00) & 32.7 (3.8) & 0.34 (0.01) & 5.0 (0.0) & 0.70 (0.00) & 1.0 (0.0) & 0.00 (0.00) \\
\cellcolor{topdown!15} pDipMeans & 151.0 (0.0) & 0.13 (0.00) & 151.0 (0.0) & 0.18 (0.04) & 151.0 (0.0) & 0.18 (0.01) & 151.0 (0.0) & 0.12 (0.01) & 7.0 (0.0) & 0.66 (0.00) & 151.0 (0.0) & 0.18 (0.01) \\
\cellcolor{topdown!15} PGMeans & 5.3 (0.9) & 0.12 (0.05) & 1.0 (0.0) & 0.00 (0.00) & 11.0 (2.5) & 0.51 (0.06) & 2.2 (0.6) & 0.13 (0.08) & 15.6 (5.1) & 0.47 (0.05) & 1.5 (0.5) & 0.04 (0.05) \\
\cellcolor{topdown!15} BayesianKMeans & 1.0 (0.0) & 0.00 (0.00) & -- & -- & 60.8 (8.2) & 0.58 (0.02) & 10.0 (1.7) & 0.31 (0.03) & -- & -- & -- & -- \\
\cellcolor{topdown!15} SkinnyDip-Uni & 684.0 (0.0) & 0.02 (0.00) & 4.0 (0.0) & 0.05 (0.00) & 401.0 (0.0) & 0.07 (0.00) & 123.0 (0.0) & 0.08 (0.00) & 10.0 (0.0) & 0.47 (0.00) & 48.0 (0.0) & 0.19 (0.00) \\
\cellcolor{topdown!15} SkinnyDip-Tailored & 2306.0 (0.0) & 0.00 (0.00) & 161.0 (0.0) & 0.01 (0.00) & 1172.0 (0.0) & 0.01 (0.00) & 219.0 (0.0) & 0.02 (0.00) & 47.0 (0.0) & 0.53 (0.00) & 876.0 (0.0) & 0.01 (0.00) \\
\cellcolor{topdown!15} SpecialK & 1.1 (0.3) & 0.01 (0.03) & 1.0 (0.0) & 0.00 (0.00) & 1.0 (0.0) & 0.00 (0.00) & 4.4 (0.8) & 0.23 (0.07) & 3.3 (0.8) & 0.50 (0.15) & 1.0 (0.0) & 0.00 (0.00) \\
\cellcolor{bottomup!15} UniForCE & 6.6 (1.3) & 0.45 (0.19) & 5.8 (1.0) & 0.58 (0.12) & 17.3 (1.9) & 0.71 (0.07) & 3.5 (1.6) & 0.15 (0.08) & 4.6 (0.7) & 0.63 (0.07) & 11.1 (1.3) & 0.79 (0.08) \\
\cellcolor{bottomup!15} RIC & 144.8 (2.4) & 0.13 (0.00) & 66.6 (2.0) & 0.08 (0.00) & 153.1 (2.4) & 0.13 (0.00) & 24.8 (3.2) & 0.35 (0.05) & 9.5 (0.8) & 0.73 (0.02) & -- & -- \\
\cellcolor{bottomup!15} MDL-RVQ & 147.8 (1.0) & 0.13 (0.00) & 1.0 (0.0) & 0.00 (0.00) & 149.5 (0.7) & 0.13 (0.00) & 147.0 (1.4) & 0.10 (0.01) & 29.8 (0.8) & 0.48 (0.00) & 15.0 (0.0) & 0.73 (0.00) \\
\cellcolor{intrinsic!15} OPTICS & 33.0 (0.0) & 0.48 (0.00) & 8.0 (0.0) & 0.34 (0.00) & 129.0 (0.0) & 0.21 (0.00) & 22.0 (0.0) & 0.43 (0.00) & 24.0 (0.0) & 0.42 (0.00) & 6.0 (0.0) & 0.19 (0.00) \\
\cellcolor{intrinsic!15} HDBSCAN & 15.0 (0.0) & 0.76 (0.00) & 14.0 (0.0) & 0.58 (0.00) & 39.0 (0.0) & 0.77 (0.00) & 11.0 (0.0) & 0.36 (0.00) & 12.0 (0.0) & 0.80 (0.00) & 11.0 (0.0) & 0.75 (0.00) \\
\cellcolor{intrinsic!15} MD-DBSCAN & 19.0 (0.0) & 0.00 (0.00) & 3.0 (0.0) & 0.02 (0.00) & 57.0 (0.0) & 0.42 (0.00) & 19.0 (0.0) & 0.39 (0.00) & 16.0 (0.0) & 0.77 (0.00) & 13.0 (0.0) & 0.04 (0.00) \\
\cellcolor{intrinsic!15} MeanShift & 1.0 (0.0) & 0.00 (0.00) & 1.0 (0.0) & 0.00 (0.00) & 1.0 (0.0) & 0.00 (0.00) & 1.0 (0.0) & 0.00 (0.00) & 8.0 (0.0) & 0.43 (0.00) & 1.0 (0.0) & 0.00 (0.00) \\
\cellcolor{intrinsic!15} ADPC & 9.0 (0.0) & 0.53 (0.00) & 150.0 (0.0) & 0.08 (0.00) & 10.0 (0.0) & 0.50 (0.00) & 2.0 (0.0) & 0.10 (0.00) & 13.0 (0.0) & 0.63 (0.00) & -- & -- \\
\cellcolor{intrinsic!15} DPA & 41.0 (0.0) & 0.63 (0.00) & 1.0 (0.0) & 0.00 (0.00) & 83.0 (0.0) & 0.54 (0.00) & 9.0 (0.0) & 0.27 (0.00) & 16.0 (0.0) & 0.79 (0.00) & 10.0 (0.0) & 0.65 (0.00) \\
\cellcolor{intrinsic!15} Eigengap & 7.0 (0.0) & 0.65 (0.00) & 1.0 (0.0) & 0.00 (0.00) & 4.0 (0.0) & 0.00 (0.00) & 15.0 (0.0) & 0.56 (0.03) & 33.0 (0.0) & 0.62 (0.00) & 142.0 (0.0) & 0.09 (0.00) \\
\cellcolor{intrinsic!15} ASC & 3.0 (0.0) & 0.05 (0.00) & 2.0 (0.0) & 0.01 (0.00) & 6.0 (0.0) & 0.05 (0.00) & 5.0 (0.0) & 0.19 (0.00) & 35.0 (0.0) & 0.64 (0.00) & 281.0 (0.0) & 0.08 (0.00) \\
\cellcolor{intrinsic!15} STSC & 3.0 (2.0) & 0.12 (0.15) & 3.0 (1.1) & 0.42 (0.38) & 3.1 (3.5) & 0.16 (0.20) & 5.0 (0.0) & 0.18 (0.00) & 4.3 (0.9) & 0.67 (0.02) & 2.9 (1.7) & 0.23 (0.15) \\
\cellcolor{intrinsic!15} AP & 231.0 (0.0) & 0.09 (0.00) & 120.9 (0.3) & 0.05 (0.00) & 221.0 (0.0) & 0.09 (0.00) & 35.0 (0.0) & 0.32 (0.00) & 29.9 (0.3) & 0.46 (0.00) & 115.0 (0.0) & 0.16 (0.00) \\
\cellcolor{intrinsic!15} Torque & 5618.0 (0.0) & 0.00 (0.00) & 721.0 (0.0) & 0.00 (0.00) & 10991.0 (0.0) & 0.00 (0.00) & 532.0 (0.0) & 0.00 (0.00) & 1001.0 (0.0) & 0.00 (0.00) & 1995.0 (0.0) & 0.00 (0.00) \\
\bottomrule
\end{tabular}
}
\end{table*}

\begin{table*}[t]
\caption{Real data 2, see \Cref{tab:real_data1}.}
\label{tab:real_data2}
\resizebox{\textwidth}{!}{
\begin{tabular}{l cA cA cA cA cA}
\toprule
 & \multicolumn{2}{c}{Seeds (7)} & \multicolumn{2}{c}{NrLetters (8)} & \multicolumn{2}{c}{BreastCancer (9)} & \multicolumn{2}{c}{Coil100 (10)} & \multicolumn{2}{c}{GeneExp (11)} \\
& $k$ & \cellcolor{white} ARI & $k$ & \cellcolor{white} ARI & $k$ & \cellcolor{white} ARI & $k$ & \cellcolor{white} ARI & $k$ & \cellcolor{white} ARI \\
\midrule
\cellcolor{gray!15} ARI (reference) & 3.0 (0.0) & 0.80 (0.00) & 72.0 (0.0) & 1.00 (0.00) & 2.0 (0.0) & 0.67 (0.01) & 129.0 (0.0) & 0.66 (0.00) & 5.0 (0.0) & 0.99 (0.00) \\
\cellcolor{elbow!15} NaiveElbow & 12.1 (1.0) & 0.27 (0.02) & 18.0 (0.0) & 0.39 (0.00) & 18.5 (1.6) & 0.12 (0.01) & 23.4 (1.5) & 0.23 (0.01) & 14.5 (1.1) & 0.42 (0.02) \\
\cellcolor{elbow!15} Kneedle & 13.0 (0.8) & 0.25 (0.02) & 18.0 (0.0) & 0.39 (0.00) & 21.3 (2.6) & 0.10 (0.02) & 30.6 (2.7) & 0.28 (0.02) & 17.1 (2.2) & 0.37 (0.04) \\
\cellcolor{elbow!15} Menger & 16.3 (2.9) & 0.20 (0.04) & 19.0 (0.0) & 0.40 (0.00) & 31.2 (5.3) & 0.08 (0.01) & 48.0 (12.8) & 0.39 (0.07) & 17.4 (3.1) & 0.39 (0.07) \\
\cellcolor{elbow!15} DFDT & 2.0 (0.0) & 0.48 (0.00) & 5.0 (0.0) & 0.09 (0.00) & 2.0 (0.0) & 0.67 (0.01) & 3.0 (0.0) & 0.03 (0.00) & 4.0 (0.0) & 0.90 (0.00) \\
\cellcolor{elbow!15} L-Method & 24.9 (1.3) & 0.14 (0.01) & 34.0 (0.0) & 0.54 (0.00) & 31.1 (1.8) & 0.07 (0.01) & 38.8 (1.9) & 0.33 (0.02) & 26.8 (1.1) & 0.28 (0.01) \\
\cellcolor{var!15} Hartigan & 2.0 (0.0) & 0.48 (0.00) & 6.0 (0.0) & 0.13 (0.00) & 2.0 (0.0) & 0.67 (0.01) & 2.0 (0.0) & 0.02 (0.00) & 5.0 (0.0) & 0.98 (0.00) \\
\cellcolor{var!15} Jump & 150.0 (0.0) & 0.01 (0.00) & 72.0 (0.0) & 1.00 (0.00) & 150.0 (0.0) & 0.02 (0.00) & 3.0 (0.0) & 0.03 (0.00) & 2.0 (0.0) & 0.24 (0.00) \\
\cellcolor{simul!15} GAP & 3.0 (0.0) & 0.77 (0.00) & 72.0 (0.0) & 1.00 (0.00) & 2.0 (0.0) & 0.67 (0.01) & 32.8 (13.2) & 0.29 (0.09) & 18.4 (3.2) & 0.36 (0.05) \\
\cellcolor{simul!15} GAP-full & 147.0 (0.0) & 0.01 (0.00) & 72.0 (0.0) & 1.00 (0.00) & 149.0 (0.0) & 0.02 (0.00) & 149.3 (0.8) & 0.61 (0.01) & 150.0 (0.0) & 0.07 (0.00) \\
\cellcolor{simul!15} GAP* & 1.0 (0.0) & 0.00 (0.00) & 6.0 (0.0) & 0.13 (0.00) & 1.0 (0.0) & 0.00 (0.00) & 1.0 (0.0) & 0.00 (0.00) & 11.2 (1.1) & 0.51 (0.04) \\
\cellcolor{simul!15} WGAP & 3.0 (0.0) & 0.77 (0.00) & 60.8 (23.6) & 0.86 (0.30) & 2.0 (0.0) & 0.67 (0.01) & 7.0 (1.1) & 0.08 (0.01) & 3.0 (0.0) & 0.51 (0.00) \\
\cellcolor{simul!15} DD-WGAP & 6.6 (8.1) & 0.65 (0.25) & 3.0 (0.0) & 0.04 (0.00) & 39.9 (17.6) & 0.07 (0.03) & 39.7 (8.4) & 0.33 (0.05) & 2.1 (0.3) & 0.26 (0.09) \\
\cellcolor{cvi!15} BIC & 14.2 (1.8) & 0.24 (0.03) & 72.0 (0.0) & 1.00 (0.00) & 30.3 (3.0) & 0.08 (0.01) & 149.3 (0.8) & 0.61 (0.01) & 14.5 (1.1) & 0.42 (0.02) \\
\cellcolor{cvi!15} BIC-xmeans & 150.0 (0.0) & 0.01 (0.00) & 72.0 (0.0) & 1.00 (0.00) & 150.0 (0.0) & 0.02 (0.00) & 149.3 (0.8) & 0.61 (0.01) & 11.7 (0.8) & 0.49 (0.03) \\
\cellcolor{cvi!15} AIC & 150.0 (0.0) & 0.01 (0.00) & 73.2 (0.4) & 1.00 (0.00) & 150.0 (0.0) & 0.02 (0.00) & 149.3 (0.8) & 0.61 (0.01) & 150.0 (0.0) & 0.07 (0.00) \\
\cellcolor{cvi!15} AIC-xmeans & 150.0 (0.0) & 0.01 (0.00) & 72.1 (0.3) & 1.00 (0.00) & 150.0 (0.0) & 0.02 (0.00) & 149.3 (0.8) & 0.61 (0.01) & 41.0 (0.0) & 0.21 (0.00) \\
\cellcolor{cvi!15} SIL & 2.0 (0.0) & 0.48 (0.00) & 72.0 (0.0) & 1.00 (0.00) & 2.0 (0.0) & 0.00 (0.00) & 148.6 (1.5) & 0.61 (0.01) & 6.0 (0.0) & 0.88 (0.00) \\
\cellcolor{cvi!15} SIL-simpl & 150.0 (0.0) & 0.01 (0.00) & 72.0 (0.0) & 1.00 (0.00) & 2.0 (0.0) & 0.00 (0.00) & 2.0 (0.0) & 0.00 (0.00) & 2.0 (0.0) & 0.00 (0.00) \\
\cellcolor{cvi!15} DB & 149.1 (0.3) & 0.01 (0.00) & 72.0 (0.0) & 1.00 (0.00) & 6.0 (0.0) & 0.01 (0.00) & 3.0 (0.0) & 0.00 (0.00) & 2.0 (0.0) & 0.00 (0.00) \\
\cellcolor{cvi!15} CH & 2.0 (0.0) & 0.48 (0.00) & 6.0 (0.0) & 0.13 (0.00) & 2.0 (0.0) & 0.67 (0.01) & 2.0 (0.0) & 0.02 (0.00) & 2.0 (0.0) & 0.24 (0.00) \\
\cellcolor{cvi!15} DUNN & 150.0 (0.0) & 0.01 (0.00) & 72.0 (0.0) & 1.00 (0.00) & 2.0 (0.0) & 0.00 (0.00) & 2.0 (0.0) & 0.00 (0.00) & 2.0 (0.0) & 0.00 (0.00) \\
\cellcolor{cvi!15} S\_Dbw & 6.0 (0.0) & -0.00 (0.00) & 2.0 (0.0) & 0.03 (0.00) & 62.0 (0.0) & 0.06 (0.00) & 2.0 (0.0) & 0.02 (0.00) & 20.0 (0.0) & -0.00 (0.00) \\
\cellcolor{cvi!15} CVNN & 2.0 (0.0) & 0.48 (0.00) & 2.0 (0.0) & 0.01 (0.00) & 2.0 (0.0) & 0.67 (0.01) & 2.0 (0.0) & 0.02 (0.00) & 2.0 (0.0) & 0.24 (0.00) \\
\cellcolor{cvi!15} DBCV & 33.6 (3.9) & 0.10 (0.01) & 72.0 (0.0) & 1.00 (0.00) & 2.0 (0.0) & 0.00 (0.00) & -- & -- & 6.0 (0.0) & 0.88 (0.00) \\
\cellcolor{cvi!15} DISCO & 6.0 (0.0) & -0.00 (0.00) & 72.0 (0.0) & 1.00 (0.00) & 3.0 (0.0) & 0.00 (0.00) & 2.0 (0.0) & 0.00 (0.00) & 2.0 (0.0) & 0.00 (0.00) \\
\cellcolor{topdown!15} XMeans & 59.1 (3.7) & 0.08 (0.01) & 72.0 (0.0) & 1.00 (0.00) & 32.7 (6.0) & 0.06 (0.01) & 150.0 (0.0) & 0.56 (0.01) & 17.2 (0.4) & 0.36 (0.01) \\
\cellcolor{topdown!15} XMeans-corrected & 13.7 (3.3) & 0.24 (0.04) & 72.0 (0.0) & 1.00 (0.00) & 30.6 (0.7) & 0.06 (0.00) & 150.0 (0.0) & 0.56 (0.01) & 21.8 (2.5) & 0.44 (0.01) \\
\cellcolor{topdown!15} XMeans-merge & 13.7 (3.3) & 0.24 (0.04) & 72.0 (0.0) & 1.00 (0.00) & 29.9 (0.6) & 0.06 (0.00) & 149.6 (0.5) & 0.56 (0.01) & 20.4 (2.1) & 0.44 (0.01) \\
\cellcolor{topdown!15} GMeans & 2.0 (0.0) & 0.49 (0.01) & 150.0 (0.0) & 0.72 (0.03) & 5.5 (1.3) & 0.58 (0.03) & 150.0 (0.0) & 0.56 (0.01) & 9.9 (2.2) & 0.77 (0.03) \\
\cellcolor{topdown!15} DipMeans & 1.0 (0.0) & 0.00 (0.00) & 72.0 (0.0) & 1.00 (0.00) & 1.0 (0.0) & 0.00 (0.00) & 114.1 (6.1) & 0.58 (0.01) & 5.0 (0.0) & 0.99 (0.00) \\
\cellcolor{topdown!15} pDipMeans & 1.0 (0.0) & 0.00 (0.00) & 151.0 (0.0) & 0.82 (0.02) & 1.0 (0.0) & 0.00 (0.00) & 151.0 (0.0) & 0.46 (0.03) & 151.0 (0.0) & 0.22 (0.02) \\
\cellcolor{topdown!15} PGMeans & 1.2 (0.4) & 0.10 (0.20) & 11.8 (2.7) & 0.17 (0.03) & 2.0 (0.0) & 0.71 (0.01) & 6.6 (3.4) & 0.06 (0.03) & 1.7 (0.7) & 0.27 (0.27) \\
\cellcolor{topdown!15} BayesianKMeans & 3.0 (0.0) & 0.71 (0.17) & 1.0 (0.0) & 0.00 (0.00) & 33.1 (2.9) & 0.45 (0.11) & 1.0 (0.0) & 0.00 (0.00) & 1.0 (0.0) & 0.00 (0.00) \\
\cellcolor{topdown!15} SkinnyDip-Uni & 1.0 (0.0) & 0.00 (0.00) & 784.0 (0.0) & 0.13 (0.00) & 1.0 (0.0) & 0.00 (0.00) & 421.0 (0.0) & 0.21 (0.00) & 13.0 (0.0) & 0.22 (0.00) \\
\cellcolor{topdown!15} SkinnyDip-Tailored & 2.0 (0.0) & 0.44 (0.00) & 4340.0 (0.0) & 0.00 (0.00) & 1.0 (0.0) & 0.00 (0.00) & 3114.0 (0.0) & 0.01 (0.00) & 349.0 (0.0) & 0.00 (0.00) \\
\cellcolor{topdown!15} SpecialK & 1.0 (0.0) & 0.00 (0.00) & 1.0 (0.0) & 0.00 (0.00) & 1.0 (0.0) & 0.00 (0.00) & 2.0 (0.7) & 0.01 (0.01) & 4.2 (0.8) & 0.84 (0.15) \\
\cellcolor{bottomup!15} UniForCE & 1.0 (0.0) & 0.00 (0.00) & 72.0 (0.0) & 1.00 (0.00) & 1.0 (0.0) & 0.00 (0.00) & 79.3 (3.6) & 0.32 (0.08) & 6.1 (0.3) & 0.87 (0.01) \\
\cellcolor{bottomup!15} RIC & 1.0 (0.0) & 0.00 (0.00) & 72.0 (0.0) & 1.00 (0.00) & 1.0 (0.0) & 0.00 (0.00) & -- & -- & -- & -- \\
\cellcolor{bottomup!15} MDL-RVQ & 11.5 (1.0) & 0.27 (0.02) & 71.3 (1.2) & 0.99 (0.03) & 10.3 (1.2) & 0.16 (0.01) & 142.4 (2.1) & 0.59 (0.02) & 7.0 (0.0) & 0.72 (0.00) \\
\cellcolor{intrinsic!15} OPTICS & 6.0 (0.0) & 0.48 (0.00) & 72.0 (0.0) & 1.00 (0.00) & 1.0 (0.0) & 0.00 (0.00) & 290.0 (0.0) & 0.47 (0.00) & 1.0 (0.0) & 0.00 (0.00) \\
\cellcolor{intrinsic!15} HDBSCAN & 3.0 (0.0) & 0.39 (0.00) & 72.0 (0.0) & 1.00 (0.00) & 2.0 (0.0) & 0.46 (0.00) & 145.0 (0.0) & 0.78 (0.00) & 6.0 (0.0) & 0.89 (0.00) \\
\cellcolor{intrinsic!15} MD-DBSCAN & 2.0 (0.0) & 0.00 (0.00) & 79.0 (0.0) & 1.00 (0.00) & 13.0 (0.0) & -0.03 (0.00) & 80.0 (0.0) & 0.41 (0.00) & 33.0 (0.0) & 0.48 (0.00) \\
\cellcolor{intrinsic!15} MeanShift & 2.0 (0.0) & 0.45 (0.00) & 1.0 (0.0) & 0.00 (0.00) & 14.0 (0.0) & 0.13 (0.00) & 1.0 (0.0) & 0.00 (0.00) & 2.0 (0.0) & 0.00 (0.00) \\
\cellcolor{intrinsic!15} ADPC & 2.0 (0.0) & 0.46 (0.00) & 72.0 (0.0) & 1.00 (0.00) & 2.0 (0.0) & 0.01 (0.00) & 147.0 (0.0) & 0.27 (0.00) & 15.0 (0.0) & 0.87 (0.00) \\
\cellcolor{intrinsic!15} DPA & 3.0 (0.0) & 0.73 (0.00) & 83.0 (0.0) & 0.99 (0.00) & 3.0 (0.0) & 0.43 (0.00) & 148.0 (0.0) & 0.50 (0.00) & 15.0 (0.0) & 0.74 (0.00) \\
\cellcolor{intrinsic!15} Eigengap & 2.0 (0.0) & 0.49 (0.00) & 72.0 (0.0) & 1.00 (0.00) & 3.0 (0.0) & 0.75 (0.00) & 1.0 (0.0) & 0.00 (0.00) & 67.0 (0.0) & 0.02 (0.00) \\
\cellcolor{intrinsic!15} ASC & 3.0 (0.0) & 0.50 (0.00) & 72.0 (0.0) & 1.00 (0.00) & 3.0 (0.0) & 0.71 (0.00) & 1264.0 (0.0) & 0.27 (0.00) & 58.0 (0.0) & 0.02 (0.00) \\
\cellcolor{intrinsic!15} STSC & 2.2 (0.4) & 0.55 (0.10) & 40.0 (33.7) & 0.57 (0.45) & 3.3 (2.2) & 0.54 (0.22) & 10.8 (11.5) & 0.00 (0.00) & 2.5 (1.0) & 0.35 (0.23) \\
\cellcolor{intrinsic!15} AP & 12.0 (0.0) & 0.26 (0.00) & 6382.2 (377.2) & 0.21 (0.05) & 50.0 (0.0) & 0.05 (0.00) & 1103.4 (176.4) & 0.41 (0.03) & 38.0 (0.0) & 0.22 (0.00) \\
\cellcolor{intrinsic!15} Torque & 13.0 (0.0) & 0.27 (0.00) & 72.0 (0.0) & 1.00 (0.00) & 15.0 (0.0) & 0.17 (0.00) & 107.0 (0.0) & 0.91 (0.00) & 84.0 (0.0) & 0.12 (0.00) \\
\bottomrule
\end{tabular}
}
\end{table*}

\end{document}